%% file: main.tex
\pdfoutput=1

\documentclass[10pt]{article}
\usepackage{solidgeogen_arxiv}

\input{math_commands.tex}

\usepackage{amsmath}
\usepackage{amssymb}
\usepackage{wrapfig}
\usepackage{pifont}
\usepackage{multirow}
\usepackage{subcaption}
\usepackage{xspace}
\usepackage[shortlabels]{enumitem}
\usepackage{booktabs}
\usepackage{adjustbox}
\usepackage{bbding}
\usepackage{url}

\definecolor{kellygreen}{rgb}{0.3, 0.73, 0.09}
\definecolor{alizarin}{rgb}{0.82, 0.1, 0.26}
\newcommand{\cmark}{{\color{kellygreen} \ding{51}}}
\newcommand{\xmark}{{\color{alizarin} \ding{55}}}
\definecolor{deepred}{rgb}{0.698,0.133,0.133}
\definecolor{blue}{rgb}{0,0,1}
\newcommand\encircle[2][]{\tikz[overlay]\node[fill=blue!20,inner sep=2pt, anchor=text, rectangle, rounded corners=1.5mm,#1] {#2};\phantom{#2}}
\definecolor{lightcoral}{rgb}{0.94, 0.5, 0.5}
\definecolor{myblue}{rgb}{0.27,0.52,0.95}
\definecolor{harvestgold}{rgb}{0.85, 0.57, 0.0}

\definecolor{wkred}{RGB}{255, 190, 190}
\definecolor{wkblue}{RGB}{210, 230, 250}
\definecolor{skyblue}{RGB}{117,167,211}

\makeatletter
  \newcommand\figcaption{\def\@captype{figure}\caption}
  \newcommand\tabcaption{\def\@captype{table}\caption}
\makeatother

\usepackage[colorlinks=true, linkcolor=SGAccent, citecolor=SGAccent, urlcolor=SGAccent]{hyperref}
\usepackage{cleveref}

\newcommand{\rev}[1]{#1}

\sgtopheader{%
  \raisebox{-0.26\height}{\includegraphics[height=24.5pt]{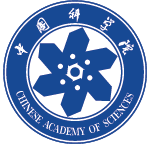}}%
  \hspace{6pt}%
  \raisebox{-0.24\height}{\includegraphics[height=24pt]{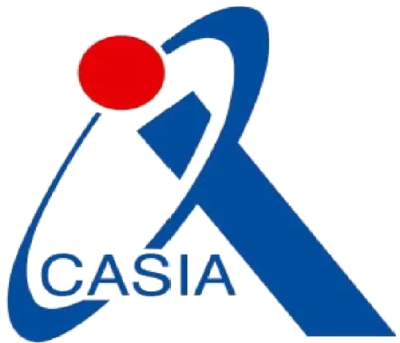}}%
  \hspace{6pt}{\sffamily\normalsize\bfseries\color{SGDark}MAIS, CASIA}%
  \hfill
  \raisebox{-0.15\height}{\includegraphics[height=15pt]{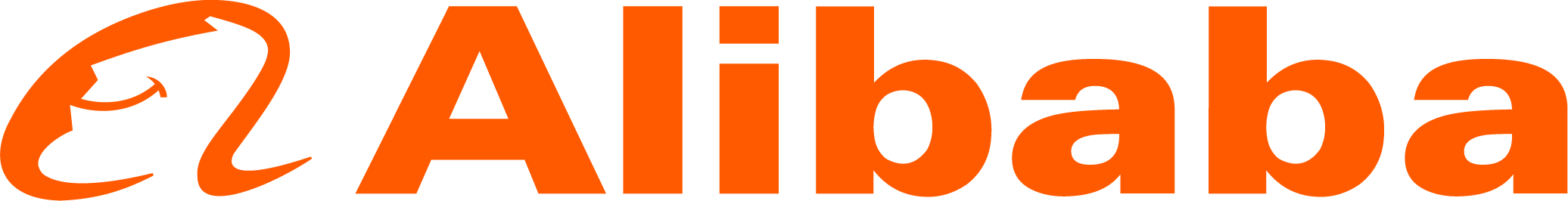}}%
  \hspace{5pt}{\sffamily\normalsize\bfseries\color{SGDark}Token Hub}%
}
\sglogo{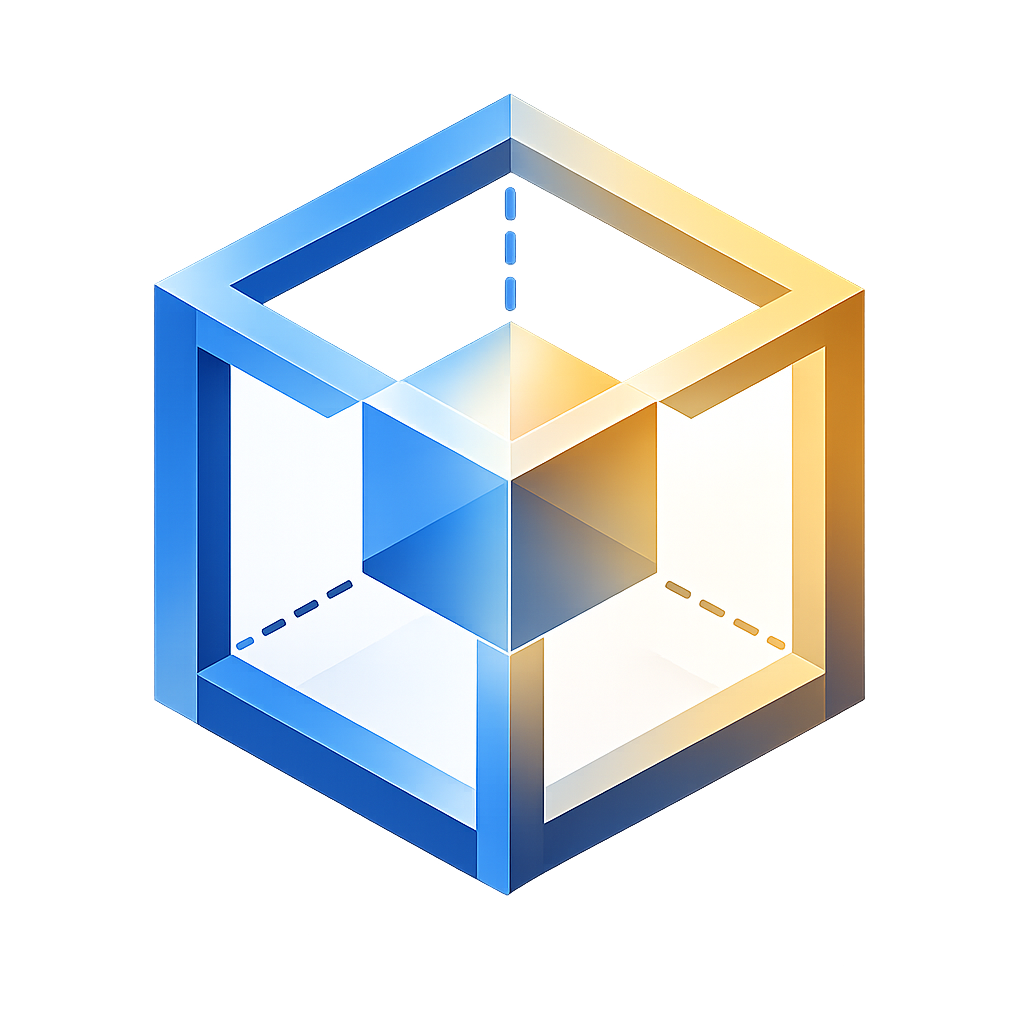}
\sgrunningtitle{SolidGeoGen: Advancing Multimodal Solid-Geometry and Spatial Reasoning through Verifiable Symbolic Generation}

\title{SolidGeoGen: Advancing Multimodal Solid-Geometry and Spatial Reasoning through Verifiable Symbolic Generation}

\author{%
\textbf{Peijie Wang$^{1,2}$, Ming-Liang Zhang$^{3}$, Yingyao Wang$^{3}$, Jun Cao$^{1,2}$, Zhong-Zhi Li$^{1,2}$,} \\
\textbf{Pi Bu$^{3}$, Hongda Sun$^{3}$, Houwen Peng$^{3}$, Fei Yin$^{1,2}$, Cheng-Lin Liu$^{1,2,\dagger}$}%
}

\sgaffils{%
$^{1}$MAIS, Institute of Automation of Chinese Academy of Sciences \\
$^{2}$School of Artificial Intelligence, University of Chinese Academy of Sciences \\
$^{3}$Alibaba Token Hub, Alibaba Group%
}

\sgmeta{%
\raggedright
\sgGlobeIcon\hspace{4pt}\textbf{Project Page:} \href{https://eternal8080.github.io/solidgeogen.github.io/}{\texttt{https://eternal8080.github.io/solidgeogen.github.io/}} \\[2.5pt]
\sgMailIcon\hspace{4pt}\textbf{Emails:} \texttt{wangpeijie2023@ia.ac.cn},\ \texttt{\{fyin, liucl\}@nlpr.ia.ac.cn}%
}

\begin{document}

\input{sec/0_abstract}
\maketitle
\begingroup
\renewcommand\thefootnote{$\dagger$}
\footnotetext{Corresponding author.}
\endgroup

\input{sec/1_intro}
\input{sec/2_related_works}
\input{sec/3_solidgeogen}
\input{sec/5_method}
\input{sec/6_experiments}
\input{sec/7_conclusion}

\bibliography{iclr2027_conference}
\bibliographystyle{iclr2027_conference}

\clearpage
\appendix
\section*{Appendix}
\input{sec/8_appendix}

\end{document}

%% file: math_commands.tex
\usepackage{amsmath,amsfonts,bm}

\def\eqref#1{equation~\ref{#1}}

\def\1{\bm{1}}

\DeclareMathAlphabet{\mathsfit}{\encodingdefault}{\sfdefault}{m}{sl}
\SetMathAlphabet{\mathsfit}{bold}{\encodingdefault}{\sfdefault}{bx}{n}



%% file: sec/0_abstract.tex
\begin{abstract}
Solid geometry requires multimodal large language models (MLLMs) to jointly
interpret 3D structures and perform mathematical and spatial reasoning, yet
high-quality data with aligned diagrams and verifiable solutions remains
scarce. Existing data-generation methods focus primarily on plane geometry, while
solid-geometry problem generation remains limited in both diversity and reliability. We present \textbf{\textsc{SolidGeoGen}}, a symbolic framework for
generating diverse solid-geometry problems with aligned diagrams, formal representations, and verifiable reasoning traces. This design ensures high-quality, internally consistent data for both training and evaluation. Building on \textsc{SolidGeoGen}, we construct \textbf{\textsc{S$^2$Bench}}, a \textbf{S}olid-\textbf{S}patial \textbf{Bench}mark comprising 2,000 problems across ten solid-geometry and spatial-reasoning tasks. We further build \textsc{S$^2$Train}, a training corpus containing 10,000 examples. Leveraging \textsc{S$^2$Train}, we propose \textbf{\textsc{VISTA}}, a
\textbf{V}isual-structure-\textbf{I}nformed and \textbf{S}ymbolic-\textbf{T}race-\textbf{A}ssisted training framework. Extensive evaluation highlights the difficulty of \textsc{S$^2$Bench}: all evaluated
open-source MLLMs achieve below 30\% average accuracy, while even the strongest
proprietary model reaches only 67.2\%. \textsc{VISTA} substantially improves accuracy on \textsc{S$^2$Bench} at both
9B and 27B scales, while achieving consistent gains on external benchmarks for multimodal math reasoning and spatial intelligence. These results demonstrate that symbolic generation can provide scalable and reliable supervision for advancing complex multimodal reasoning in MLLMs.
\end{abstract}

%% file: sec/1_intro.tex
\section{Introduction}
\label{sec:intro}
\textit{``There is no royal road to geometry.'' --- Euclid}\vspace{0.3em}

Geometry plays a fundamental role in mathematics and provides a natural testbed for symbolic and multimodal reasoning~\citep{riemannian,alphageometry}. Based on diagram structure, geometry is categorized into plane and solid geometry~\citep{geoclass}. While plane geometry focuses primarily on two-dimensional entities, solid geometry requires models to perceive and reason over three-dimensional structures and spatial transformations. These characteristics make solid geometry challenging for jointly studying spatial understanding and complex mathematical reasoning. With the  development of MLLMs, substantial progress has been made in plane geometry~\citep{mathverse,pgps9k,geoqa,geosense}; however, current models still struggle with solid geometry. Recent studies reveal a notable gap between MLLMs and human performance on such tasks~\citep{solidgeo,dynasolidgeo}, highlighting solid geometry as an important and underexplored domain for advancing multimodal spatial and mathematical reasoning.

\begin{figure}[t]
    \centering
    \includegraphics[width=0.92\linewidth]{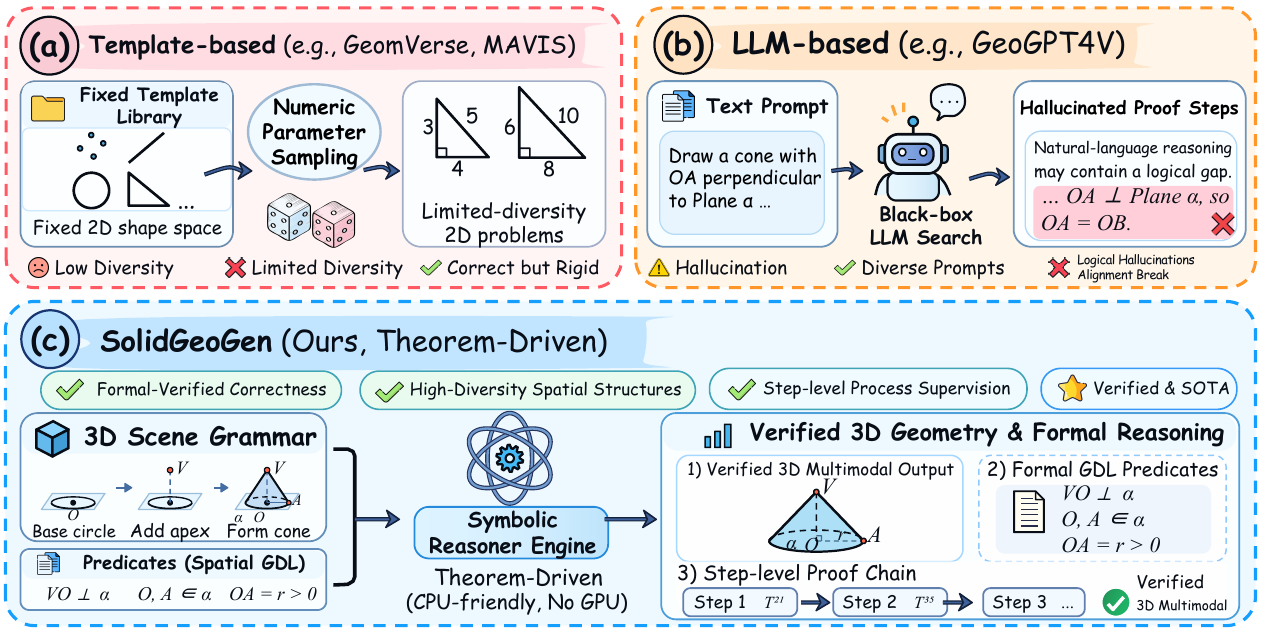}
    \caption{Solid-geometry data generation paradigms. \textsc{SolidGeoGen} combines formal representations, theorem-driven reasoning, and rendering to produce diverse, aligned and verifiable data.}
    \label{fig:generation_paradigms}
\end{figure}

Despite its importance, high-quality data for solid geometry remains scarce. Synthetic data generation has been explored in geometric reasoning, including template-based methods~\citep{geomverse,autogeo,mavis}, LLM-based generation~\citep{geogpt4v,llmgen1}, and symbolic approaches built on formal and theorem systems~\citep{geogen,trustgeogen,r-cot}. These paradigms respectively face limitations in diversity, reasoning reliability, and system complexity, as shown in Figure~\ref{fig:generation_paradigms}. Nevertheless, existing efforts focus predominantly on plane geometry. In contrast, data generation for solid geometry remains at an early stage and faces substantially greater challenges. It requires richer formal representations of three-dimensional primitives and spatial relations, more complex theorem application over interactions among lines, planes, and solids, and faithful rendering of 3D structures into  diagrams~\citep{dynasolidgeo}. These  requirements make it considerably harder to maintain consistency among natural language problems, formal representations, rendered diagrams, answers, and stepwise reasoning traces, thereby limiting the scalability and reliability of solid geometry generation.

To address these challenges, we propose \textbf{\textsc{SolidGeoGen}}, a theorem-driven framework integrating formal representation, symbolic reasoning, verification, and rendering for scalable and reliable solid geometry generation. At its core, \textsc{SolidGeoGen} builds a dedicated formal system for solid geometry, including a typed geometry description language (GDL) for geometric entities, spatial relations, and metric attributes, together with an executable theorem library spanning K-12 to Olympiad-level problems. Beyond conventional geometry calculation, the framework also generates diverse spatial reasoning tasks involving structural relations, projections, folding, and other transformations of 3D  configurations. Unlike LLM-based generators~\citep{llmgen1}, \textsc{SolidGeoGen} derives solutions through explicit theorem application, making each reasoning step grounded in valid geometric principles and directly verifiable. To the best of our knowledge, it is the first theorem-driven symbolic framework for large-scale solid geometry generation, producing aligned natural language problems, formal representations, rendered diagrams, final answers, and step-level reasoning traces. These verifiable outputs provide reliable supervision for training MLLMs on both solid geometry reasoning and broader structured spatial reasoning.

Based on \textsc{SolidGeoGen}, we construct the \textbf{S}olid-\textbf{S}patial \textbf{Bench} (\textbf{\textsc{S$^2$Bench}}), a benchmark comprising 2,000 problems across 10 task categories spanning solid-geometry reasoning and spatial understanding. Extensive evaluation on \textsc{S$^2$Bench} reveals substantial limitations of current MLLMs: all evaluated open-source models achieve below 30\% average accuracy, even the  frontier model GPT-5.6-Sol reaches only 67.2\%, highlighting the challenge of \textsc{S$^2$Bench}. We further build the \textbf{S}olid-\textbf{S}patial \textbf{Train}ing Corpus (\textbf{\textsc{S$^2$Train}}), a training corpus with structured visual descriptions and reasoning traces derived from symbolic deduction. Leveraging \textsc{S$^2$Train}, we propose \textbf{\textsc{VISTA}}, a
\textbf{V}isual-structure-\textbf{I}nformed and
\textbf{S}ymbolic-\textbf{T}race-\textbf{A}ssisted training framework. It uses the corpus's structural hints to synthesize supervised fine-tuning (SFT) data, then improves the resulting models through reinforcement learning (RL). We also explore the effect of on-policy distillation (OPD). \textsc{VISTA} raises average accuracy from 14.0\% to 42.4\% at 9B and from 19.4\% to 50.9\% at 27B. Crucially, the resulting models also show consistent gains on external multimodal mathematical and spatial reasoning benchmarks, demonstrating transfer beyond the synthetic distribution. In summary, our contributions are as follows:

\begin{itemize}[leftmargin=*]

    \item \textbf{Formal Foundation.} We establish a formal foundation for solid geometry, comprising 472 GDL symbols and an executable library of 680 theorem families with 722 branches.

    \item \textbf{Symbolic Generation Framework.} Building on this foundation, we develop \textbf{\textsc{SolidGeoGen}}, a theorem-driven symbolic framework that automatically generates aligned problems, diagrams, formal representations, and step-level reasoning traces for solid geometry and spatial reasoning.

    \item \textbf{Benchmark and Data Resources.} Based on \textsc{SolidGeoGen}, we construct \textbf{\textsc{S$^2$Bench}}, a 2,000-problem benchmark with 10 task categories spanning solid geometry and spatial reasoning, together with \textbf{\textsc{S$^2$Train}}, a multimodal training corpus with structured visual supervision and symbolic reasoning traces. Extensive evaluation reveals substantial limitations of current MLLMs.

    \item \textbf{Training Framework and Models.}
Building on \textsc{S$^2$Train}, we develop \textsc{VISTA}, a symbol-guided training framework, and train models that substantially improve on \textsc{S$^2$Bench} while generalizing to external mathematical and spatial reasoning benchmarks.

\end{itemize}

\begin{table*}[t]
    \centering
    \caption{Comparison of geometry generation frameworks. PG/SG: plane/solid geometry; \textbf{Level:} $\encircle[fill=pink, text=white]{K}$=\underline{K}-12, $\encircle[fill=orange, text=white]{C}$=\underline{C}ompetition. SG FL: solid-geometry formal language; SG Diagram: solid-geometry diagram generation; Verified Steps: generated traces with symbolic/theorem-based step verification.}
    \label{tab:generation_comparison}
    \resizebox{1.0\textwidth}{!}{
    \begin{tabular}{l|c|c|c|c|c|c|c}
        \toprule
        \textbf{Method} 
        & \textbf{Domain} 
        & \textbf{Level}
        & \textbf{Paradigm} 
        & \textbf{SG FL} 
        & \textbf{Theorem Engine} 
        & \textbf{SG Diagram} 
        & \textbf{Verified Steps} \\
        \midrule
        GeomVerse~\citep{geomverse} 
        & PG & \encircle[fill=pink, text=white]{K} 
        & Template-based 
        & \xmark & \xmark & \xmark & \xmark \\
        
        AutoGeo~\citep{autogeo} 
        & PG & \encircle[fill=pink, text=white]{K} 
        & Template-based 
        & \xmark & \xmark & \xmark & \xmark \\
        
        MAVIS~\citep{mavis} 
        & PG & \encircle[fill=pink, text=white]{K} 
        & Template-based 
        & \xmark & \xmark & \xmark & \xmark \\
        
        GeoGPT4V~\citep{geogpt4v} 
        & PG & \encircle[fill=pink, text=white]{K} 
        & LLM-assisted 
        & \xmark & \xmark & \xmark & \xmark \\
        
        MagicGeo~\citep{magicgeo} 
        & PG & \encircle[fill=pink, text=white]{K} 
        & LLM-assisted 
        & \xmark & \xmark & \xmark & \xmark \\

        Socratic-Geo~\citep{llmgen1} 
        & PG & \encircle[fill=pink, text=white]{K}
        & LLM-assisted 
        & \xmark & \xmark & \xmark & \xmark \\
        
        GeoCode~\citep{ssgen2} 
        & PG & \encircle[fill=pink, text=white]{K} \encircle[fill=orange, text=white]{C}
        & Formal/Symbolic  
        & \xmark & \cmark & \xmark & \cmark \\
        
        GeoGen~\citep{geogen} 
        & PG & \encircle[fill=pink, text=white]{K} 
        & Formal/Symbolic 
        & \xmark & \cmark & \xmark & \cmark \\
        
        GeoFM~\citep{geofm} 
        & PG & \encircle[fill=pink, text=white]{K} 
        & Formal/Symbolic 
        & \xmark & \cmark & \xmark & \cmark \\
        
        
        TrustGeoGen~\citep{trustgeogen} 
        & PG & \encircle[fill=pink, text=white]{K} \encircle[fill=orange, text=white]{C}
        & Formal/Symbolic 
        & \xmark & \cmark & \xmark & \cmark \\
        
        NeSyGeo~\citep{nesygeo} 
        & PG & \encircle[fill=pink, text=white]{K} 
        & Formal/Symbolic 
        & \xmark & \cmark & \xmark & \cmark \\
        
        DynaSolidGeo~\citep{dynasolidgeo} 
        & SG & \encircle[fill=pink, text=white]{K} \encircle[fill=orange, text=white]{C}
        & Template-based 
        & \xmark & \xmark & \cmark & \xmark \\
        
        \midrule
        \textbf{\textsc{SolidGeoGen}} (Ours) 
        & SG & \encircle[fill=pink, text=white]{K} \encircle[fill=orange, text=white]{C}
        & Formal/Symbolic 
        & \cmark & \cmark & \cmark & \cmark \\
        \bottomrule
    \end{tabular}}
\end{table*}

%% file: sec/2_related_works.tex
\section{Related Work}

\label{sec:related work}


\paragraph{Geometry Problem Solving.}
MathVerse, MathVision, and We-Math evaluate visual mathematical reasoning~\citep{mathverse,mathvision,wemath}.
MV-MATH~\citep{mvmath} tests whether models can integrate information from multiple images interleaved with text.
In geometry, GeoQA, UniGeo, and GGBench assess diagram understanding and reasoning~\citep{geoqa,unigeo,ggbench}.
Inter-GPS, G-LLaVA, GeoX, and GNS tackle geometry problems through instruction tuning or neuro-symbolic reasoning~\citep{intergps,gllava,geox,gns}.
In BiNSGPS~\citep{binsgps}, an MLLM uses feedback from a symbolic solver to correct inconsistent formal representations or propose auxiliary hypotheses when deduction stalls.
Most geometry solvers focus on plane geometry. Solid geometry additionally requires reasoning about 3D structures, projections, unfolding, and spatial angles.
SolidGeo and Hilbert-Geo show that current MLLMs still struggle with these tasks~\citep{solidgeo,hilbertgeo}.

\paragraph{Geometry Problem Generation.}
GeomVerse, AutoGeo, and MAVIS synthesize geometry data through procedural templates or rule-based engines~\citep{geomverse,autogeo,mavis}. LLM-assisted methods, including GeoGPT4V, MagicGeo, and Socratic-Geo, further improve flexibility through instruction augmentation or plotting-code supervision~\citep{geogpt4v,magicgeo,llmgen1}.
To support symbolic verification of generated content~\citep{r-cot,chen-etal-2026-savant}, geometry generators such as GeoGen, GeoFM, TrustGeoGen, and NeSyGeo combine formal representations with theorem-guided reasoning~\citep{geogen,geofm,trustgeogen,nesygeo,ssgen2}.
However, these methods remain predominantly focused on plane geometry, with formal systems and rendering pipelines designed around 2D primitives and planar theorems. DynaSolidGeo extends generation to solid geometry through numerical rewriting of seed templates, but remains limited in diversity and automation~\citep{dynasolidgeo}.
Hilbert-Geo~\citep{hilbertgeo} \emph{solves} solid-geometry problems by parsing a given question and diagram into formal conditions and applying geometric theorems.
Building on this formal foundation, \textsc{SolidGeoGen} addresses \emph{problem generation}: it constructs the question, diagram, formal conditions, and reference solution from a shared geometric configuration.
Symbolic replay checks whether the recorded rules yield the proposed answer.
For spatial tasks such as folding and voxel counting, typed predicates link the results of task-specific executors to formal targets.
Table~\ref{tab:generation_comparison} compares these frameworks.

%% file: sec/3_solidgeogen.tex
\section{SolidGeoGen: Verifiable Symbolic Generation}
\label{sec:solidgeogen}

\begin{figure*}[t]
    \centering
    \includegraphics[width=1.0\linewidth]{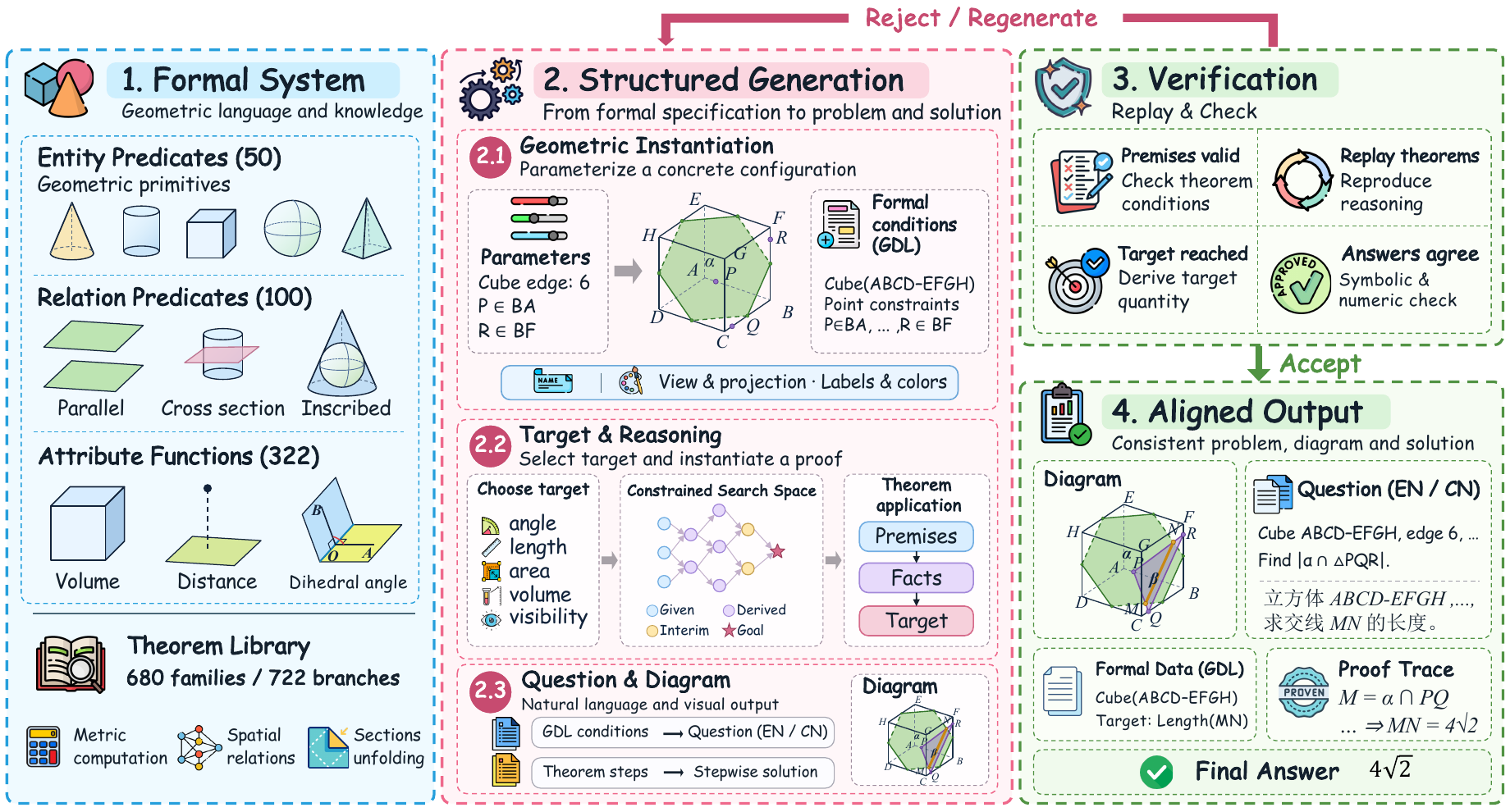}
    \caption{Overview of the \textsc{SolidGeoGen} framework. Built on a solid-geometry formal system and executable theorem library, \textsc{SolidGeoGen} performs geometric structure instantiation, theorem-driven symbolic reasoning, diagram-text rendering and validation to produce aligned solid geometry data with formal representations, final answers, and reasoning traces.}
    \label{fig:framework}
\end{figure*}

We present \textbf{\textsc{SolidGeoGen}}, a theorem-grounded framework for generating
multimodal solid-geometry problems with executable formal semantics. Unlike
pipelines that independently synthesize a question, an answer, and a diagram,
\textsc{SolidGeoGen} constructs all modalities from shared geometric parameters. Each
generated instance is represented as
\begin{equation}
    \mathcal{P}=(q,\mathcal{C},g,a,\tau,I),
    \label{eq:problem-instance}
\end{equation}
where $q$ is the natural-language question, $\mathcal{C}$ is a set of formal
geometric conditions, $g$ is the target, $a$ is the reference answer, $\tau$ is
the structured reasoning trace, and $I$ is the rendered diagram. \textsc{SolidGeoGen}
consists of three components: a formal system for solid geometry, a structured
generation engine, and a symbolic replay and validation procedure. This design makes correctness and cross-modal alignment explicit constraints of generation, yielding high-quality multimodal instances.

\subsection{Solid-Geometry Formal System}
\label{sec:formal-system}

\paragraph{Formal Representation.}
We represent a solid-geometry problem using a typed geometry description
language (GDL) comprising entity predicates, relation predicates, and attribute
functions.
Entity predicates declare geometric objects such as spheres, cuboids, prisms,
and pyramids. Relation predicates encode incidence, coplanarity, parallelism,
perpendicularity, tangency, and inscribed or circumscribed configurations.
Attribute functions associate geometric objects with symbolic quantities,
including lengths, areas, volumes, distances, angles, and ratios. Using these
symbols, the condition set $\mathcal{C}$ contains either geometric
predicates, such as $\operatorname{Perpendicular}(AB,CD)$, or symbolic
equalities over geometric attributes, such as
$\operatorname{Length}(AB)=\ell$. A formal problem is defined as
\begin{equation}
    \mathcal{F}=(\mathcal{C},g),\qquad
    \mathcal{C}=
    \mathcal{C}_{\mathrm{con}}
    \cup\mathcal{C}_{\mathrm{text}}
    \cup\mathcal{C}_{\mathrm{img}},
    \label{eq:formal-problem}
\end{equation}
where $\mathcal{C}_{\mathrm{con}}$, $\mathcal{C}_{\mathrm{text}}$, and
$\mathcal{C}_{\mathrm{img}}$ encode construction constraints, textual givens,
and image-grounded facts, respectively. The target $g$ specifies a
geometric relation or the value of an attribute expression.

\paragraph{Executable Theorem System.}
Let $\mathcal{T}$ denote the theorem system. Each $r\in\mathcal{T}$ is
represented as
\begin{equation}
    r:\quad
    \phi_1\land\cdots\land\phi_m
    \Rightarrow
    \{\psi_1,\ldots,\psi_n\},
    \label{eq:theorem-rule}
\end{equation}
where each $\phi_i$ is a premise and each $\psi_j$ is a conclusion, expressed
as either a typed geometric predicate or an algebraic constraint. Given a
grounding under which all premises are satisfied by the symbolic state,
the conclusions are inserted together with their premises and theorem
provenance.

The theorem system combines generic Euclidean rules for metric computation,
similarity, and coordinate-vector reasoning with specific knowledge of
spatial relations, cross-sections, composite solids, and folding/unfolding. A
unified rule interface enables geometric deduction and symbolic equation
solving within a single provenance-preserving derivation. See Appendix~\ref{app:formal-system} for more details. 

\subsection{Structured Solid-Geometry Generation}
\label{sec:structured-generation}

\paragraph{Geometric Structure Instantiation.}
Geoparsing~\citep{geoparsing} uses a unified formal language to parse diagrams
in plane and solid geometry. Our generation schema $G$ instead samples geometric
parameters $\theta$ and jointly constructs a formal condition set
$\mathcal{C}$ and a rendering specification $\rho$:
\begin{equation}
    (\mathcal{C},\rho)=G(\theta),\qquad \theta\in\Theta_G,
    \label{eq:problem-instantiation}
\end{equation}
where $\Theta_G$ is the admissible parameter domain and $\rho$ specifies the
geometry to be rendered. For example, a cylinder schema samples
$\theta=(r,h)$ and records the resulting radius and height consistently in
both $\mathcal{C}$ and $\rho$. The domain $\Theta_G$ excludes invalid or
degenerate configurations before construction. For discrete spatial tasks,
$\theta$ may instead specify a voxel configuration
 or orientation state.


\paragraph{Target and Reasoning Construction.}
Given $\mathcal{C}$, the generator selects a target $g$ that is well-defined and
solvable under the instantiated conditions. We denote candidate solution
construction by $\operatorname{Construct}_{\mathcal{T}}$, which grounds and applies a \rev{schema-specified} sequence of theorem rules from $\mathcal{T}$ to the entities in
$\mathcal{C}$, records the derived conclusions, and evaluates the resulting
symbolic expressions:
\begin{equation}
    (\widetilde{a},\tau)
    =\operatorname{Construct}_{\mathcal{T}}(\mathcal{C},g),
    \label{eq:candidate-construction}
\end{equation}
where $\widetilde{a}$ is the candidate answer, $\tau$ is the reasoning trace,
and $\tau_{\mathcal{T}}=(r_1,\ldots,r_K)$ denotes its theorem reasoning steps. In the released generator, each schema predefines the target expression and reference rule composition, while instance generation automatically grounds and evaluates them without searching over alternative proofs. For
closed-form problems, the rules in $\tau_{\mathcal{T}}$ introduce equations
from which $\widetilde{a}$ is evaluated symbolically. Enumeration and
state-transition tasks instead invoke a deterministic executor, whose
operations are recorded in $\tau$ and linked to $\mathcal{C}$ by a typed task
predicate. The theorem subtrace is later replayed by the validator in
Section~\ref{sec:solver-validation}.


\paragraph{Question and Diagram Generation.}
We denote controlled text realization by $\operatorname{Text}$ and geometric
diagram generation by $\operatorname{Render}$. They produce the question and
diagram as
\begin{equation}
    q=\operatorname{Text}(\mathcal{C},g),\qquad
    I=\operatorname{Render}(\rho;\nu),
    \label{eq:multimodal-realization}
\end{equation}
where $\operatorname{Text}$ selects conditions from $\mathcal{C}$ and expresses
them together with the target $g$ using controlled language templates, while
$\operatorname{Render}$ projects $\rho$ under viewpoint and layout parameters
$\nu$. The specification $\rho$ maps the image-grounded conditions in
$\mathcal{C}_{\mathrm{img}}$ to visual elements such as points, cross-sections,
colors, tick marks, and arrows. Because $\mathcal{C}$ and $\rho$ are jointly
instantiated from the same parameters $\theta$, the question, diagram, and
formal representation remain mutually consistent. They form the candidate
instance
$\widetilde{\mathcal{P}}=(q,\mathcal{C},g,\widetilde{a},\tau,I)$ passed to symbolic replay and validation. Further details are provided in Appendix~\ref{app:structured-generation}.


\subsection{Symbolic Replay and Validation}
\label{sec:solver-validation}

The generation schema records formal conditions and a rule sequence, while separately evaluating a candidate answer. Validation completes this process
by executing the recorded rules in the symbolic solver and comparing the
resulting target value with the candidate answer. This checks whether the
generated solution agrees with its formal representation.
Further details and worked examples are provided in
Appendix~\ref{app:validation-example}.

Starting from $\mathcal{C}_0=\mathcal{C}$, the solver replays the instantiated
theorem steps $\tau_{\mathcal{T}}=(r_1,\ldots,r_K)$:
\begin{equation}
    \mathcal{C}_i
    =\mathcal{C}_{i-1}\cup
    \operatorname{Apply}_{\mathcal{T}}(r_i,\mathcal{C}_{i-1}),
    \qquad i=1,\ldots,K,
    \label{eq:symbolic-replay}
\end{equation}
where $\operatorname{Apply}_{\mathcal{T}}$ adds a rule's conclusions only
when its premises hold. An inapplicable rule contributes no conclusions,
and replay continues. After replay, the solver obtains
$a_{\mathrm{sym}}=\operatorname{Solve}(g\mid\mathcal{C}_K)$.
The candidate passes the answer check only if
\begin{equation}
    a_{\mathrm{sym}}\ \text{is defined},
    \qquad
    a_{\mathrm{sym}}\simeq\widetilde{a},
    \label{eq:answer-consistency}
\end{equation}
where $\simeq$ denotes exact symbolic equality or numerical agreement within tolerance. Candidates failing either condition are discarded. For an accepted candidate, we retain $a=\widetilde{a}$ as the reference answer in $\mathcal{P}$. For executor-based solutions, solver replay checks the formal connection between encoded computational results and the target $g$, \rev{while the exact executor performs the underlying spatial computation.} The underlying
computations and theorem definitions are assessed through separate audits using coordinate geometry, vector algebra, or exact enumeration, and shared generation parameters and batch-level visual inspection support diagram consistency.

\begin{figure*}[t]
    \centering
    \includegraphics[width=1.0\linewidth]{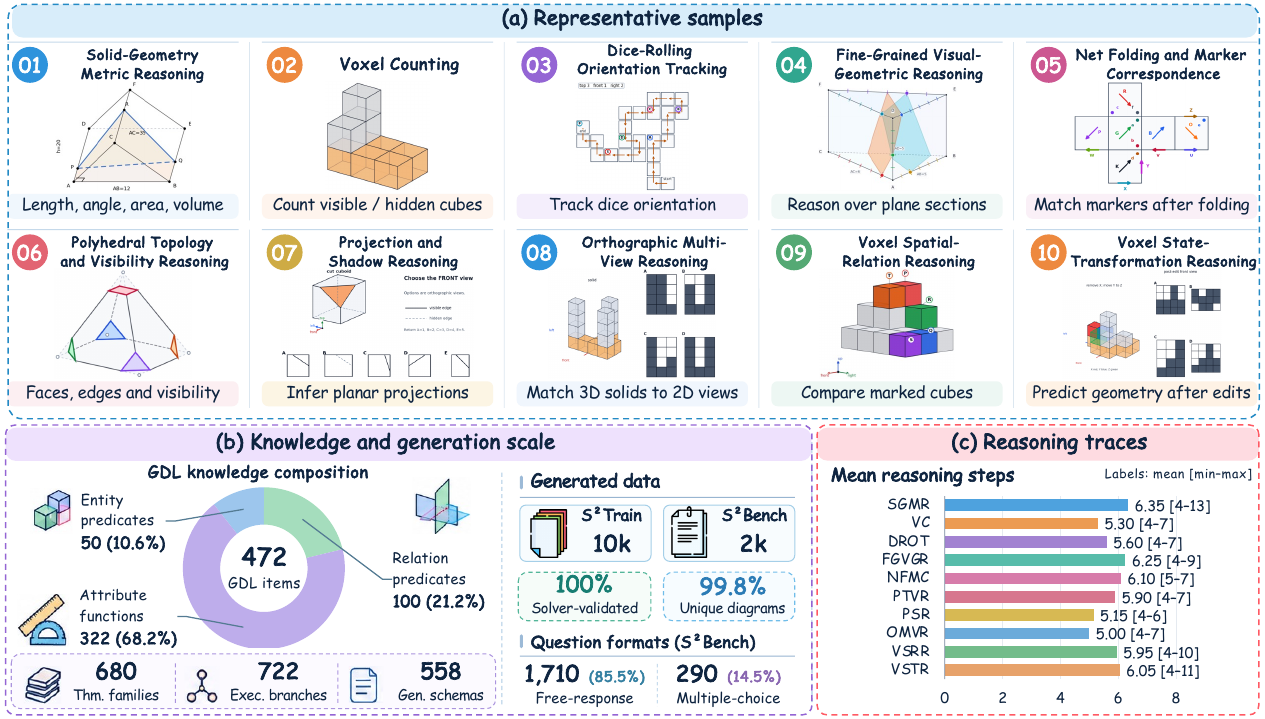}
    \caption{Overview of \textsc{SolidGeoGen}: (a) representative samples across
    ten task categories, (b) symbolic knowledge and dataset statistics, and
    (c) benchmark reasoning-trace lengths.}
    \label{fig:samples_overview}
\end{figure*}

\subsection{Constructing \textsc{S$^2$Bench} and \textsc{S$^2$Train}}

\label{sec:dataset-construction}

Using validated instances, we construct \textbf{\textsc{S$^2$Bench}}, a balanced
benchmark comprising 2,000 problems across ten task categories:
\emph{Solid-Geometry Metric Reasoning} (SGMR), \emph{Voxel Counting} (VC),
\emph{Dice-Rolling Orientation Tracking} (DROT), \emph{Fine-Grained
Visual-Geometric Reasoning} (FGVGR), \emph{Net Folding and Marker
Correspondence} (NFMC), \emph{Polyhedral Topology and Visibility Reasoning}
(PTVR), \emph{Projection and Shadow Reasoning} (PSR), \emph{Orthographic
Multi-View Reasoning} (OMVR), \emph{Voxel Spatial-Relation Reasoning} (VSRR),
and \emph{Voxel State-Transformation Reasoning} (VSTR). During evaluation,
models receive only the original question and diagram. We separately construct
\textsc{S$^2$Train}, a training corpus comprising 10,000 examples augmented with structured visual descriptions and theorem-grounded reasoning traces.
Figure~\ref{fig:samples_overview} presents representative examples and summarizes key dataset statistics. All examples pass solver replay and task-specific deterministic
checks, ensuring instance correctness; see
Appendix~\ref{app:case-example} for illustrative cases.

We promote diversity at the level of geometric structure rather than surface
wording. Samples are stratified by task family and generation schema, with
variation in their parameters, answers, and reasoning paths. To prevent
train--test leakage, each problem is mapped to a canonical record containing
its task family, geometric structure, measurements, and queried target. Object
names and task-preserving symmetries are normalized, so rotated voxel
assemblies or vertex-renamed cuboids are treated as the same problem. Formal
conditions and reasoning traces are compared to detect duplicates across
representations. Any training candidate matching a \textsc{S$^2$Bench}
example under these checks is removed, \rev{yielding zero exact-record and normalized structural overlap across all ten tasks;} further details are provided in Appendix~\ref{app:data-decontamination}.

%% file: sec/5_method.tex
\section{The \textsc{VISTA} Training Framework}

\label{sec:method}

\begin{figure*}[t]
    \centering
    \includegraphics[width=1.0\linewidth]{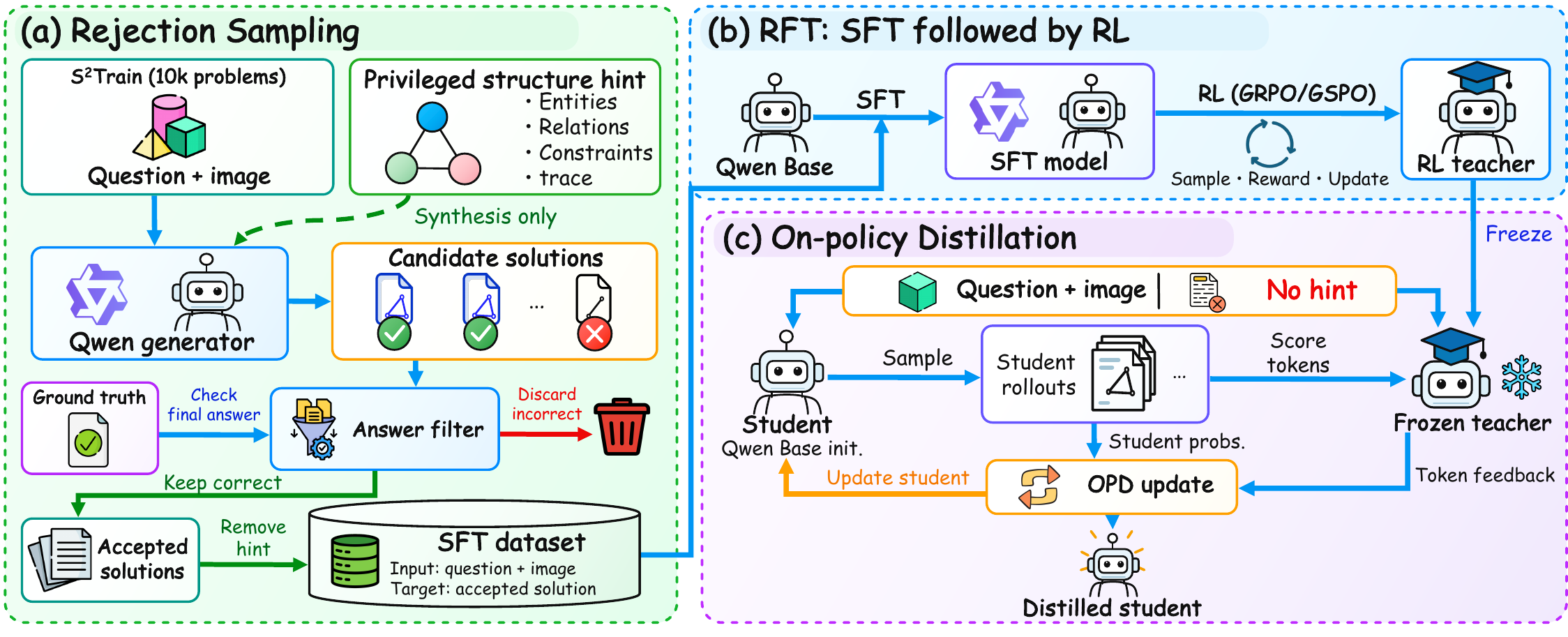}
    \caption{Overview of the \textsc{VISTA} training framework: (a) privileged visual-structure and
symbolic-trace guidance synthesizes hint-free SFT data through rejection
sampling, (b) SFT followed by RL optimizes the policy, and
(c) reverse-KL OPD is additionally explored for policy transfer.}
    \label{fig:training_pipeline}
\end{figure*}

We present \textbf{\textsc{VISTA}}, a \textbf{V}isual-structure-\textbf{I}nformed and
\textbf{S}ymbolic-\textbf{T}race-\textbf{A}ssisted training framework shown in
Figure~\ref{fig:training_pipeline}. It uses privileged visual-structure
descriptions and symbolic traces to synthesize hint-free supervised fine-tuning
(SFT) data, then improves the resulting models through reinforcement learning
 with verifiable rewards (RLVR). We additionally explore reverse-KL on-policy
distillation (OPD) to transfer the learned policy.

\subsection{Symbol-Guided Training Data Synthesis}
\label{sec:data_synthesis}

For each generated instance $\mathcal{P}$, we take $x=(q,I)$ as the
multimodal input and derive two privileged hints:
$h_v=\operatorname{Hint}_v(\mathcal{C})$ from the formal conditions and
$h_r=\operatorname{Hint}_r(\tau)$ from the symbolic trace. The former describes
geometric entities, relations, and constraints, while the latter expresses the
reasoning steps encoded in $\tau$. A teacher model samples candidate solutions using this privileged guidance,
and we construct the SFT dataset by retaining evaluator-approved solutions:
\begin{equation}
    \mathcal{D}_{\mathrm{SFT}}
    =\left\{(x,y)\ \middle|\
    y\sim\pi_{\mathrm{teach}}(\cdot\mid x,h_v,h_r),\;
    \operatorname{Eval}(y,a)=1\right\},
    \label{eq:sft_data}
\end{equation}
where $\operatorname{Eval}(y,a)=1$ indicates that the extracted final answer
from $y$ matches the reference answer $a$. Neither hint exposes $a$, which is used solely for verification; for Voxel Counting, where enumerating voxels could reveal the count, responses are sampled from $(q,I)$ without hints. Since only $(x,y)$ is retained,
trained models receive the original question and image without privileged
guidance during training and inference.

\subsection{Model Post-Training}
\label{sec:model_post_training}

\paragraph{Supervised Fine-Tuning.}
We optimize the standard language-modeling objective
\begin{equation}
    \mathcal{L}_{\mathrm{SFT}}
    =-\mathbb{E}_{(x,y)\sim\mathcal{D}_{\mathrm{SFT}}}
    \left[\frac{1}{|y|}\sum_{t=1}^{|y|}
    \log\pi_\theta(y_t\mid x,y_{<t})\right].
    \label{eq:sft_loss}
\end{equation}

\paragraph{Reinforcement Learning with Verifiable Rewards.}
Starting from the SFT policy, we use the binary final-answer reward
$r(x,y)=\mathbf{1}[\operatorname{Eval}(y,a)=1]$. For each prompt, rewards from
$G$ sampled responses are normalized within the group to obtain
$\widehat A_i$. GRPO~\citep{deepseekmath} then optimizes
\begin{equation}
    \mathcal{L}_{\mathrm{GRPO}}
    =-\mathbb{E}\!\left[\frac{1}{G}\sum_{i=1}^{G}\frac{1}{|y_i|}
    \sum_t\min\!\left(\rho_{i,t}\widehat A_i,
    \operatorname{clip}(\rho_{i,t},1-\varepsilon,1+\varepsilon)
    \widehat A_i\right)\right],
    \label{eq:grpo_loss}
\end{equation}
where $\rho_{i,t}=\pi_\theta(y_{i,t}\mid x,y_{i,<t})/
\pi_{\mathrm{old}}(y_{i,t}\mid x,y_{i,<t})$. We also study
GSPO~\citep{gspo}, which performs importance weighting and clipping at the
sequence level.

\paragraph{Reverse-KL On-Policy Distillation.}
We also study OPD~\citep{on_policy_distillation}, which minimizes reverse KL
to a fixed teacher along student-sampled trajectories, with
$s_t=(x,y_{<t})$:
\begin{equation}
    \mathcal{L}_{\mathrm{OPD}}
    =\mathbb{E}_{\substack{x\sim\mathcal{D},\,
                           y\sim\pi_\theta(\cdot\mid x)}}
    \left[\frac{1}{|y|}\sum_t
    D_{\mathrm{KL}}\!\left(
    \pi_\theta(\cdot\mid s_t)\,\Vert\,\pi_T(\cdot\mid s_t)
    \right)\right].
    \label{eq:opd_loss}
\end{equation}

%% file: sec/6_experiments.tex
\section{Experiments}
\label{sec:experiments}

\subsection{Experimental Setup}
\label{sec:experimental_setup}
We evaluate 21 representative LLMs and MLLMs on \textsc{S$^2$Bench},
reporting per-task accuracy, overall accuracy, and average token usage. We
further assess out-of-domain generalization on seven benchmarks spanning
mathematical reasoning and spatial intelligence. For post-training, we adopt
Qwen3.5-9B and Qwen3.5-27B~\citep{qwen3.5} as base models. For SFT, both are
trained on 32 GPUs with a maximum sequence length of 32,768 and a global batch
size of 64, using learning rates of $5\times10^{-5}$ and $2\times10^{-5}$,
respectively. We implement RLVR with GRPO and GSPO using
ROLL~\citep{roll}, and OPD with the k1 reverse-KL estimator.


\begin{table*}[t]
\centering
\caption{Performance of existing models on \textsc{S$^2$Bench}. We report accuracy (\%) across ten reasoning tasks, together with overall accuracy and average token usage. The best and second-best accuracy results are shown in bold and underlined, respectively.}
\label{tab:main_results}
\begingroup
\setlength{\tabcolsep}{3pt}
\renewcommand{\arraystretch}{1.02}
\definecolor{sggroupblue}{RGB}{232,243,251}
\newcommand{\sgbest}[1]{\textbf{#1}}
\newcommand{\sgsecond}[1]{\underline{#1}}
\newcommand{\sgmodel}[2]{%
  \raisebox{-0.20\height}{%
    \includegraphics[width=0.32cm,height=0.32cm,keepaspectratio]{images/model_logos/#1.png}%
  }\hspace{0.30em}#2%
}
\newcommand{\sggroupheader}[1]{%
  \rowcolor{sggroupblue}\multicolumn{13}{c}{\bfseries\itshape #1}\\[-0.15em]
}
\scriptsize
\begin{adjustbox}{width=\textwidth, center}
\begin{tabular}{@{}l|*{10}{c}|c|c@{}}
\toprule[1.1pt]
\textbf{Model}
  & \textbf{SGMR}
  & \textbf{VC}
  & \textbf{DROT}
  & \textbf{FGVGR}
  & \textbf{NFMC}
  & \textbf{PTVR}
  & \textbf{PSR}
  & \textbf{OMVR}
  & \textbf{VSRR}
  & \textbf{VSTR}
  & \shortstack{\textbf{Overall}}
  & \shortstack{\textbf{Avg.}\textbf{tokens}} \\
\midrule

\sggroupheader{LLMs (Text-only)}
\sgmodel{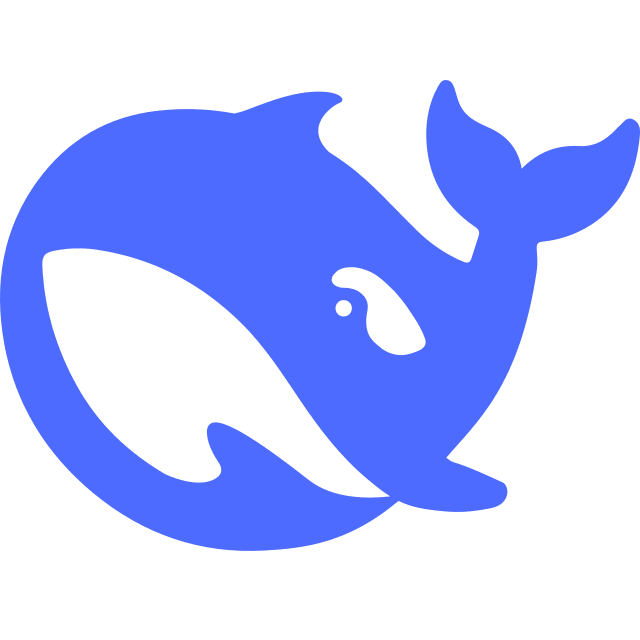}{DeepSeek-V4-Flash}
  & 19.5 & 0.0 & 0.0 & 0.0 & 0.0 & 0.5 & 28.0 & 17.5 & 0.0 & 2.0 & 6.8 & 27,482 \\
\sgmodel{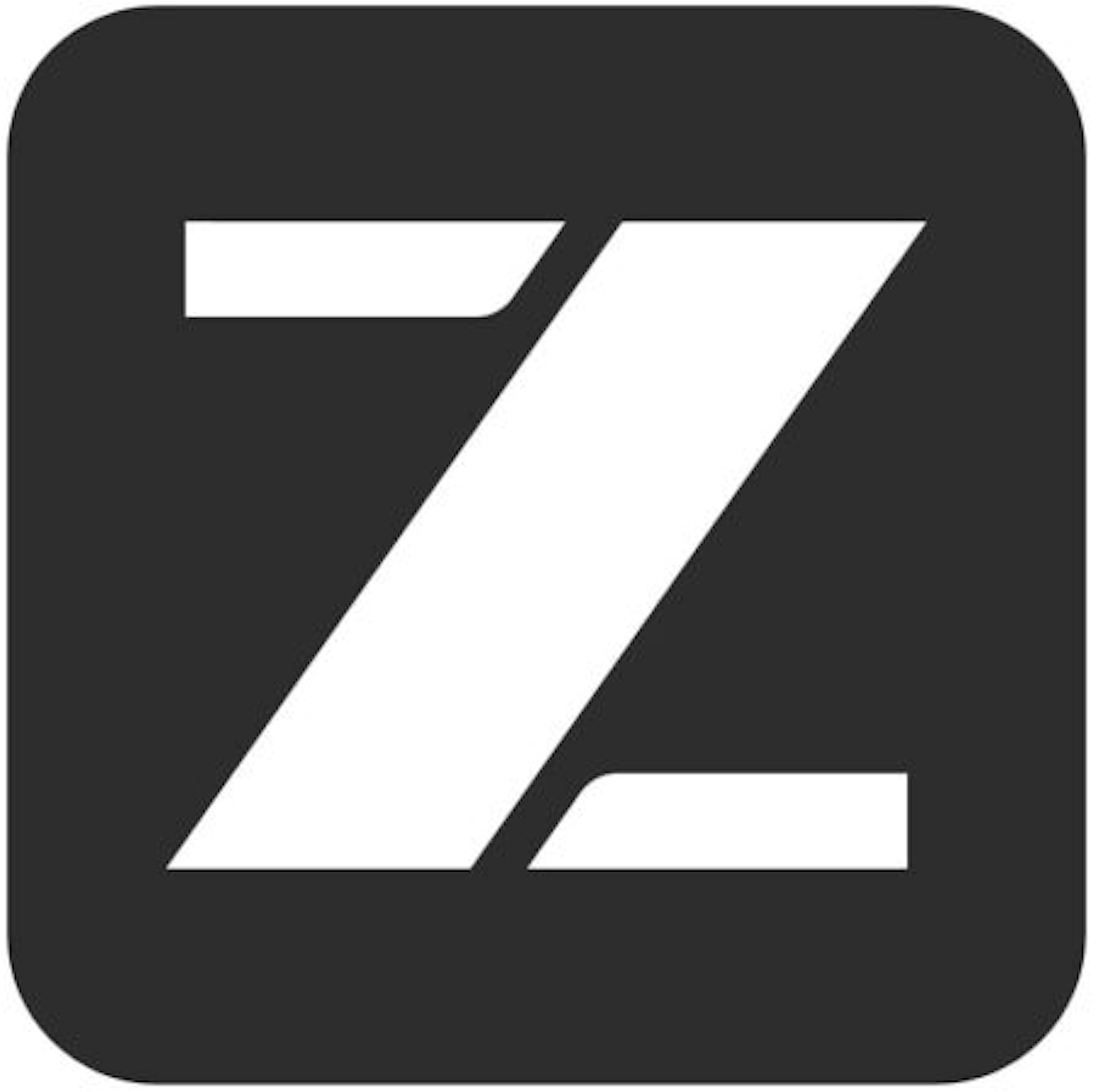}{GLM-5.2}
  & 27.5 & 0.5 & 0.5 & 0.0 & 0.0 & 0.0 & 25.5 & 19.0 & 0.5 & 1.5 & 7.5 & 13,152 \\

\midrule
\sggroupheader{Frontier Proprietary MLLMs (Text + Image)}
\sgmodel{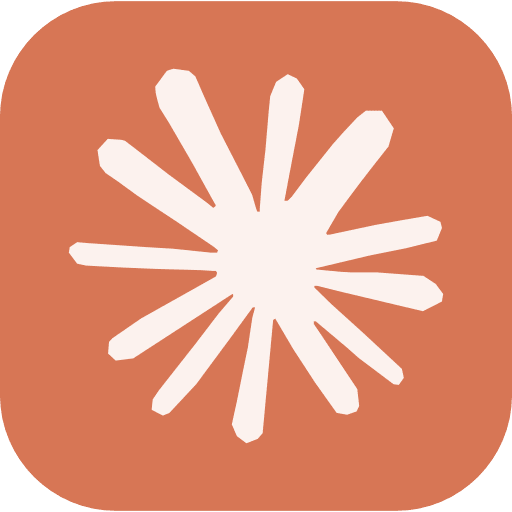}{Claude-Opus-4.8}
  & \sgbest{99.0} & 25.0 & 17.0 & 52.0 & 34.5 & 19.5 & 40.0 & 44.0 & 10.0 & 9.0 & 35.0 & 9,297 \\
\sgmodel{anthropic}{Claude-Sonnet-5}
  & 97.0 & 30.0 & 29.0 & \sgbest{91.5} & 5.0 & 43.5 & 45.0 & 47.0 & 7.0 & 3.0 & 39.8 & 16,644 \\
\sgmodel{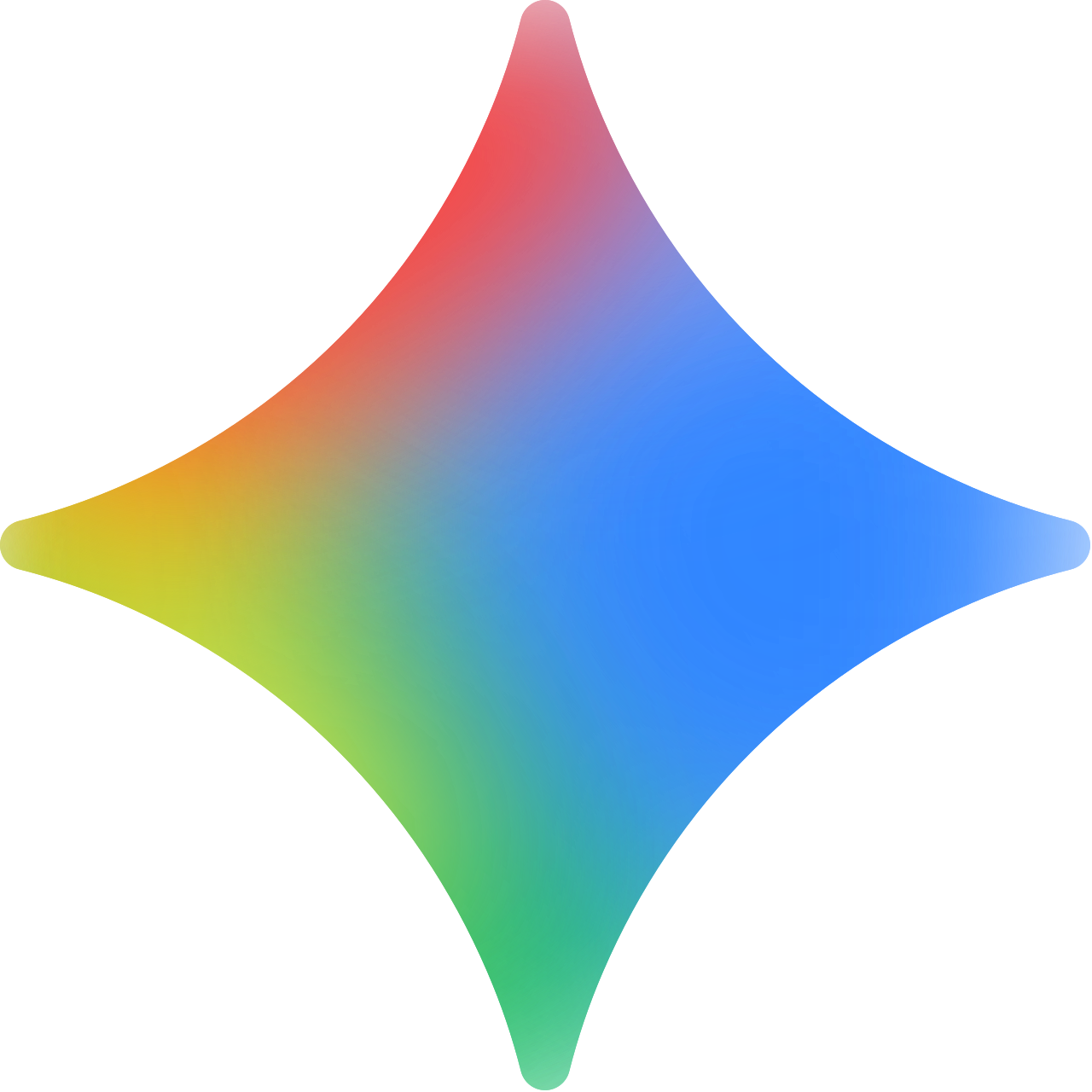}{Gemini-3.5-Flash}
  & 96.0 & 43.5 & 19.0 & 18.5 & 53.5 & 51.0 & 49.0 & 59.0 & 16.5 & 8.0 & 41.4 & 23,652 \\
\sgmodel{gemini}{Gemini-3.7-Flash}
  & 94.0 & \sgsecond{54.0} & 33.0 & 18.0 & \sgsecond{73.5} & \sgsecond{54.5} & 57.5 & 60.0 & 15.0 & 14.5 & 47.4 & 8,979 \\
\sgmodel{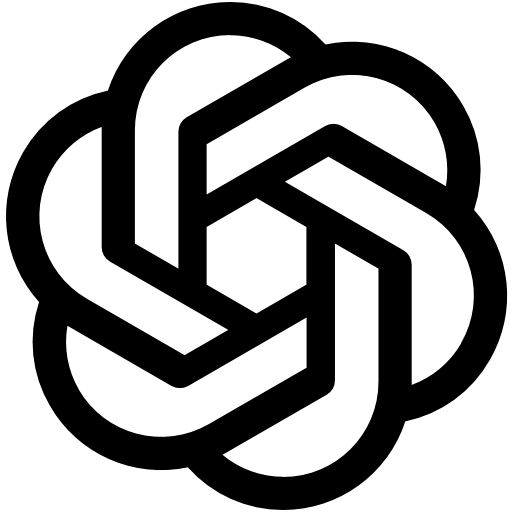}{GPT-5.6-Terra}
  & 79.5 & 49.0 & 32.0 & 44.0 & 23.0 & 34.5 & 55.5 & 52.5 & 29.0 & 11.0 & 41.0 & 4,663 \\


\sgmodel{openai}{GPT-5.5}
  & 97.0 & 43.5 & 61.0 & 65.0 & \sgbest{80.0} & 53.0 & 70.0 & \sgbest{74.5} & 13.5 & 13.0 & 57.0 & 7,013 \\
\sgmodel{openai}{GPT-6-Sol}
  & 96.0 & \sgbest{57.0} & \sgbest{71.0} & \sgsecond{81.5} & 35.0 & \sgbest{58.0} & \sgbest{77.0} & \sgsecond{66.5} & \sgsecond{69.5} & \sgbest{54.0} & \sgsecond{66.5} & 3,497 \\
\sgmodel{openai}{GPT-5.6-Sol}
  & 96.0 & 52.5 & \sgsecond{63.5} & 78.0 & 64.0 & \sgbest{58.0} & \sgsecond{76.0} & 65.5 & \sgbest{74.0} & \sgsecond{44.5} & \sgbest{67.2} & 4,023 \\

\midrule
\sggroupheader{Open-source MLLMs (Text + Image)}
\sgmodel{qwen}{Qwen2.5-VL-72B}
  & 3.5 & 9.0 & 0.0 & 0.0 & 0.0 & 0.0 & 14.0 & 23.5 & 3.0 & 0.0 & 5.3 & 1,688 \\
\sgmodel{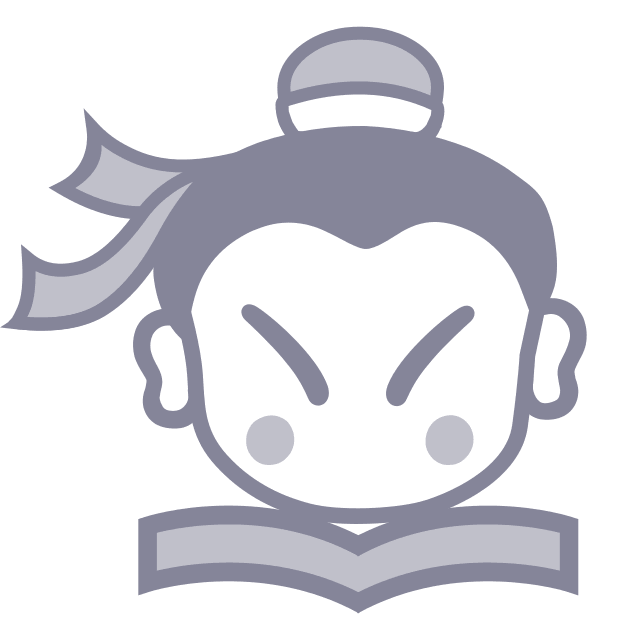}{InternVL3.5-38B}
  & 2.0 & 31.0 & 0.0 & 0.0 & 0.0 & 1.0 & 12.5 & 10.5 & 1.5 & 0.0 & 5.8 & 7,338 \\
\sgmodel{qwen}{Qwen3-VL-32B}
  & 29.0 & 31.5 & 2.0 & 0.0 & 0.0 & 3.5 & 18.5 & 29.0 & 4.5 & 1.5 & 11.9 & 8,198 \\
\sgmodel{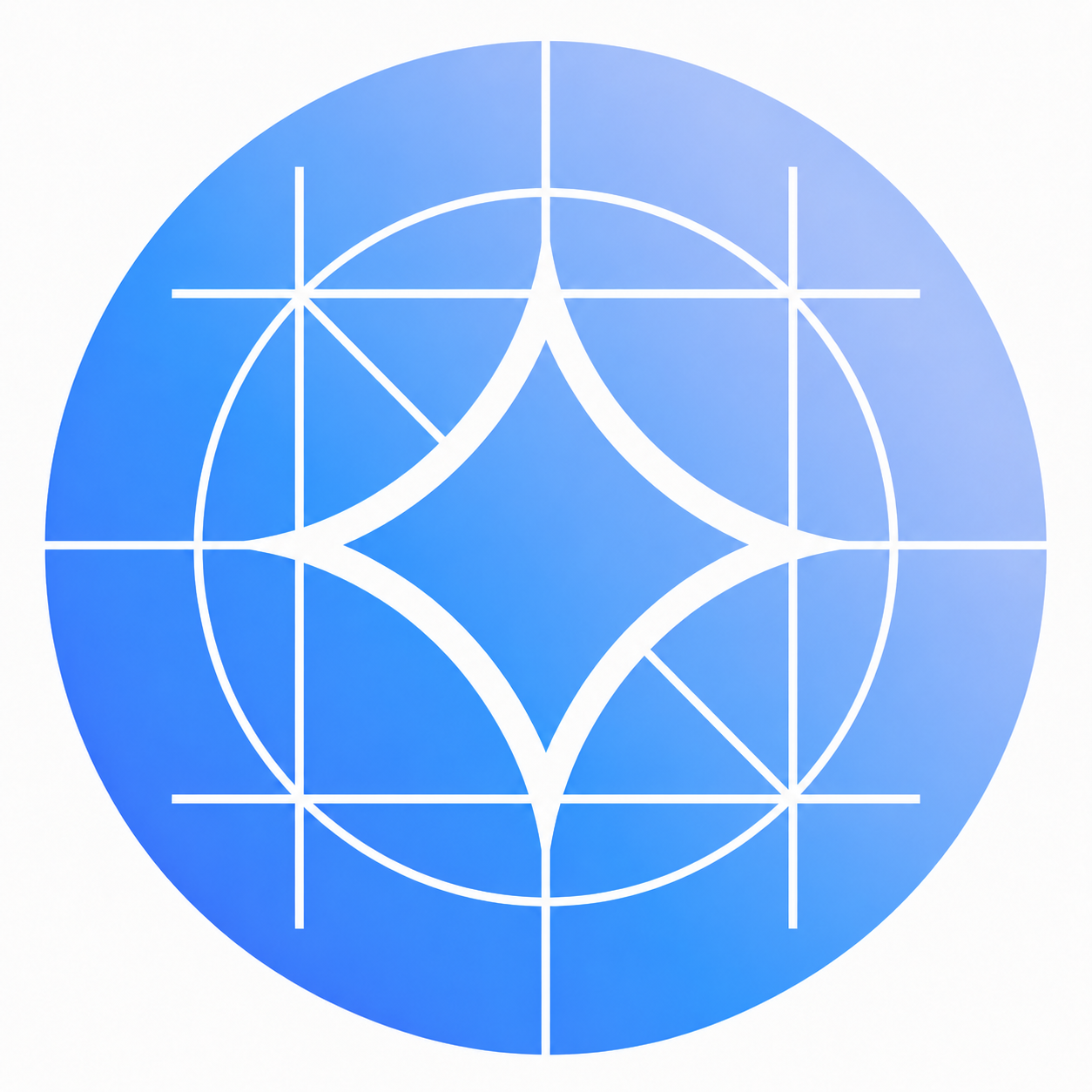}{Gemma4-26B-A4B}
  & 42.0 & 36.5 & 1.0 & 0.0 & 0.5 & 3.0 & 20.5 & 23.5 & 2.5 & 1.0 & 13.1 & 4,664 \\
\sgmodel{qwen}{Qwen3.5-9B}
  & 48.5 & 28.5 & 0.5 & 0.0 & 0.0 & 6.0 & 22.0 & 25.0 & 3.5 & 6.0 & 14.0 & 12,313 \\
\sgmodel{gemma_gpt-2}{Gemma4-31B}
  & 29.0 & 36.0 & 3.5 & 1.0 & 1.5 & 4.0 & 23.5 & 34.5 & 6.5 & 3.5 & 14.3 & 2,127 \\
\sgmodel{qwen}{Qwen3.5-27B}
  & 59.5 & 31.5 & 5.5 & 0.0 & 0.0 & 9.0 & 41.5 & 32.0 & 5.0 & 10.5 & 19.4 & 11,826 \\
\sgmodel{qwen}{Qwen3.5-397B-A17B}
  & 66.0 & 45.0 & 1.5 & 0.0 & 0.0 & 7.5 & 32.5 & 34.0 & 5.0 & 3.5 & 19.5 & 16,646 \\
\sgmodel{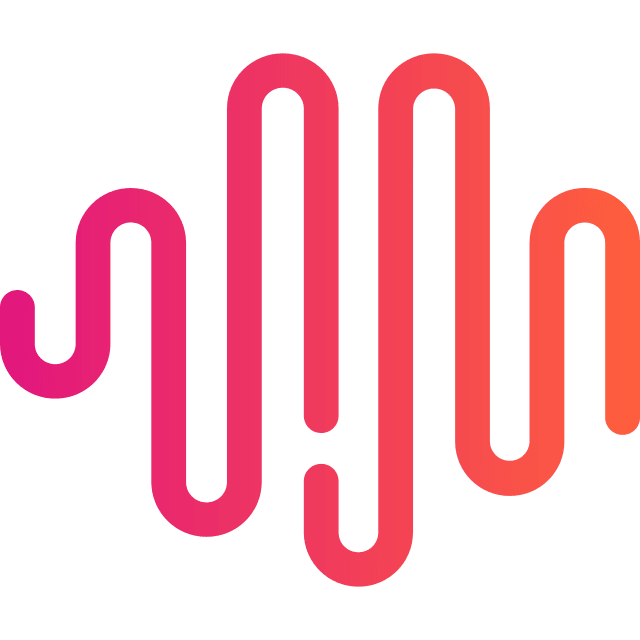}{Minimax M3}
  & 96.0 & 23.0 & 4.0 & 0.0 & 0.5 & 13.0 & 32.5 & 34.0 & 5.5 & 4.0 & 21.3 & 75,286 \\
\sgmodel{qwen}{Qwen3.8-27B}
  & 67.5 & 49.5 & 13.5 & 25.5 & 5.0 & 21.5 & 38.0 & 49.5 & 9.0 & 5.0 & 28.4 & 8,343 \\
\sgmodel{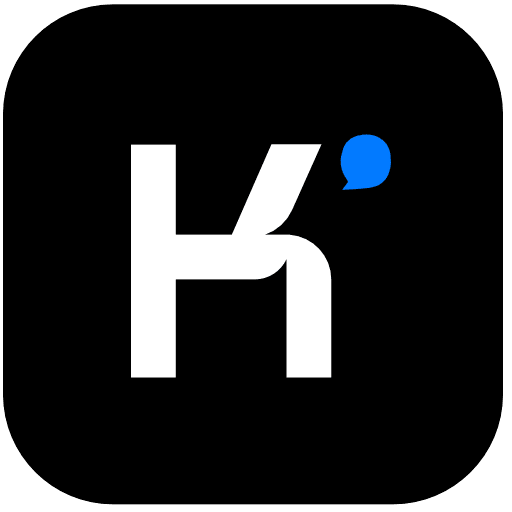}{Kimi-K2.6}
  & \sgsecond{98.5} & 34.5 & 10.5 & 1.0 & 4.5 & 16.5 & 54.5 & 53.5 & 6.0 & 4.5 & 28.4 & 48,105 \\

\bottomrule[1.1pt]
\end{tabular}
\end{adjustbox}
\endgroup
\end{table*}

\newpage
\begin{table}[!t]
\centering
\caption{Training and ablation results on \textsc{S$^2$Bench}. Panel (a)
compares the base, VISTA-SFT, VISTA-RL, and VISTA-OPD models; Panel (b)
evaluates direct GRPO/GSPO without SFT initialization. Bold marks the best accuracy per model scale
in Panel (a).}
\label{tab:training_ablation}
\begingroup
\setlength{\tabcolsep}{3pt}
\renewcommand{\arraystretch}{1.02} 
\definecolor{trainpanelblue}{RGB}{232,243,251}
\newcommand{\trainmodel}[1]{%
  \raisebox{-0.20\height}{%
    \includegraphics[width=0.32cm,height=0.32cm,keepaspectratio]{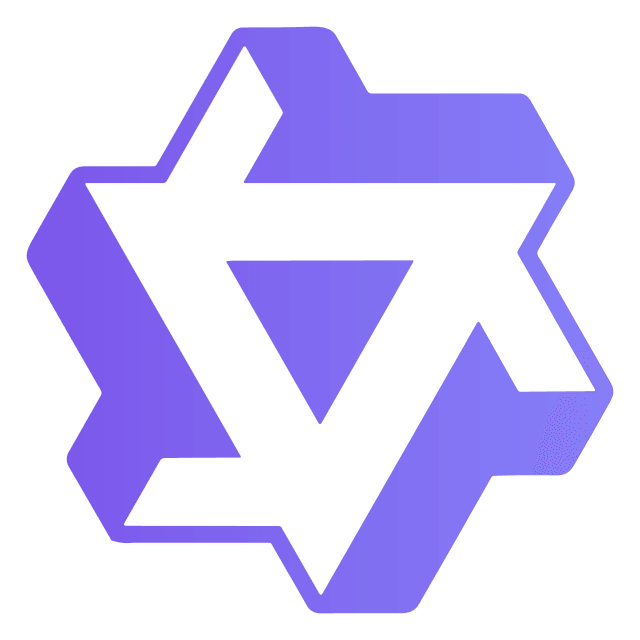}%
  }\hspace{0.25em}#1%
}
\newcommand{\vistamodel}[1]{%
  \raisebox{-0.20\height}{%
    \includegraphics[width=0.32cm,height=0.32cm,keepaspectratio]{images/model_logos/logo.png}%
  }\hspace{0.25em}#1%
}
\newcommand{\trainpanel}[1]{%
  \rowcolor{trainpanelblue}\multicolumn{14}{c}{\bfseries #1}\\[-0.10em]
}
\scriptsize
\begin{adjustbox}{width=\textwidth, center}
\begin{tabular}{@{}c|l|*{10}{c}|c|c@{}}
\toprule
\textbf{Scale}
  & \textbf{Training Recipe}
  & \textbf{SGMR}
  & \textbf{VC}
  & \textbf{DROT}
  & \textbf{FGVGR}
  & \textbf{NFMC}
  & \textbf{PTVR}
  & \textbf{PSR}
  & \textbf{OMVR}
  & \textbf{VSRR}
  & \textbf{VSTR}
  & \textbf{Overall}
  & \shortstack{\textbf{Avg.}\textbf{Tokens}} \\
\midrule
\trainpanel{(a) Main Training Results}
\multirow{4}{*}{\rotatebox[origin=c]{90}{\textbf{9B}}}
  & \trainmodel{Qwen3.5-9B (Base)}        & 48.5 & 28.5 &  0.5 &  0.0 &  0.0 &  6.0 & 22.0 & 25.0 &  3.5 &  6.0 & 14.0 & 12,313 \\
  & \vistamodel{VISTA-SFT-9B}      & 62.5 & 38.0 & 12.0 & 51.5 &  \textbf{4.0} & \textbf{15.5} & 35.5 & 55.0 & 37.5 & 64.0 & 37.6 & 11,415 \\
  & \vistamodel{VISTA-RL-9B}       & \textbf{66.5} & 48.5 & \textbf{26.5} & \textbf{59.5} &  3.5 & \textbf{15.5} & \textbf{38.0} & \textbf{57.5} & \textbf{40.5} & \textbf{67.5} & \textbf{42.4} & 11,276 \\
  & \vistamodel{VISTA-OPD-9B} & 51.0 & \textbf{53.5} &  3.5 & 19.5 &  0.0 &  5.5 & 24.0 & 49.0 & 35.0 & 46.0 & 28.7 & 10,934 \\
\cmidrule(lr){1-14}
\multirow{4}{*}{\rotatebox[origin=c]{90}{\textbf{27B}}}
  & \trainmodel{Qwen3.5-27B (Base)}       & 59.5 & 31.5 &  5.5 &  0.0 &  0.0 &  9.0 & 41.5 & 32.0 &  5.0 & 10.5 & 19.4 & 11,826 \\
  & \vistamodel{VISTA-SFT-27B}     & 61.0 & 58.5 & 21.0 & 61.0 &  5.5 & \textbf{24.0} & 32.5 & 61.0 & 48.0 & 64.0 & 43.7 & 11,556 \\
  & \vistamodel{VISTA-RL-27B}       & \textbf{75.5} & \textbf{66.0} & \textbf{37.0} & \textbf{75.5} &  \textbf{7.5} & 18.0 & \textbf{44.5} & \textbf{64.0} & \textbf{50.0} & \textbf{71.0} & \textbf{50.9} & 10,940 \\
    & \vistamodel{VISTA-OPD-27B} & 63.5 & 61.0 & 10.5 & 24.5 &  1.0 &  9.0 & 44.0 & 59.0 & 38.5 & 40.5 & 35.2 & 10,420 \\

\midrule
\trainpanel{(b) Direct-RL Controls (Without SFT Initialization)}
\multirow{2}{*}{\rotatebox[origin=c]{90}{\textbf{9B}}}
  & \trainmodel{Direct GRPO}              & 64.0 & 29.5 &  1.5 &  0.0 &  0.0 &  5.0 & 29.5 & 30.5 &  4.5 &  4.5 & 16.9 & 16,021 \\
  & \trainmodel{Direct GSPO}              & 67.0 & 29.0 &  1.0 &  0.0 &  0.0 &  5.0 & 27.5 & 29.5 &  5.0 &  2.0 & 16.6 & 11,297 \\
\cmidrule(lr){1-14}
\multirow{2}{*}{\rotatebox[origin=c]{90}{\textbf{27B}}}
  & \trainmodel{Direct GRPO}              & 81.5 & 33.0 &  4.5 &  0.0 &  0.0 &  9.5 & 46.5 & 31.5 &  4.0 & 11.5 & 22.2 & 13,613 \\
  & \trainmodel{Direct GSPO}              & 81.5 & 30.0 &  6.0 &  0.0 &  0.5 &  8.5 & 46.5 & 34.5 &  6.5 &  6.5 & 22.1 & 13,873 \\
\bottomrule
\end{tabular}
\end{adjustbox}
\endgroup
\end{table}

\subsection{Evaluation of Existing Models}
\label{sec:benchmark_evaluation}

\begin{wrapfigure}{r}{0.48\textwidth}
  \centering
  \includegraphics[width=\linewidth]{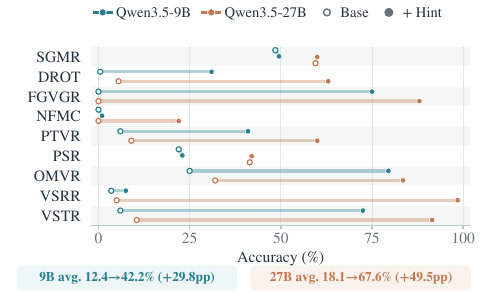}
  \caption{Effect of combined privileged hints across nine tasks, excluding VC.}
  \label{fig:visual_hint}
\end{wrapfigure}
Table~\ref{tab:main_results} evaluates existing models on \textsc{S$^2$Bench}.
The results reveal three key findings. First, the benchmark remains highly
challenging and relies strongly on visual reasoning: text-only models achieve
below 10\% average accuracy, all evaluated open-source MLLMs remain below 30\%,
and only GPT-5.6-Sol and GPT-6-Sol exceed 60\%. Second, models
struggle most on tasks requiring the construction or transformation of spatial
states. Most open-source models score near zero on NFMC and VSTR and remain
weak on VSRR and VC, while frontier models also vary substantially. Third,
models perform considerably better on calculation-intensive tasks such as
SGMR, where some open-source models exceed 90\%. This contrast suggests
the primary bottleneck is not geometric calculation, but fine-grained
visual perception and spatial reasoning over 3D structures.

\subsection{Training Results and Analysis}
\label{sec:training_results}

\paragraph{Motivating analysis: privileged hints.}
We conduct a pilot study by providing both the visual hint $h_v$ and
reasoning hint $h_r$ alongside the original input. Figure~\ref{fig:visual_hint}
shows that the combined hints raise nine-task average accuracy from 12.4\% to
42.2\% at 9B and from 18.1\% to 67.6\% at 27B. The decomposition in
Appendix~\ref{app:visual_hint} shows that $h_v$ accounts for most gains\rev{---raising Qwen3.5-27B to 64.3\%, whereas $h_r$ adds +1.1 points alone and +3.3 atop $h_v$---indicating that $h_v$ supports \emph{visual-structural recovery} while $h_r$ guides the subsequent derivation.} These results identify fine-grained visual perception and 3D structural
interpretation as major bottlenecks. Because the hints contain privileged cues,
\textsc{VISTA} uses them only for supervision synthesis; trained models receive
only the original question and image.

\paragraph{Training results.}
Panel (a) of Table~\ref{tab:training_ablation} summarizes our training
results. VISTA-SFT raises average accuracy from 14.0\% to 37.6\% at 9B and from
19.4\% to 43.7\% at 27B, with particularly large gains on FGVGR, OMVR, VSRR,
and VSTR. This indicates that privileged symbolic guidance is especially
effective for reconstructing or transforming 3D structure. Starting from the
SFT checkpoints, answer-based GRPO adds 4.8 and 7.2 points, reaching 42.4\% and
50.9\%, respectively, while slightly reducing average token usage. We also
study OPD using the corresponding VISTA-RL models as teachers and base models
as students. OPD raises average accuracy from 14.0\% to 28.7\% at 9B and from
19.4\% to 35.2\% at 27B. OPD transfers useful reasoning capabilities but remains less effective than staged SFT-to-RL training.

\paragraph{Ablation: role of SFT initialization.}
Panel (b) of Table~\ref{tab:training_ablation} isolates the effect of SFT
initialization. Direct GRPO/GSPO improves the base models only modestly,
reaching 16.9\%/16.6\% at 9B and 22.2\%/22.1\% at 27B, whereas the staged
models in Panel (a) achieve 42.4\% and 50.9\%. Category-level results further
show that direct RL mainly improves tasks already accessible to the base
models, while SFT-then-RL produces broader gains. This confirms that
symbol-guided SFT provides an effective initialization for RL on
\textsc{S$^2$Bench}.

\subsection{Out-of-Domain Generalization}
\label{sec:ood_generalization}

We evaluate transfer beyond \textsc{S$^2$Bench} on seven external benchmarks
covering \rev{human-authored or seed-curated} multimodal mathematical reasoning~\citep{mathvision,dynasolidgeo,
hilbertgeo,solidgeo} and \rev{real-world or mixed-scene} spatial intelligence~\citep{mindcube,mmsi,3dsrbench}.
As shown in Table~\ref{tab:ood_generalization}, VISTA-RL performs best overall,
improving average accuracy over the corresponding base models by 4.6 and 5.0
points at 9B and 27B, respectively. Gains on mathematical reasoning are
consistent but moderate (0.8--3.5 points\rev{; mean +1.9/+2.5}), whereas improvements on spatial
intelligence are more substantial\rev{ (mean +8.3 at both scales)}: +14.2/+14.6 points on MindCube,
+7.2/+6.5 on MMSI, and +3.6/+3.7 on 3DSRBench. These results demonstrate
effective transfer \rev{to human-crafted geometry problems and real-world spatial scenes.}

\begin{table*}[t]
\centering
\caption{Out-of-domain accuracy (\%) on several external multimodal math reasoning and
spatial-intelligence benchmarks. Bold indicates the best result within each model scale.}
\label{tab:ood_generalization}
\begingroup
\setlength{\tabcolsep}{5pt}
\renewcommand{\arraystretch}{1.08}
\newcommand{\oodxmodel}[1]{%
  \raisebox{-0.20\height}{%
    \includegraphics[width=0.32cm,height=0.32cm,keepaspectratio]{images/model_logos/qwen.png}%
  }\hspace{0.30em}#1%
}
\newcommand{\oodvistamodel}[1]{%
  \raisebox{-0.20\height}{%
    \includegraphics[width=0.32cm,height=0.32cm,keepaspectratio]{images/model_logos/logo.png}%
  }\hspace{0.30em}#1%
}
\scriptsize
\begin{adjustbox}{width=\textwidth, center}
\begin{tabular}{@{}c|l|cccccccc@{}}
\toprule
\multirow{2}{*}{\textbf{Scale}}
  & \multirow{2}{*}{\textbf{Model}}
  & \multicolumn{4}{c}{\textbf{Multimodal Math Reasoning}}
  & \multicolumn{3}{c}{\textbf{Spatial Perception \& Intelligence}}
  & \multicolumn{1}{c}{\textbf{Overall}} \\
\cmidrule(lr){3-6}\cmidrule(lr){7-9}\cmidrule(lr){10-10}
  & & \textbf{MathVision}
  & \shortstack{\textbf{Dyna}\textbf{SolidGeo}}
  & \shortstack{\textbf{SolidFGeo2K}}
  & \textbf{SolidGeo}
  & \textbf{MindCube}
  & \textbf{MMSI}
  & \textbf{3DSRBench}
  & \shortstack{\textbf{Avg.}\textbf{Acc.}} \\
\midrule
\multirow{4}{*}{\rotatebox[origin=c]{90}{\textbf{9B}}}
  & \oodxmodel{Qwen3.5-9B (Base)}
  & 65.1 & 54.4 & 40.9 & 38.7 & 42.4 & 32.6 & 65.1 & 48.5 \\
  & \oodvistamodel{VISTA-SFT-9B}
  & 66.0 & 55.8 & 41.5 & 38.9 & 54.1 & 37.7 & 67.6 & 51.7 \\
  & \oodvistamodel{VISTA-RL-9B}
  & \textbf{67.3} & \textbf{57.2} & \textbf{42.6} & 39.5
  & \textbf{56.6} & \textbf{39.8} & \textbf{68.7} & \textbf{53.1} \\
  & \oodvistamodel{VISTA-OPD-9B}
  & 66.2 & 56.3 & 42.2 & \textbf{40.2} & 48.7 & 35.1 & 67.8 & 50.9 \\
\cmidrule(lr){1-10}
\multirow{4}{*}{\rotatebox[origin=c]{90}{\textbf{27B}}}
  & \oodxmodel{Qwen3.5-27B (Base)}
  & 68.1 & 60.6 & 39.9 & 40.2 & 52.5 & 35.7 & 67.0 & 52.0 \\
  & \oodvistamodel{VISTA-SFT-27B}
  & 69.2 & 62.3 & 41.7 & 40.8 & 64.8 & 40.3 & 69.8 & 55.6 \\
  & \oodvistamodel{VISTA-RL-27B}
  & \textbf{70.6} & \textbf{64.1} & \textbf{42.6} & \textbf{41.6}
  & \textbf{67.1} & \textbf{42.2} & \textbf{70.7} & \textbf{57.0} \\
  & \oodvistamodel{VISTA-OPD-27B}
  & 70.0 & 63.6 & 42.0 & \textbf{41.6} & 60.2 & 38.4 & 68.9 & 55.0 \\

\bottomrule
\end{tabular}
\end{adjustbox}
\endgroup
\end{table*}

%% file: sec/7_conclusion.tex
\section{Conclusion}
\label{sec:conclusion}

We presented \textsc{SolidGeoGen}, a theorem-driven symbolic framework for
generating aligned solid-geometry problems, diagrams, formal representations,
and verifiable reasoning traces. Using this framework, we constructed
\textsc{S$^2$Bench} and \textsc{S$^2$Train} to evaluate and improve multimodal
solid-geometry and spatial reasoning. Our evaluation shows that current MLLMs
struggle more with fine-grained visual perception and 3D structural reasoning
than with geometric calculation. \textsc{VISTA} converts privileged
visual-structure descriptions and symbolic traces into training supervision,
substantially improving in-domain performance while generalizing effectively
to external multimodal mathematical and spatial-reasoning benchmarks. These
results demonstrate that formal systems can provide scalable and reliable
supervision for multimodal reasoning. Future work will extend theorem
coverage and diagram diversity toward more complex real-world 3D settings.

%% file: sec/8_appendix.tex

\section{Benchmark Difficulty in Context}
\label{app:benchmark-difficulty}

\begin{figure}[h]
  \centering
  \includegraphics[width=0.66\linewidth]{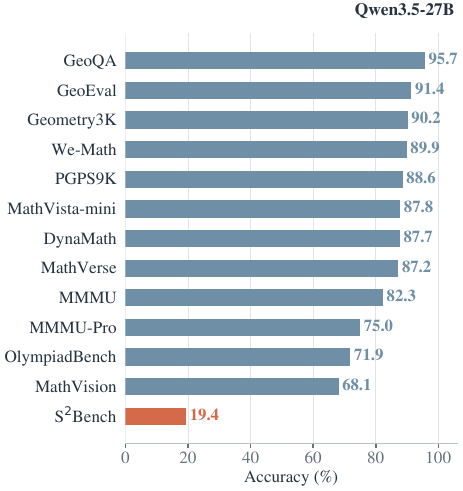}
  \caption{Accuracy of Qwen3.5-27B across established multimodal mathematical
reasoning benchmarks and \textsc{S$^2$Bench}. The substantially lower
\textsc{S$^2$Bench} score highlights the demands of fine-grained visual
perception and complex 3D spatial reasoning.}
  \label{fig:benchmark-difficulty}
\end{figure}

Several established plane-geometry and multimodal mathematical-reasoning
benchmarks now yield high accuracy for strong MLLMs, reducing their ability to
differentiate progress near the upper end. Figure~\ref{fig:benchmark-difficulty}
contextualizes \textsc{S$^2$Bench} using the same Qwen3.5-27B model across
general multimodal mathematical-reasoning benchmarks~\citep{mathvista,
mathvision,dynamath,mmmu,mmmupro,olympiadbench,wemath,mathverse} and
geometry-focused benchmarks~\citep{geoeval,geoqa,pgps9k,intergps}.
The model achieves 82.3--95.7\% on nine established benchmarks and
68.1--75.0\% on three more challenging benchmarks, but only 19.4\% on
\textsc{S$^2$Bench}. Although scores across benchmarks are not strictly
comparable because their tasks and evaluation protocols differ, this contrast
shows that \textsc{S$^2$Bench} probes a substantially more challenging regime
of fine-grained visual interpretation and complex mathematical and spatial
reasoning. This underscores the value of \textsc{S$^2$Bench} for tracking progress in
complex multimodal reasoning.

\input{sec/8_appendix_formal_system}
\input{sec/8_structured_generation}
\input{sec/8_solver_validation}
\input{sec/8_dataset_diversity}

\input{sec/8_appendix_benchmark_cases}

\section{Privileged Structural Hint Analysis}
\label{app:visual_hint}

Table~\ref{tab:visual_hint_full} compares the visual hint $h_v$, reasoning hint
$h_r$, and their combination across all ten tasks. The decomposition shows
that $h_v$ contributes most of the improvement, while $h_r$ alone yields only
small gains and no improvement on VC, DROT, FGVGR, NFMC, VSRR, or VSTR.

We exclude Voxel Counting (VC) from Figure~\ref{fig:visual_hint} and its macro
average because a useful visual-structure hint must enumerate the relevant
objects or occupied voxels, which can reveal the answer. Projection and Shadow
Reasoning (PSR) remains included; the combined hints yield modest gains from
22.0\% to 23.0\% at 9B and from 41.5\% to 42.0\% at 27B. Complete results,
including VC, are reported below for transparency.

For clarity, the table uses the following task names: Solid-Geometry Metric
Reasoning (SGMR), Voxel Counting (VC), Dice-Rolling Orientation Tracking
(DROT), Fine-Grained Visual-Geometric Reasoning (FGVGR), Net Folding and
Marker Correspondence (NFMC), Polyhedral Topology and Visibility Reasoning
(PTVR), Projection and Shadow Reasoning (PSR), Orthographic Multi-View
Reasoning (OMVR), Voxel Spatial-Relation Reasoning (VSRR), and Voxel
State-Transformation Reasoning (VSTR).

\begin{table*}[h]
\centering
\caption{Ablation of privileged visual and reasoning hints on the ten
\textsc{S$^2$Bench} tasks. We compare the base input with the visual hint
$h_v$, reasoning hint $h_r$, and their combination. Overall denotes the
ten-task macro-average. VC results involving $h_v$ are leakage-prone and are
reported only for analysis. Bold indicates the best result within each model
scale.}
\label{tab:visual_hint_full}
\begingroup
\setlength{\tabcolsep}{3.2pt}
\renewcommand{\arraystretch}{1.06}
\scriptsize
\begin{adjustbox}{width=\textwidth, center}
\begin{tabular}{@{}c|l|*{10}{c}|c@{}}
\toprule
\textbf{Scale}
  & \textbf{Prompt}
  & \textbf{SGMR}
  & \textbf{VC}
  & \textbf{DROT}
  & \textbf{FGVGR}
  & \textbf{NFMC}
  & \textbf{PTVR}
  & \textbf{PSR}
  & \textbf{OMVR}
  & \textbf{VSRR}
  & \textbf{VSTR}
  & \textbf{Overall} \\
\midrule
\multirow{4}{*}{\textbf{9B}}
  & Base
  & 48.5 & 28.5 & 0.5 & 0.0 & 0.0 & 6.0 & 22.0
  & 25.0 & 3.5 & 6.0 & 14.0 \\
  & $+h_v$
  & 49.0 & 90.0 & 29.0 & 70.0 & 0.5 & 38.5 & 23.0
  & 75.0 & 7.0 & 68.0 & 45.0 \\
  & $+h_r$
  & 49.0 & 28.5 & 0.5 & 0.0 & 0.0 & 8.0 & \textbf{23.5}
  & 29.0 & 3.5 & 6.0 & 14.8 \\
  & $+h_v+h_r$
  & \textbf{49.5} & \textbf{99.5} & \textbf{31.0} & \textbf{75.0}
  & \textbf{1.0} & \textbf{41.0} & 23.0 & \textbf{79.5}
  & \textbf{7.5} & \textbf{72.5} & \textbf{48.0} \\
\cmidrule(lr){1-13}
\multirow{4}{*}{\textbf{27B}}
  & Base
  & 59.5 & 31.5 & 5.5 & 0.0 & 0.0 & 9.0 & 41.5
  & 32.0 & 5.0 & 10.5 & 19.4 \\
  & $+h_v$
  & \textbf{60.0} & 94.0 & 59.5 & 83.5 & 19.0 & 56.0 & 42.0
  & 79.5 & 92.5 & 87.0 & 67.3 \\
  & $+h_r$
  & 59.5 & 31.5 & 5.5 & 0.0 & 0.0 & 12.0 & \textbf{43.5}
  & 37.0 & 5.0 & 10.5 & 20.5 \\
  & $+h_v+h_r$
  & \textbf{60.0} & \textbf{100.0} & \textbf{63.0} & \textbf{88.0}
  & \textbf{22.0} & \textbf{60.0} & 42.0 & \textbf{83.5}
  & \textbf{98.5} & \textbf{91.5} & \textbf{70.9} \\
\bottomrule
\end{tabular}
\end{adjustbox}
\endgroup
\end{table*}

\section{SFT Data Construction Details}
\label{app:sft-data}

We use Qwen3.5-27B to generate candidate responses for all 10,000 instances in
the balanced \textsc{S$^2$Train} corpus. For nine categories, the model is
conditioned on both $h_v$ and $h_r$; 6,098 of the 9,000 responses pass the
task-specific evaluators. Voxel Counting (VC) is handled separately because
an informative visual hint must enumerate the relevant voxels and may reveal
the target count. We therefore sample responses for the 1,000 VC instances
directly from Qwen3.5-27B (Base), without privileged hints, and retain 324.
The final supervised fine-tuning set thus contains
$|\mathcal{D}_{\mathrm{SFT}}|=6{,}422$ examples.

\input{sec/8_appendix_model_response_analysis}

%% file: sec/8_appendix_formal_system.tex
\section{Additional Details of the Solid-Geometry Formal System}
\label{app:formal-system}

This appendix details the formal representation and executable rule system
introduced in Section~\ref{sec:formal-system}. We first describe how geometric
objects, relations, and quantities are represented, and then illustrate how
executable theorem rules transform these conditions into traceable solutions.

\subsection{Geometry Description Language}
\label{app:gdl-representation}

\paragraph{Typed geometric symbols.}
The GDL contains three complementary types of symbols. Entity predicates
declare geometric objects or structured spatial configurations. Relation
predicates describe how these objects interact, including incidence,
parallelism, perpendicularity, projection, tangency, and inscribed or
circumscribed configurations. Attribute functions map objects to symbolic
quantities such as length, area, volume, distance, angle, and ratio.
Table~\ref{tab:gdl-examples} gives representative examples.

\begin{table}[t]
\centering
\caption{Representative symbols in the solid-geometry GDL.}
\label{tab:gdl-examples}
\small
\renewcommand{\arraystretch}{1.12}
\begin{tabular}{@{}p{0.16\linewidth}p{0.38\linewidth}p{0.38\linewidth}@{}}
\toprule
Type & Example & Semantics \\
\midrule
Entity & $\operatorname{Cube}(ABCDEFGH)$ & A cube with labeled vertices \\
& $\operatorname{Cylinder}(P,Q)$ & A cylinder with two circular bases \\
& $\operatorname{VoxelAssembly}(S)$ & A structured voxel configuration \\
& $\operatorname{TriangularPrism}(ABC,DEF)$ & A triangular prism with two labeled bases \\
& $\operatorname{QuadrangularPyramid}(ABCD,O)$ & A pyramid with base $ABCD$ and apex $O$ \\
& $\operatorname{RegularOctahedron}(ABCD,E,F)$ & A regular octahedron with labeled vertices \\
& $\operatorname{DieRollPath}(D)$ & A die-orientation sequence \\
\midrule
Relation & $\operatorname{Midpoint}(M,AB)$ & $M$ is the midpoint of $AB$ \\
& $\operatorname{Perpendicular}(AB,U)$ & Line $AB$ is perpendicular to plane $U$ \\
& $\operatorname{InscribedSphere}(O,ABCDEFGH)$ & Sphere $O$ is inscribed in the cube \\
& $\operatorname{Parallel}(U,V)$ & Planes $U$ and $V$ are parallel \\
& $\operatorname{Projection}(H,P,U)$ & $H$ is the projection of $P$ onto plane $U$ \\
& $\operatorname{TangentPlane}(U,O)$ & Plane $U$ is tangent to sphere $O$ \\
& $\operatorname{SectionCircle}(P,O,U)$ & Circle $P$ is the section of sphere $O$ by plane $U$ \\
\midrule
Attribute & $\operatorname{Length}(AB)$ & Length of segment $AB$ \\
& $\operatorname{Volume}(P,Q)$ & Volume of cylinder $(P,Q)$ \\
& $\operatorname{Distance}(P,U)$ & Distance from point $P$ to plane $U$ \\
& $\operatorname{Angle}(AB,U)$ & Angle between line $AB$ and plane $U$ \\
& $\operatorname{Area}(ABCD)$ & Area of quadrilateral $ABCD$ \\
& $\operatorname{Radius}(O)$ & Radius of sphere or circle $O$ \\
& $\operatorname{Height}(P,Q)$ & Height of cylinder $(P,Q)$ \\
& $\operatorname{Ratio}(P,AB)$ & Position ratio of point $P$ on line $AB$ \\
\bottomrule
\end{tabular}
\end{table}

\paragraph{Compositional problem representation.}
Predicate applications form logical conditions, while attribute functions
can be combined into algebraic constraints and numerical targets. As defined
in Equation~\ref{eq:formal-problem}, the condition set is partitioned by
information source: $\mathcal C_{\mathrm{con}}$ specifies the geometric
construction, $\mathcal C_{\mathrm{text}}$ records givens stated in the
question, and $\mathcal C_{\mathrm{img}}$ records facts grounded in the
diagram. A fact may appear in more than one subset when it is conveyed by
multiple modalities. Their union, together with the target $g$, defines a
single formal problem shared by text generation, rendering, and reasoning.

Consider a cylinder with radius $3$ and height $5$. Using abbreviated
attribute names, its essential formal representation is
\begin{equation}
\begin{aligned}
    \mathcal C={}&\{\operatorname{Cylinder}(P,Q),
    \operatorname{Radius}(P)=3,
    \operatorname{Height}(P,Q)=5\},\\
    g={}&\operatorname{Volume}(P,Q).
\end{aligned}
\label{eq:appendix-cylinder-formalization}
\end{equation}
The entity predicate fixes the solid type, the attribute equalities provide
its measurements, and the target identifies the requested quantity. The
same representation can support both a natural-language question and a
diagram in which the radius and height are visually labeled.

\paragraph{Representation statistics.}
The formal representation comprises 50 entity predicates, 100 relation
predicates, and 322 attribute functions, for a total of 472 GDL symbols.
These symbols cover conventional solid geometry as well as structured
spatial tasks involving voxels, projections, folding, and orientation.

\begin{table}[t]
\centering
\caption{Scale of the solid-geometry formal representation.}
\label{tab:gdl-inventory}
\begin{tabular}{@{}lr@{}}
\toprule
Symbol type & Count \\
\midrule
Entity predicates & 50 \\
Relation predicates & 100 \\
Attribute functions & 322 \\
\midrule
Total & 472 \\
\bottomrule
\end{tabular}
\end{table}

\subsection{Executable Theorem Library}
\label{app:theorem-library}

\paragraph{Rule organization.}
The theorem library represents geometric knowledge as executable rules.
A \emph{theorem family} groups rules with a common geometric meaning and
argument signature, while a \emph{branch} specifies one admissible
premise--conclusion pattern. Given a grounding of the rule variables to
objects in a problem, a branch can be applied when all its premises are
satisfied. Its conclusions are then added to the symbolic state together
with their theorem provenance.

For example, plane transitivity contains two branches:
\begin{align}
    U\parallel V\ \land\ V\parallel W
        &\ \Rightarrow\ U\parallel W, \\
    U\parallel V\ \land\ V\perp W
        &\ \Rightarrow\ U\perp W.
\end{align}
Both branches share the same three plane variables but encode different
consequences. A grounded application replaces $(U,V,W)$ with the planes
of a particular problem, allowing the solver to check the premises and
record the resulting relation explicitly.

\paragraph{From geometric rules to symbolic solutions.}
Rules may conclude geometric predicates, algebraic constraints, or both.
For a cylinder with base $P$ and top $Q$, the volume rule is
\begin{equation}
    \operatorname{Cylinder}(P,Q)
    \quad\Rightarrow\quad
    V(P,Q)=A(P)H(P,Q),
    \label{eq:appendix-cylinder-rule}
\end{equation}
where $V$, $A$, and $H$ denote cylinder volume, base area, and height.
Combining this rule with $A(P)=\pi r^2$ and the instantiated measurements
yields the target value. For the example in
Appendix~\ref{app:gdl-representation}, $r=3$ and $h=5$ give
$V=45\pi$. The same execution mechanism supports rules with several
conclusions; an axial-section rule, for instance, identifies the section
as a rectangle and derives its side-length and area relations.

A multi-step solution alternates between rule application and symbolic
equation solving. Each derived condition retains the premises and theorem
that produced it, so the final answer can be traced to the instantiated
givens and rules. This provenance forms the formal basis of the reasoning
trace $\tau_{\mathcal T}$ used in Section~\ref{sec:solver-validation}.

\paragraph{Knowledge coverage.}
The library combines general Euclidean knowledge with solid-specific rules
covering metric computation, spatial relations, cross-sections, similarity,
inscribed and circumscribed configurations, composite solids, unfolding,
and coordinate--vector reasoning. Table~\ref{tab:theorem-examples} summarizes
representative capabilities and conclusions.

\begin{table}[t]
\centering
\caption{Representative capabilities of the executable theorem library.}
\label{tab:theorem-examples}
\small
\renewcommand{\arraystretch}{1.12}
\begin{tabular}{@{}p{0.33\linewidth}p{0.62\linewidth}@{}}
\toprule
Capability & Representative conclusion \\
\midrule
Solid metrics & Cylinder volume, sphere volume, and surface area \\
Spatial relations & Transitivity of parallel and perpendicular planes \\
Projection and distance & Point--plane distance from an orthogonal projection \\
Cross-sections & Shape and area of axial or oblique sections \\
Inscribed/circumscribed solids & Radius relations between a sphere and its host solid \\
Similarity and composite solids & Scale relations and additive/subtractive volumes \\
Unfolding and coordinates & Surface-path lengths and vector-based distances or angles \\
\bottomrule
\end{tabular}
\end{table}

\paragraph{Theorem-based and executor-based reasoning.}
For theorem-based problems, the target follows from geometric conditions
and equations introduced by the theorem library. Representative examples
include volume, similarity, and cross-section derivations in SGMR. Some tasks
instead use a deterministic executor to compute a state transition,
enumeration, or combinatorial quantity. Examples include voxel counting and
state changes (VC and VSTR), and voxel relations (VSRR); exact-coordinate section
instances in FGVGR use the same executor interface. The distinction is
therefore made at the instance level rather than imposed on an entire task
category. An interface rule then connects
the executor result to the formal target, allowing both solution types to
share the same target representation and validation interface. Such an
interface rule certifies the formal connection to the target; the underlying
executor computation is checked separately, as detailed in the validation
example in Appendix~\ref{app:validation-example}.

\paragraph{Library statistics.}
The complete formal system contains 680 theorem families with 722 branches,
covering both general Euclidean and solid-geometry reasoning. The theorem
sequences in \textsc{S$^2$Bench} instantiate 76 distinct families. These
statistics count reusable rule definitions rather than their grounded
applications across individual problems.

%% file: sec/8_structured_generation.tex
\section{Additional Details of Structured Solid-Geometry Generation}
\label{app:structured-generation}

This appendix expands the generation process in
Section~\ref{sec:structured-generation}. We first describe how a generation
schema defines a family of valid geometric problems, and then follow one
released example from parameter instantiation to its aligned question,
diagram, target, and reasoning trace.

\subsection{Generation Schemas and Parameter Sampling}
\label{app:generation-schemas}

A generation schema specifies a geometric structure, its admissible parameter
domain, a set of possible targets, and the information required to render the
structure. Sampling $\theta\in\Theta_G$ instantiates the formal conditions
$\mathcal C$ and rendering specification $\rho$ jointly, as defined in
Equation~\ref{eq:problem-instantiation}. The admissible domain constrains both
individual parameters and their geometric interactions. It therefore excludes
configurations such as zero-length edges, degenerate sections, disconnected
voxel assemblies, and transformations with ambiguous states before the
question is realized.

Table~\ref{tab:generation-schema-examples} illustrates this design across
representative families. A single schema can support several targets over the
same structure, while different parameter samples produce distinct numerical
instances and diagrams.

\begin{table}[t]
\centering
\caption{Representative generation schemas. Constraints define the admissible
parameter domain before the formal problem is constructed.}
\label{tab:generation-schema-examples}
\small
\renewcommand{\arraystretch}{1.12}
\begin{tabular}{@{}p{0.22\linewidth}p{0.25\linewidth}p{0.25\linewidth}p{0.20\linewidth}@{}}
\toprule
Problem family & Sampled parameters & Representative constraints & Possible targets \\
\midrule
Cylinder & Radius and height & Positive dimensions & Volume or surface area \\
Polyhedral section & Edge lengths and section ratios & Nondegenerate intersection & Section area or cut volume \\
Voxel assembly & Occupied cells and marked cubes & Valid, connected structure & Count or spatial relation \\
Die rolling & Initial orientation and move sequence & Valid orientation transitions & Final face or orientation \\
\bottomrule
\end{tabular}
\end{table}

The sampled parameters represent the semantic state of a problem. Rendering
parameters such as viewpoint, scale, and label placement are introduced only
after this state is fixed. They may change how a diagram is presented, but do
not change its formal conditions or target.

\subsection{A Worked Generation Example}
\label{app:generation-example}

\begin{figure}[t]
    \centering
    \includegraphics[width=0.52\linewidth]{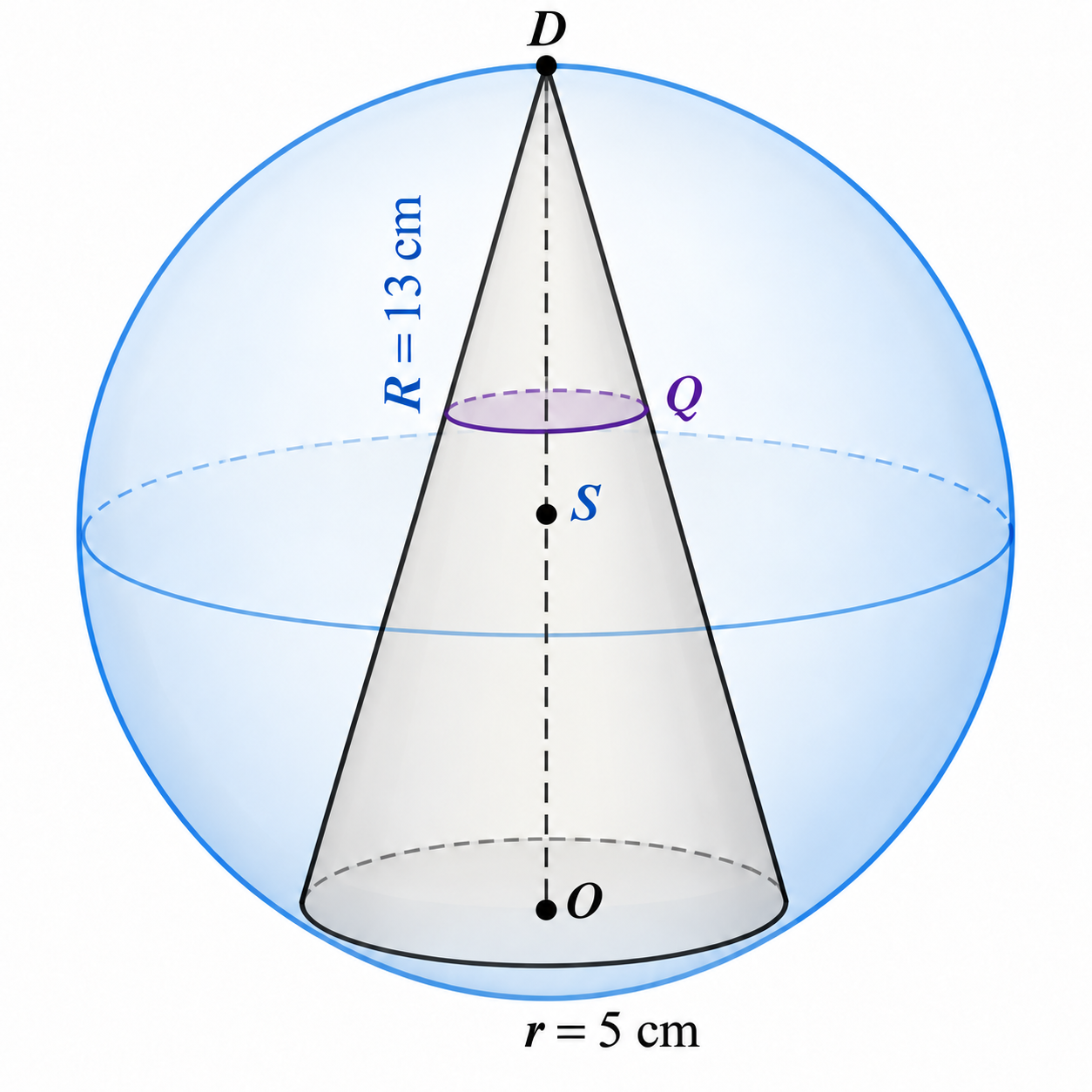}
    \caption{Generated diagram for the worked example. The circumsphere,
    cone, and parallel section are instantiated from the same parameters as
    the formal conditions and question.}
    \label{fig:generation-example}
\end{figure}

Figure~\ref{fig:generation-example} shows a released
\textsc{S$^2$Bench} instance generated from a cone--sphere schema. A right
circular cone with base $O$ and vertex $D$ is inscribed in sphere $S$. A plane
parallel to the base cuts the cone in circle $Q$, forming a smaller similar
cone above the section. The instantiated parameters are
\begin{equation}
    \theta=(R,r,V_f)=(13,5,195\pi),
    \label{eq:worked-generation-parameters}
\end{equation}
where $R$ and $r$ are the sphere and base radii, and $V_f$ is the frustum
volume.

Using abbreviated notation, the essential formal conditions and target are
\begin{align}
    \mathcal C={}&\{\operatorname{Cone}(O,D),
    \operatorname{Circumsphere}(S,O,D),
    \operatorname{ParallelSection}(Q,O,D), \nonumber\\
    &\quad R(S)=13, r(O)=5, V_f(Q,O,D)=195\pi\},
    \label{eq:worked-generation-conditions}\\
    g={}&\frac{L(Q,D)+A(Q)}{V(Q,D)},
    \label{eq:worked-generation-target}
\end{align}
where $L(Q,D)$ is the lateral area of the smaller cone, $A(Q)$ is its base
area, and $V(Q,D)$ is its volume. The rendering specification binds the same
objects to the sphere outline, cone boundary, section ellipse, and dimension
labels in Figure~\ref{fig:generation-example}. Thus, the symbols $S$, $O$,
$D$, and $Q$ have a shared identity across the formal representation,
question, and diagram.

The schema selects a target supported by the instantiated configuration and
constructs a theorem trace. The principal deductions are summarized in
Table~\ref{tab:worked-generation-trace}. Because the question specifies the
taller cone, the circumsphere relation selects
$h=R+\sqrt{R^2-r^2}=25$. The known frustum volume then determines the
similarity ratio of the upper cone. Similarity yields its radius, height,
lateral area, and volume, from which the target follows.

\begin{table}[t]
\centering
\caption{Condensed theorem trace for the worked generation example.}
\label{tab:worked-generation-trace}
\small
\renewcommand{\arraystretch}{1.12}
\begin{tabular}{@{}p{0.29\linewidth}p{0.63\linewidth}@{}}
\toprule
Deduction & Derived relation or value \\
\midrule
Recover cone height & $h=R+\sqrt{R^2-r^2}=25$ \\
Infer the similarity ratio & $V_f=\frac{1}{3}\pi r^2h(1-\lambda^3)$, hence $\lambda=2/5$ \\
Instantiate the upper cone & $r_Q=\lambda r=2$ and $h_Q=\lambda h=10$ \\
Compute its total surface area & $L(Q,D)+A(Q)=4\pi(1+\sqrt{26})$ \\
Compute its volume & $V(Q,D)=40\pi/3$ \\
Evaluate the target & $g=\frac{3}{10}(1+\sqrt{26})$ \\
\bottomrule
\end{tabular}
\end{table}

Finally, the text realization describes the same cone, measurements,
parallel section, frustum volume, and requested ratio in natural language.
The resulting candidate therefore contains an aligned question, formal
problem, diagram, answer, and theorem-grounded trace. Solver-grounded
validation is applied only after this candidate has been assembled.

\subsection{Target and Reasoning Construction}
\label{app:target-reasoning-construction}

Targets are selected after the geometric structure has been instantiated,
so every queried quantity is defined by the sampled configuration. Depending
on the schema, the target may request a geometric relation, a metric quantity,
a ratio of derived quantities, a discrete count, or a final spatial state.
Changing the target can yield a new problem over the same underlying scene,
provided that an executable derivation is available.

SolidGeoGen constructs candidate solutions through two complementary paths.
Theorem-based construction instantiates rules from $\mathcal T$ and combines
their conclusions through symbolic equation solving, as in the worked example.
Executor-based construction applies deterministic operations to structured
states, such as voxel sets, face adjacencies, folding configurations, or die
orientations. Both paths produce a structured trace $\tau$ and a candidate
answer $\widetilde a$; their different validation scopes are discussed in
Appendix~\ref{app:validation-example}.

\begin{table}[t]
\centering
\caption{Two candidate-solution construction paths in SolidGeoGen.}
\label{tab:solution-construction-paths}
\small
\renewcommand{\arraystretch}{1.12}
\begin{tabular}{@{}p{0.22\linewidth}p{0.32\linewidth}p{0.38\linewidth}@{}}
\toprule
Path & Typical tasks & Trace content \\
\midrule
Theorem-based & Metric geometry, sections, similarity, spatial angles & Grounded theorem applications and symbolic calculations \\
Executor-based & Counting, folding, orientation, visibility, and state transformation & Deterministic state updates, enumeration, and derived quantities \\
\bottomrule
\end{tabular}
\end{table}

In either path, the full reasoning trace can include given conditions,
geometric or state-transition steps, symbolic calculations, and the final
evaluation. The theorem subtrace $\tau_{\mathcal T}$ records the executable
theorem applications used by the symbolic solver.

\subsection{Question Generation and Diagram Rendering}
\label{app:generation-alignment}

\paragraph{Question generation.}
Question and diagram generation operate on the same instantiated geometric
state. The text generator selects the conditions that should be exposed to the
solver and expresses them together with the target through controlled language
patterns. Object names and numerical values are filled from the shared
parameters $\theta$, ensuring that the question refers to the same objects and
measurements as the formal representation.

\paragraph{Geometry-to-diagram mapping.}
The rendering specification $\rho$ describes the visual geometry associated
with the instantiated problem. For polyhedral scenes, it contains vertices,
edges, faces, and constructed objects such as section points or planes. For
round solids, it specifies axes, boundary curves, and circular or elliptical
sections. Discrete spatial tasks use corresponding structures such as voxel
cells, face adjacencies, nets, or orthographic views. Because these elements
are derived from the same $\theta$ used to construct $\mathcal C$, changing a
dimension, section ratio, or spatial state updates both the formal problem and
its diagram.

\paragraph{Projection and visibility.}
For a three-dimensional point $\mathbf X_i$, an orthographic view can be
written as
\begin{equation}
    \mathbf p_i=\Pi_{\nu}(\mathbf X_i)
    =s_{\nu}
    \begin{bmatrix}
        \mathbf u_{\nu}^{\top}\\
        \mathbf v_{\nu}^{\top}
    \end{bmatrix}
    \mathbf X_i+\mathbf t_{\nu},
    \label{eq:diagram-projection}
\end{equation}
where $\mathbf u_{\nu}$ and $\mathbf v_{\nu}$ span the image plane, and
$s_{\nu}$ and $\mathbf t_{\nu}$ control scale and placement. The renderer
uses the selected view to order surfaces and distinguish visible from hidden
structure. Visible boundaries are drawn as solid lines, hidden edges as dashed
lines, and relevant sections or faces as translucent regions. Circular bases
and spherical sections are represented by projected curves, while nets and
orthographic multi-view tasks are constructed directly in their canonical
two-dimensional layouts.

\paragraph{Semantic annotations.}
Image-grounded conditions in $\mathcal C_{\mathrm{img}}$ are bound to visual
elements in $\rho$. These bindings determine point labels, dimension labels,
colored objects, equal-length ticks, right-angle marks, arrows, and highlighted
sections. An annotation is introduced only when it belongs to the information
available in the problem; derived quantities and the target answer are not
rendered. In the worked example, the labels $S$, $O$, $D$, and $Q$, the two
radii, and the parallel section are all attached to their corresponding
geometric objects rather than placed as independent text.

\paragraph{Controlled visual variation.}
The nuisance parameters $\nu$ vary viewpoint, scale, spacing, and label
placement without changing the underlying problem. Admissible views avoid
degenerate projections and preserve the visibility of task-relevant objects.
For tasks in which color, orientation, or viewpoint carries semantic meaning,
that variable is included in the geometric state rather than treated as
nuisance variation. This separation allows SolidGeoGen to diversify diagram
appearance while keeping the formal conditions, question, and answer fixed.

Table~\ref{tab:rendering-families} summarizes how the same rendering principles
are adapted to different task families.

\begin{table}[t]
\centering
\caption{Rendering strategies for representative solid-geometry and spatial
reasoning tasks.}
\label{tab:rendering-families}
\small
\renewcommand{\arraystretch}{1.12}
\begin{tabular}{@{}p{0.24\linewidth}p{0.30\linewidth}p{0.38\linewidth}@{}}
\toprule
Task family & Geometric representation & Rendered evidence \\
\midrule
Metric solid geometry & Vertices, edges, axes, and curved boundaries & Dimensions, labeled objects, and visible/hidden edges \\
Cross-section reasoning & Solid boundary and plane--solid intersections & Section polygon or ellipse, intersection points, and plane cues \\
Voxel and polyhedral reasoning & Occupied cells, faces, and adjacency structure & Visible faces, marked elements, colors, and occlusion cues \\
Folding and orientation & Face layout or discrete orientation state & Nets, markers, fold relations, and directional arrows \\
Projection and multi-view & Three-dimensional structure and view directions & Orthographic panels, shadows, and candidate views \\
\bottomrule
\end{tabular}
\end{table}

\paragraph{Manual visual audit.}
To complement the shared-parameter construction, we manually audited 100
released instances sampled across the ten task categories. Each diagram was
checked against its question and formal representation for semantic
consistency, visibility of task-relevant elements, correctness of labels and
visual cues, and the absence of clipping, ambiguous overlap, or other rendering
artifacts. All 100 instances passed these checks, providing direct evidence of
diagram quality beyond the automatic alignment mechanism.

The resulting alignment is structural: $q$ verbalizes selected conditions,
$I$ visualizes the objects bound by $\rho$, and both originate from the same
instantiated state. The symbolic validator checks the formal derivation and
answer, while diagram fidelity is supported by this shared construction and
the manual visual audit above.

\subsection{Scalability of Schema-Guided Symbolic Generation}
\label{app:generation-statistics}

SolidGeoGen operates over a large global space induced jointly by 558
parameterized generation schemas, 680 theorem families with 722 branches,
continuous or combinatorial scene parameters, target choices, and rendering
variation. A schema represents a reusable problem family rather than an
individual question: changing its geometric structure, parameters, or target
produces a new formal problem and reasoning trace. The resulting instance
space is therefore substantially larger than the number of schemas alone.

Exhaustively enumerating theorem sequences over the complete library would be
inefficient. Instead, schemas provide semantic constraints that restrict
theorem selection and grounding to the rules relevant to an instantiated
scene. The global symbolic space is thus expressive, while execution for an
individual instance remains sparse: the solver checks a compact grounded trace
rather than branching over every theorem family.

We measure this behavior in a single-process CPU evaluation on an Intel Xeon
Platinum 8369B. First, we generate one instance from every schema using a fixed
random seed (2027). Symbolic construction and validation, excluding diagram
rendering, require $0.133$ seconds per problem on average, and all 558 schemas
produce a validated instance within the standard attempt budget. Second, we
replay the formal solutions of all 2,000 released \textsc{S$^2$Bench}
instances. Table~\ref{tab:generation-efficiency} reports the resulting
statistics.

\begin{table}[t]
\centering
\caption{Scale and efficiency of schema-guided symbolic generation. Runtime
is measured with a single process; symbolic generation excludes diagram
rendering.}
\label{tab:generation-efficiency}
\small
\renewcommand{\arraystretch}{1.12}
\begin{tabular}{@{}p{0.61\linewidth}r@{}}
\toprule
Statistic & Result \\
\midrule
Generation schemas & 558 \\
Theorem families / branches & 680 / 722 \\
Validated schemas in the coverage audit & 558 / 558 \\
Structured trace length (mean / median / $P_{95}$ / max) & 5.76 / 6 / 7 / 13 \\
Symbolic generation time (mean / median / $P_{95}$) & 0.133 / 0.071 / 0.412 s \\
Solver replay time (mean / median / $P_{95}$) & 11.3 / 4.4 / 12.9 ms \\
Successful replay on \textsc{S$^2$Bench} & 2,000 / 2,000 \\
\bottomrule
\end{tabular}
\end{table}

These results show that library-wide expressivity does not require
library-wide search for each problem. Schema-guided grounding converts the
global combinatorial space into short executable traces, enabling efficient
generation while retaining solver-grounded verification.

%% file: sec/8_solver_validation.tex
\section{Additional Details of Symbolic Replay and Validation}
\label{app:validation-example}

This appendix expands the validation procedure in
Section~\ref{sec:solver-validation}. Its purpose is to check an instantiated
candidate, rather than to compensate for an unreliable symbolic system. A
generation schema jointly constructs formal conditions, a reasoning trace,
and a candidate answer; however, these outputs are assembled by several
operations, including parameter substitution, theorem grounding, and symbolic
or discrete evaluation. Validation checks that the assembled instance remains
consistent with the formal state from which it was generated.

\subsection{Validation Protocol and Scope}
\label{app:validation-protocol}

SolidGeoGen uses two solution paths. In the theorem-based path, the candidate
answer is obtained from geometric rules and symbolic equations. The validator
replays the theorem subtrace $\tau_{\mathcal T}$ from $\mathcal C$ and solves
the resulting formal state for the target $g$. In the executor-based path, the
answer is produced by deterministic state transitions or exact enumeration,
and a bridge rule connects the computed quantity to $g$. Table~\ref{tab:validation-paths}
summarizes the corresponding checks.

\begin{table*}[t]
\centering
\caption{Validation of the two solution-construction paths.}
\label{tab:validation-paths}
\small
\renewcommand{\arraystretch}{1.12}
\begin{tabular}{@{}p{0.14\textwidth}p{0.22\textwidth}p{0.27\textwidth}p{0.28\textwidth}@{}}
\toprule
Path & Candidate source & Solver-grounded check & Complementary check \\
\midrule
Theorem-based & Geometric rules and symbolic evaluation & Target derivability and answer agreement & Independent audit of theorem semantics \\
Executor-based & State transitions or exact enumeration & Formal connection between the computed result and target & Independent re-execution from the initial state \\
\bottomrule
\end{tabular}
\end{table*}

For theorem-based candidates, the solver starts from
$\mathcal C_0=\mathcal C$ and applies the recorded rules in order. A rule adds
its conclusions only if its premises hold; an inapplicable rule makes no
change, and replay continues. The final decision is made from the target: the
candidate is accepted only when the replayed state determines
$a_{\mathrm{sym}}=\operatorname{Solve}(g\mid\mathcal C_K)$ and
$a_{\mathrm{sym}}\simeq\widetilde a$. Thus, an omitted or incorrectly grounded
step is rejected whenever it leaves the target underived or produces a
different answer. The candidate answer participates only in this final
comparison; it is not used as a premise from which the target is derived.

This protocol establishes instance-level agreement along the chain
\begin{equation}
    \mathcal C
    \xrightarrow{\ \tau_{\mathcal T}\ }
    g=a_{\mathrm{sym}}
    \simeq \widetilde a.
    \label{eq:validation-consistency-chain}
\end{equation}
It does not suggest that theorem application is intrinsically error-prone.
Rather, it provides an executable check at the boundary between the formal
system and the schema that instantiates it.

\subsection{A Rejected Theorem-Based Candidate}
\label{app:rejected-theorem-candidate}

We illustrate this boundary with a candidate that is rejected before dataset
inclusion. Consider a cube of side length $s=6$. The midpoints $I,J,K$ of
three mutually perpendicular edges incident to a vertex $A$ cut off the
tetrahedron $A$--$IJK$. The corresponding theorem states
\begin{equation}
    \operatorname{CornerCut}(IJK,A,ABCDEFGH)
    \ \Rightarrow\
    V(A\text{--}IJK)=\frac{s^3}{48}.
    \label{eq:validation-corner-rule}
\end{equation}
The geometric conditions and grounded theorem are valid, but a defect in the
schema-level numerical evaluation rounded $6^3/48$ down and produced the
candidate answer $\widetilde a=4$. Replaying the theorem instead yields
\begin{equation}
    a_{\mathrm{sym}}=\frac{6^3}{48}=\frac{9}{2}\neq 4,
    \label{eq:validation-candidate-mismatch}
\end{equation}
so the candidate is rejected. Table~\ref{tab:rejected-candidate-trace}
separates the valid geometric construction from the inconsistent answer.

\begin{table}[t]
\centering
\caption{Validation trace for a rejected theorem-based candidate.}
\label{tab:rejected-candidate-trace}
\small
\renewcommand{\arraystretch}{1.12}
\begin{tabular}{@{}p{0.27\linewidth}p{0.65\linewidth}@{}}
\toprule
Stage & Result \\
\midrule
Formal state & Cube side $s=6$ and a midpoint corner cut \\
Grounded theorem & $V=s^3/48$ \\
Candidate evaluation & $\widetilde a=4$ \\
Solver replay & $a_{\mathrm{sym}}=9/2$ \\
Decision & Reject because $a_{\mathrm{sym}}\not\simeq\widetilde a$ \\
\bottomrule
\end{tabular}
\end{table}

The same result can be checked independently of the specialized theorem. With
$A=(0,0,0)$, $I=(3,0,0)$, $J=(0,3,0)$, and $K=(0,0,3)$,
\begin{equation}
    V=\frac{1}{6}\left|\det[I-A,\,J-A,\,K-A]\right|
     =\frac{27}{6}=\frac{9}{2}.
    \label{eq:validation-coordinate-audit}
\end{equation}
This independent calculation audits the mathematical meaning of the encoded
rule, whereas solver replay checks whether a particular candidate executes
consistently under that rule. The two checks therefore address different
failure modes.

\subsection{Validation of Executor-Based Solutions}
\label{app:executor-validation}

Some spatial tasks are more naturally expressed as finite computations than
as chains of Euclidean theorems. Examples include rolling a die, folding a
net, updating a voxel assembly, and enumerating visible or adjacent elements.
For such a task, let $z_0$ be the initial structured state and
$o_1,\ldots,o_L$ the operations specified by the instance. A deterministic
executor computes
\begin{equation}
    z_t=E_{o_t}(z_{t-1}),\quad t=1,\ldots,L,
    \qquad b=h(z_L),
    \label{eq:executor-state-transition}
\end{equation}
where $h$ extracts the requested quantity. A bridge rule then associates the
computed value $b$ with the formal target $g$. Symbolic replay verifies this
association, while an independent executor audit recomputes Equation~\ref{eq:executor-state-transition}
from $z_0$ and the operation sequence rather than trusting the stored result.

For die rolling, write an orientation as
$z=(t,b,f,k,\ell,r)$ for the top, bottom, front, back, left, and right
faces. The four one-square transitions are exact permutations:
\begin{equation}
\begin{aligned}
    E_{\mathtt R}(z)&=(\ell,r,f,k,b,t),&
    E_{\mathtt L}(z)&=(r,\ell,f,k,t,b),\\
    E_{\mathtt U}(z)&=(f,k,b,t,\ell,r),&
    E_{\mathtt D}(z)&=(k,f,t,b,\ell,r).
\end{aligned}
\label{eq:die-transition-rules}
\end{equation}

\begin{figure}[t]
    \centering
    \includegraphics[width=0.50\linewidth]{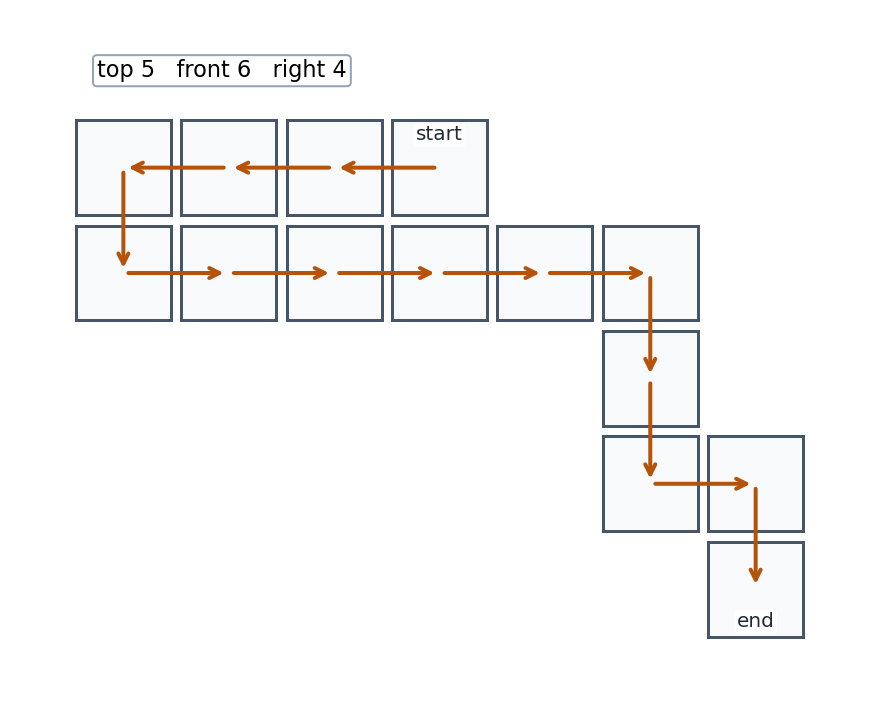}
    \caption{Executor-based validation example from \textsc{S$^2$Bench}.
    The initial die orientation and arrow path define a finite sequence of
    exact orientation transitions.}
    \label{fig:executor-validation-example}
\end{figure}

Figure~\ref{fig:executor-validation-example} shows an instance from the die
rolling category of \textsc{S$^2$Bench}. Its initial top, bottom, front, back,
left, and right faces are $(5,2,6,1,3,4)$, and its move sequence is
$\mathtt{LLLDRRRRRDDRD}$. Each move applies a fixed permutation of the six
faces. Exact replay gives the successive top faces
\begin{equation}
    (4,2,3,1,2,6,5,1,2,4,5,6,3)
    \label{eq:die-top-trace}
\end{equation}
and the final visible orientation $(T,F,R)=(3,6,5)$. Hence the requested score
is
\begin{equation}
    b=20T+5F+R=20\cdot3+5\cdot6+5=95.
    \label{eq:die-executor-answer}
\end{equation}

For this instance, the formal state contains an encoded value of $95$, and the
bridge theorem derives the queried orientation score from that value. Solver
replay therefore confirms that the formal target and candidate answer agree.
Separately replaying the face permutations confirms that the encoded value
itself follows from the initial orientation and path. This distinction is
important: a bridge theorem alone certifies the formal connection to the
target, but not the correctness of the preceding discrete computation.

The same principle applies across executor families. Voxel tasks replay set
updates or enumerate occupied cells; folding tasks propagate face frames
across net adjacencies; and graph-based tasks recompute connectivity,
visibility, or shortest paths from the instantiated structure. These audits
operate on exact discrete states and are therefore not subject to geometric
rounding.

\subsection{Validation Guarantees}
\label{app:validation-guarantees}

Table~\ref{tab:validation-guarantees} summarizes the property checked by each
mechanism. The separation is deliberate: no single check establishes formal
executability, mathematical correctness, and visual fidelity simultaneously.

\begin{table}[t]
\centering
\caption{Scope of the checks used in SolidGeoGen.}
\label{tab:validation-guarantees}
\small
\renewcommand{\arraystretch}{1.12}
\begin{tabular}{@{}p{0.31\linewidth}p{0.61\linewidth}@{}}
\toprule
Property & Validation mechanism \\
\midrule
Rule application & Conclusions are added only when their premises hold \\
Target and answer consistency & Recomputed $a_{\mathrm{sym}}$ compared with $\widetilde a$ \\
Executor correctness & Exact state replay or enumeration from instance inputs \\
Theorem semantics & Independent coordinate, vector, algebraic, or enumerative audit \\
Diagram alignment & Shared generation parameters and batch-level visual inspection \\
\bottomrule
\end{tabular}
\end{table}

Solver replay is a certificate relative to the theorem library
$\mathcal T$; it cannot detect an incorrect theorem if the generator and
solver share the same erroneous definition. We therefore audit new theorem
families against independent mathematical formulations. Likewise, the solver
does not inspect rendered pixels. Diagram fidelity is supported by constructing
$\mathcal C$ and the rendering specification from shared parameters, followed
by visual inspection of generated batches. Only candidates satisfying the
applicable formal answer check are released, and executor and visual audits
provide complementary evidence for properties outside the scope of symbolic
replay.

%% file: sec/8_dataset_diversity.tex
\section{Dataset Diversity and Train--Test Decontamination}
\label{app:data-decontamination}

This appendix describes how we distinguish genuine problem variation from
surface variation and how we prevent evaluation instances from entering the
training corpus. The released \textsc{S$^2$Bench} contains 2,000 problems,
balanced at 200 instances for each of the ten task categories.
\textsc{S$^2$Train} contains 10,000 instances, with 1,000 per category. The
benchmark is fixed before training examples are screened, and all retained
instances pass the validation procedure described in
Appendix~\ref{app:validation-example}.

\subsection{Diversity Beyond Surface Form}
\label{app:dataset-diversity}

We treat two instances as meaningfully different only when their underlying
problem states differ. Diversity therefore arises from five sources:
geometric structure, numerical or discrete parameters, queried targets,
reasoning paths, and visual realization. Table~\ref{tab:diversity-factors}
summarizes their roles. Changes that affect only object names or linguistic
wording are not counted as new geometric problems.

\begin{table}[t]
\centering
\caption{Sources of variation in generated problems. Semantic variation
changes the problem itself; rendering variation changes only its presentation.}
\label{tab:diversity-factors}
\small
\renewcommand{\arraystretch}{1.12}
\begin{tabular}{@{}p{0.25\linewidth}p{0.47\linewidth}p{0.18\linewidth}@{}}
\toprule
Variation & Representative examples & Type \\
\midrule
Structure & Solid type, section topology, voxel occupancy, or net layout & Semantic \\
Parameters & Lengths, ratios, marked elements, or initial orientation & Semantic \\
Target & Volume, spatial relation, final state, or discrete count & Semantic \\
Reasoning & Theorem composition, state transitions, or enumeration & Semantic \\
Rendering & Viewpoint, scale, layout, and label placement & Presentation \\
\bottomrule
\end{tabular}
\end{table}

Generation schemas vary these factors under task-specific admissibility
constraints. For metric geometry, this includes changing dimensions,
constructed points, and the requested quantity. For discrete spatial tasks,
the sampled state may instead be a voxel arrangement, face-adjacency graph,
folding configuration, or orientation trajectory. Consequently, diversity is
measured from the instantiated geometric or discrete state rather than from
the number of language templates. Rendering parameters are varied only after
the semantic state is fixed and therefore provide visual robustness without
being treated as additional problems.

\subsection{Train--Test Decontamination}
\label{app:decontamination-protocol}

Each candidate for \textsc{S$^2$Train} is compared against the fixed
\textsc{S$^2$Bench} at the levels shown in
Table~\ref{tab:decontamination-levels}. The first check detects identical
multimodal instances. The second compares the complete problem specification,
including its formal conditions and target, so that superficial differences
in wording do not hide the same problem. The final check uses
category-specific structural normalization for task-preserving symmetries.

\begin{table}[t]
\centering
\caption{Complementary train--test decontamination checks.}
\label{tab:decontamination-levels}
\small
\renewcommand{\arraystretch}{1.12}
\begin{tabular}{@{}p{0.25\linewidth}p{0.65\linewidth}@{}}
\toprule
Check & Compared content \\
\midrule
Exact instance & Question--diagram pair and associated answer \\
Formal problem & Task family, normalized formal conditions, and queried target; answers and traces are checked separately \\
Structural equivalence & Canonicalized objects and task-preserving geometric symmetries \\
\bottomrule
\end{tabular}
\end{table}

Object identifiers are canonicalized before the formal comparison. Thus,
renaming the vertices of a cuboid does not create a new problem. For voxel and
multi-view tasks, equivalent grid representations under admissible rotations
or reflections are compared in a common orientation. Similar
category-specific representations encode a path by its relative transitions,
a net by face adjacency and marker bindings, and a graph task by its labeled
adjacency structure. A candidate is removed if it matches any benchmark
instance under an applicable check.

Image equality is used as an auxiliary diagnostic rather than as the sole
definition of leakage. A schematic diagram may legitimately be shared by
different formal problems when parameter values or targets are stated only in
the question. Conversely, two renderings of the same voxel structure may have
different pixels because of viewpoint or layout. The decontamination decision
therefore follows the joint semantic record, while image hashes provide an
additional exact-match check.

\subsection{Audit Summary}
\label{app:decontamination-results}

Table~\ref{tab:decontamination-summary} summarizes the released data snapshot.
All 2,000 benchmark instances and 10,000 training instances pass their
applicable formal or deterministic validation checks. After decontamination,
no training instance matches a benchmark instance by its complete problem
record, and no collision remains under the applicable category-specific
structural checks.

\begin{table}[t]
\centering
\caption{Dataset construction and decontamination summary.}
\label{tab:decontamination-summary}
\small
\renewcommand{\arraystretch}{1.12}
\begin{tabular}{@{}p{0.58\linewidth}r@{}}
\toprule
Statistic & Result \\
\midrule
\textsc{S$^2$Bench} instances & 2,000 \\
\textsc{S$^2$Train} instances & 10,000 \\
Task categories & 10 \\
Instances per category (benchmark / training) & 200 / 1,000 \\
Validated instances (benchmark / training) & 2,000 / 10,000 \\
Exact train--test problem matches after screening & 0 \\
Normalized structural matches after screening & 0 \\
\bottomrule
\end{tabular}
\end{table}

These checks are stricter than lexical deduplication: changing a diagram
layout, paraphrasing a question, or renaming geometric objects cannot move an
evaluation problem into the training split. They also preserve legitimate
diversity, since problems that share a schema but instantiate different
structures, measurements, targets, or transition sequences remain distinct.

%% file: sec/8_appendix_benchmark_cases.tex
\clearpage
\section{Illustrative Cases from \textsc{S$^2$Bench}}
\label{app:case-example}

Figures~\ref{fig:bench-case-sgmr-1}--\ref{fig:bench-case-vstr-2} present 21
representative cases from the ten task categories of \textsc{S$^2$Bench}. Each
case contains the original question--diagram pair, structured visual
information, structured reasoning steps, and the reference answer. The
structured annotations are shown only to illustrate the symbolic supervision
provided by \textsc{SolidGeoGen}; they are not available to models evaluated on
\textsc{S$^2$Bench}. Together, these cases demonstrate the benchmark's coverage
of solid-geometry calculation, fine-grained visual interpretation, folding,
projection, multi-view reasoning, and voxel-based spatial transformations.

\begingroup
\newcommand{\sbenchcase}[6]{%
  \begin{figure*}[p]
    \centering
    \includegraphics[width=\textwidth,height=0.89\textheight,keepaspectratio]{#1}
    \caption{Representative \textsc{S$^2$Bench} case for #2 (#3), example
    #4 of #5.}
    \label{#6}
  \end{figure*}
  \clearpage
}

\sbenchcase{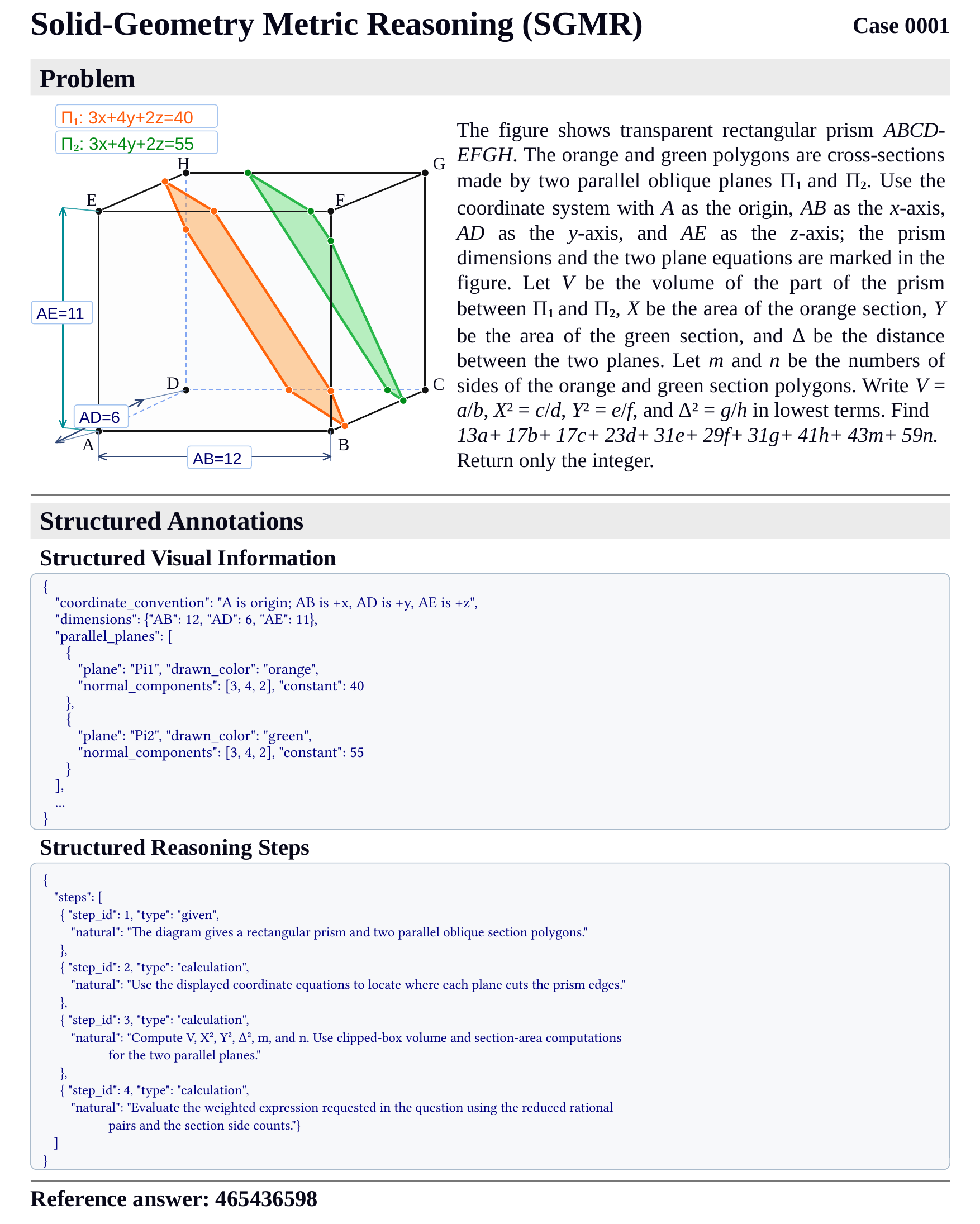}
  {Solid-Geometry Metric Reasoning}{SGMR}{1}{2}{fig:bench-case-sgmr-1}
\sbenchcase{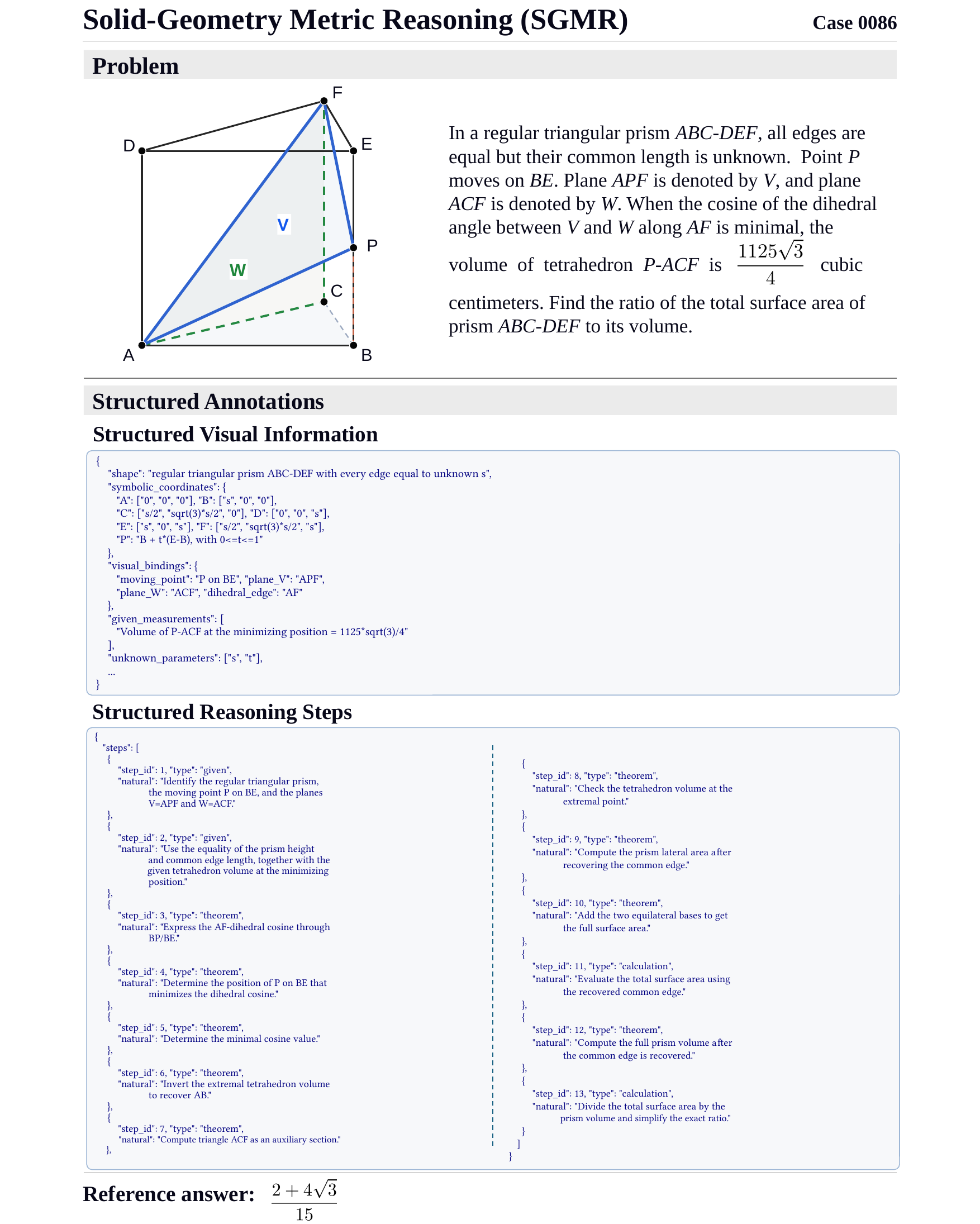}
  {Solid-Geometry Metric Reasoning}{SGMR}{2}{2}{fig:bench-case-sgmr-2}

\sbenchcase{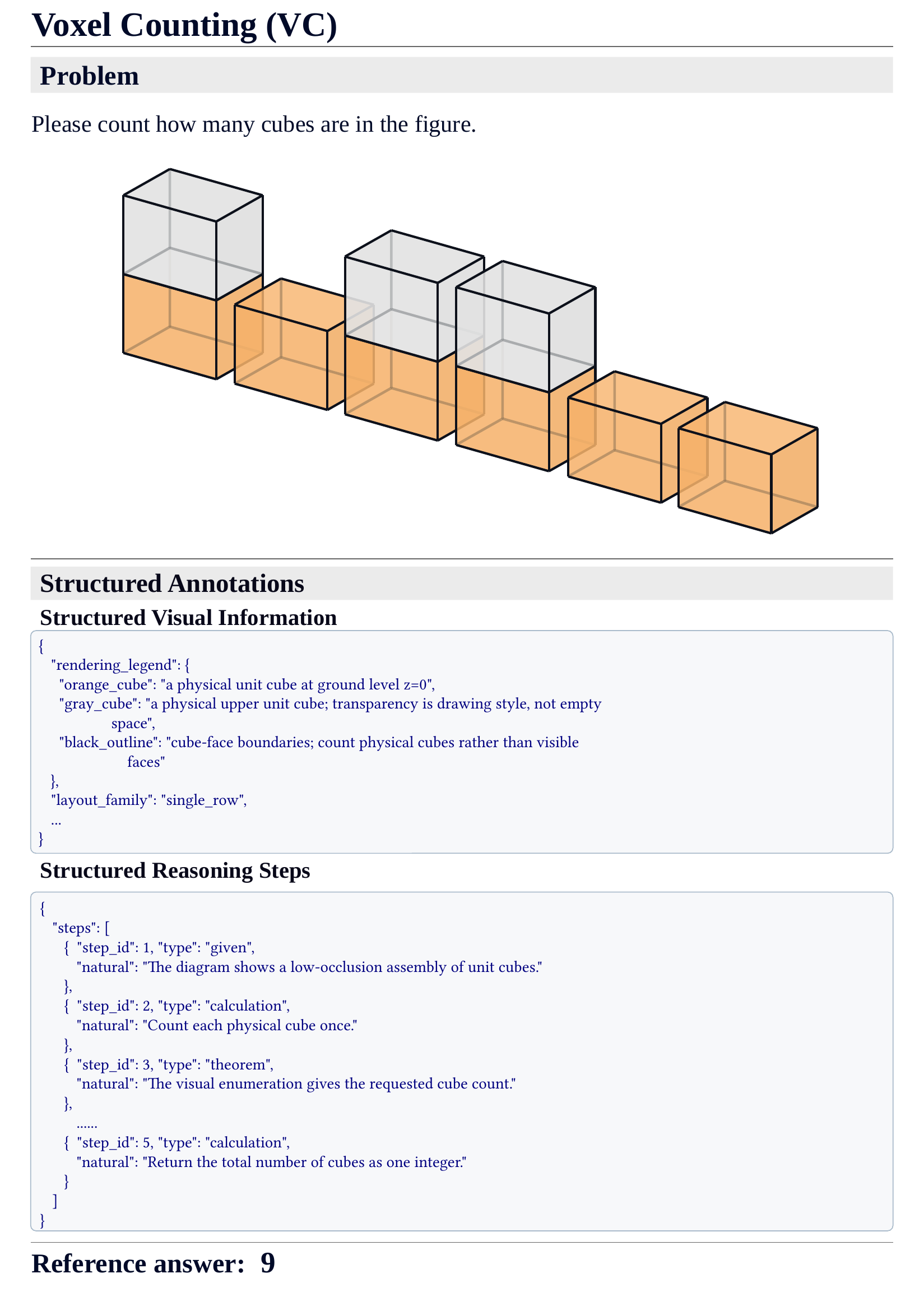}
  {Voxel Counting}{VC}{1}{2}{fig:bench-case-vc-1}
\sbenchcase{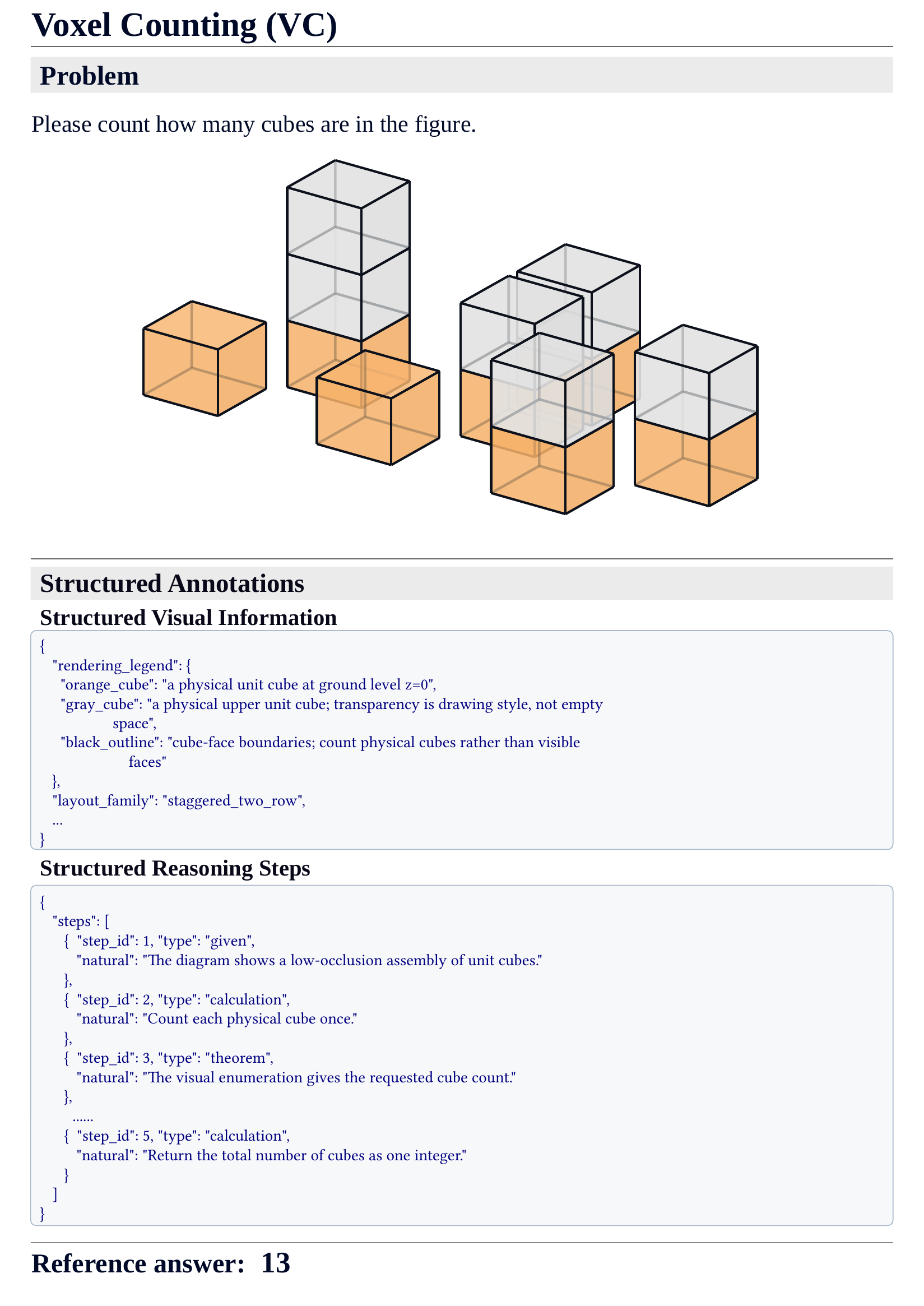}
  {Voxel Counting}{VC}{2}{2}{fig:bench-case-vc-2}

\sbenchcase{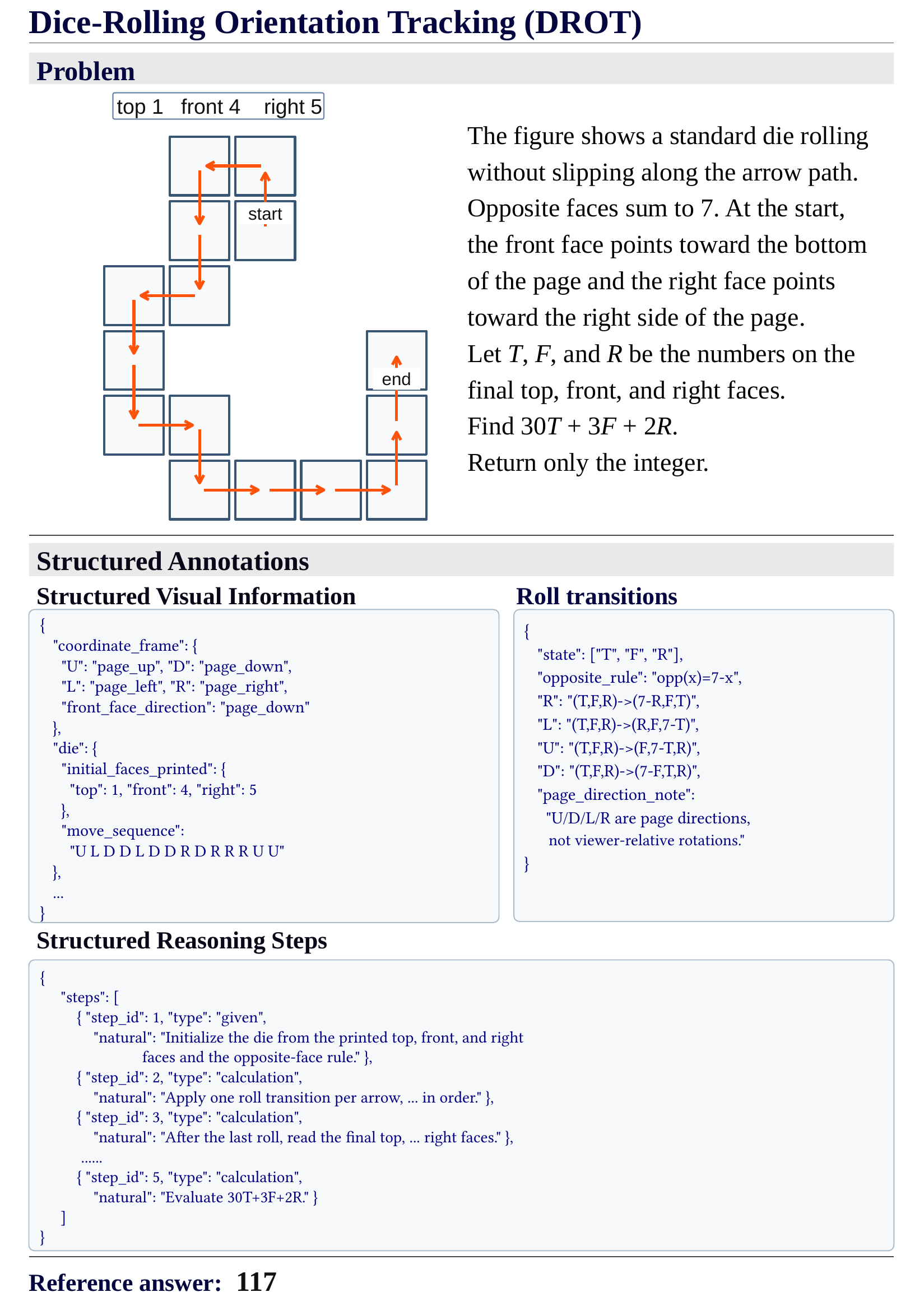}
  {Dice-Rolling Orientation Tracking}{DROT}{1}{2}{fig:bench-case-drot-1}
\sbenchcase{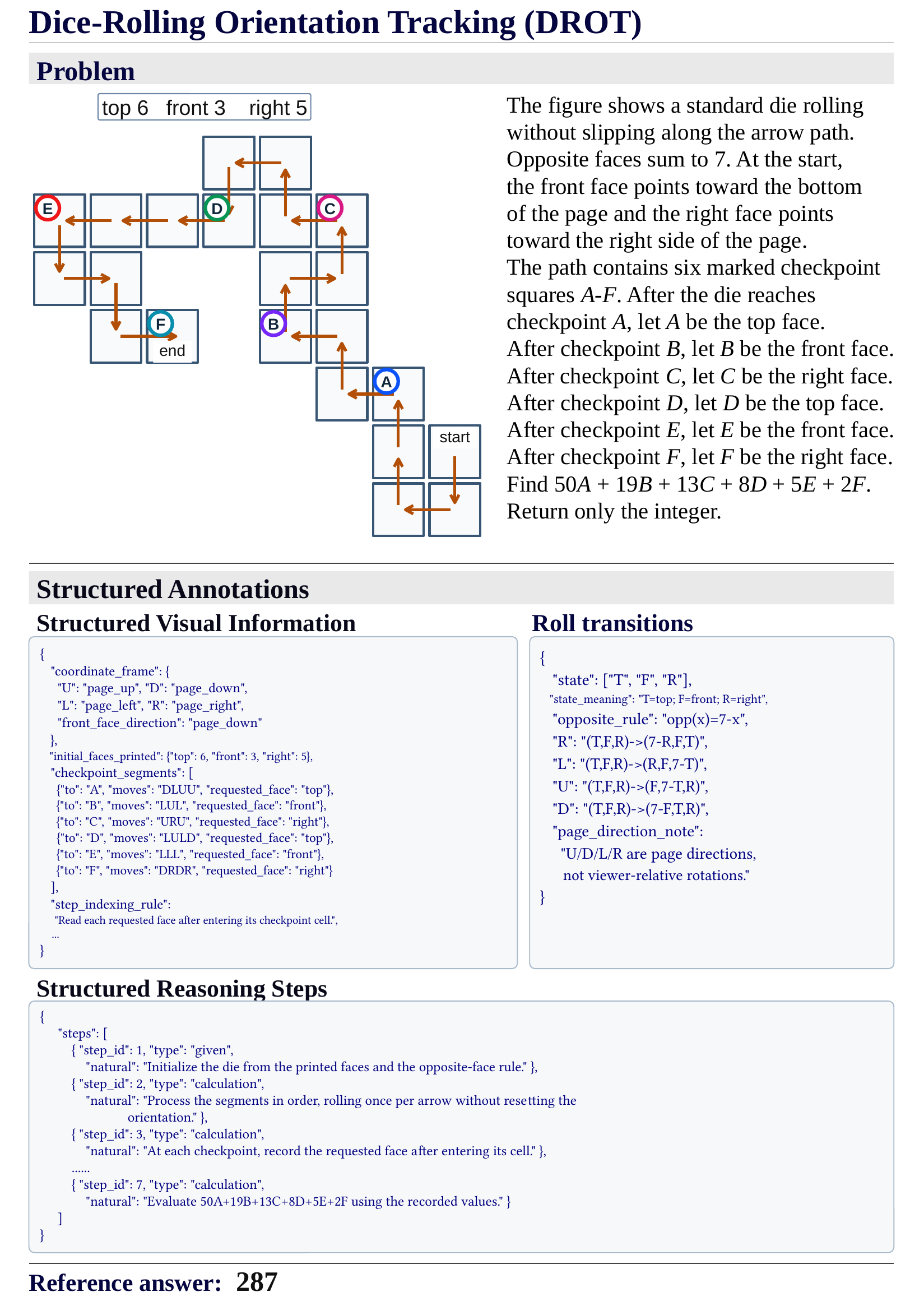}
  {Dice-Rolling Orientation Tracking}{DROT}{2}{2}{fig:bench-case-drot-2}

\sbenchcase{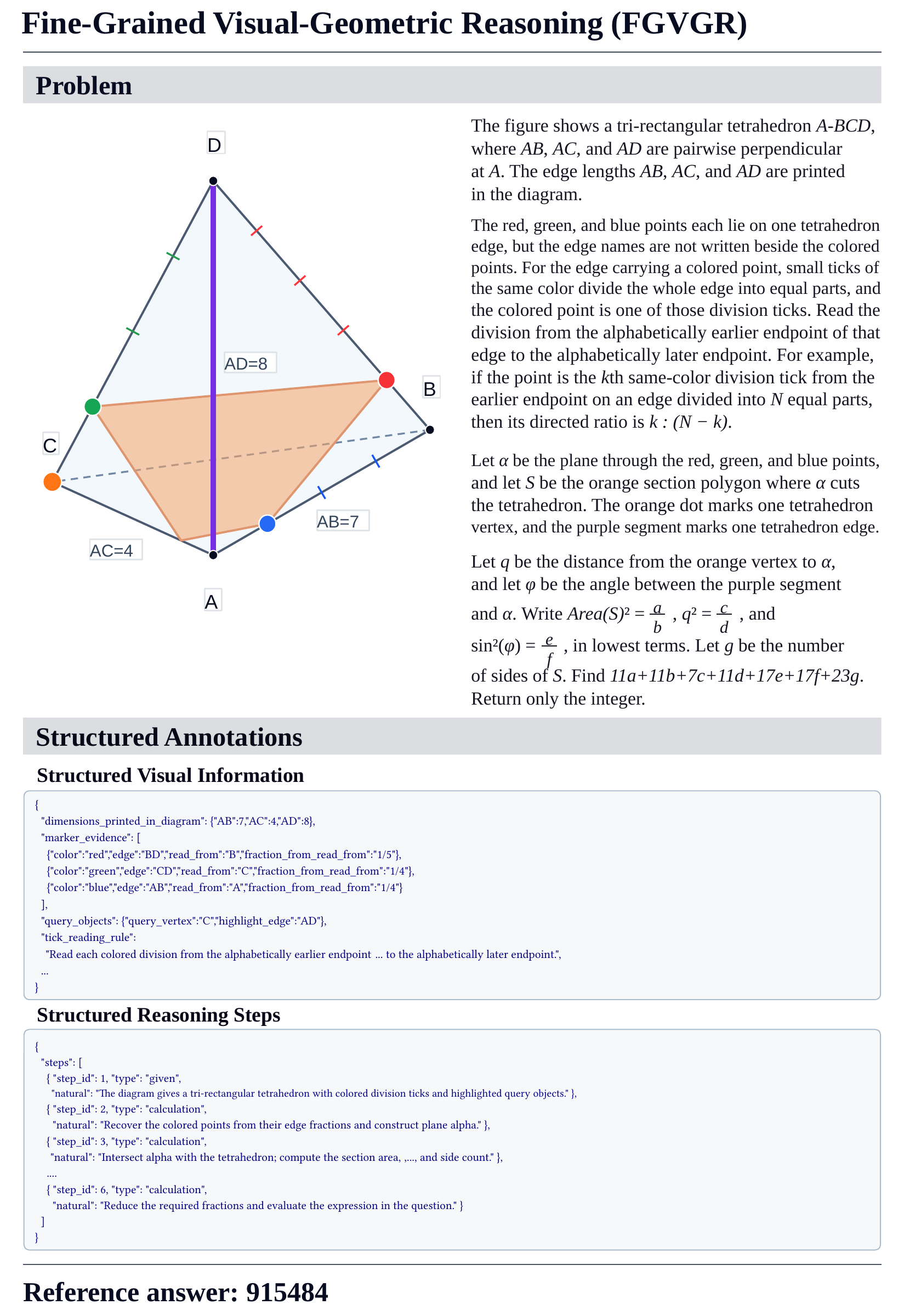}
  {Fine-Grained Visual-Geometric Reasoning}{FGVGR}{1}{2}{fig:bench-case-fgvgr-1}
\sbenchcase{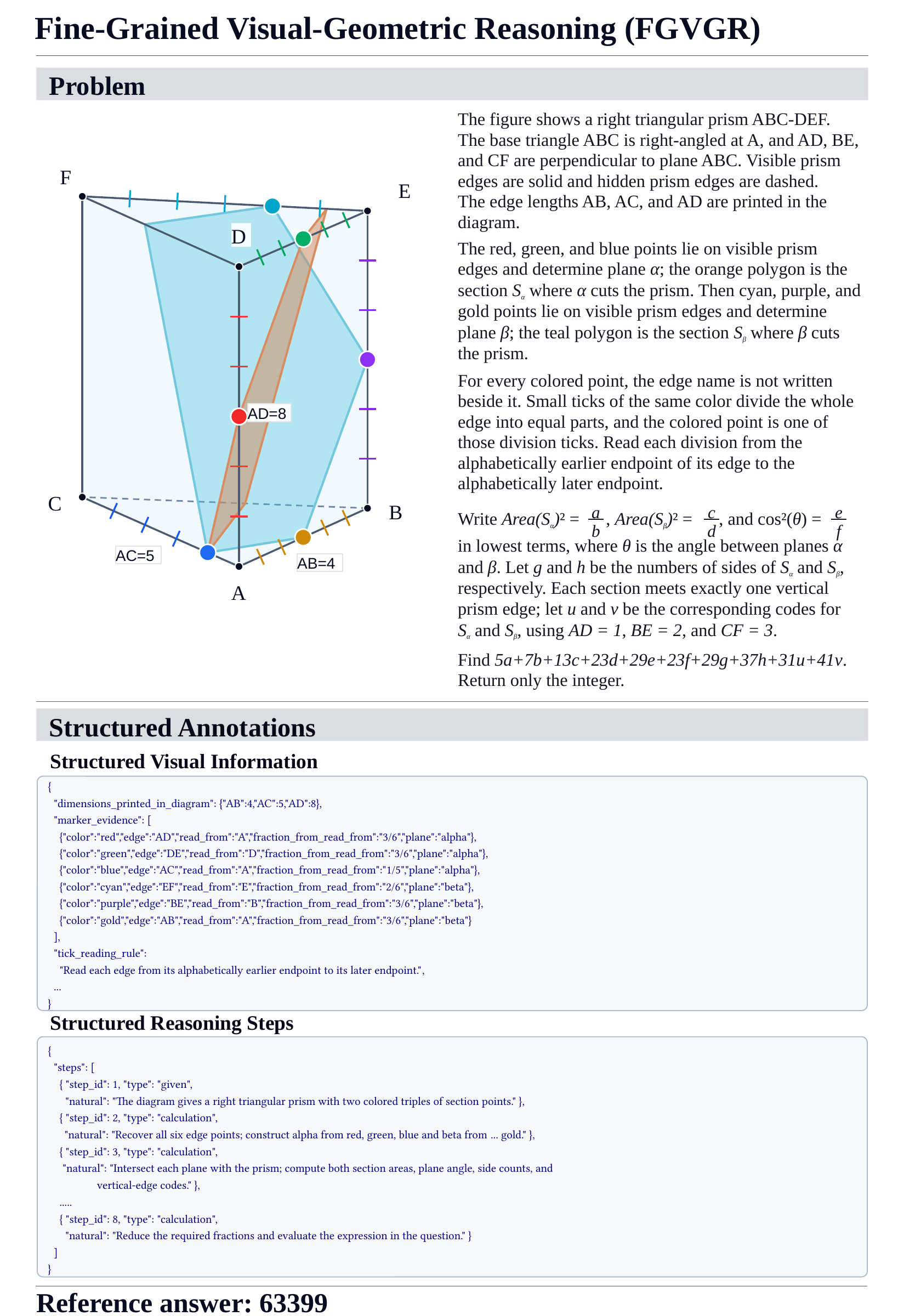}
  {Fine-Grained Visual-Geometric Reasoning}{FGVGR}{2}{2}{fig:bench-case-fgvgr-2}

\sbenchcase{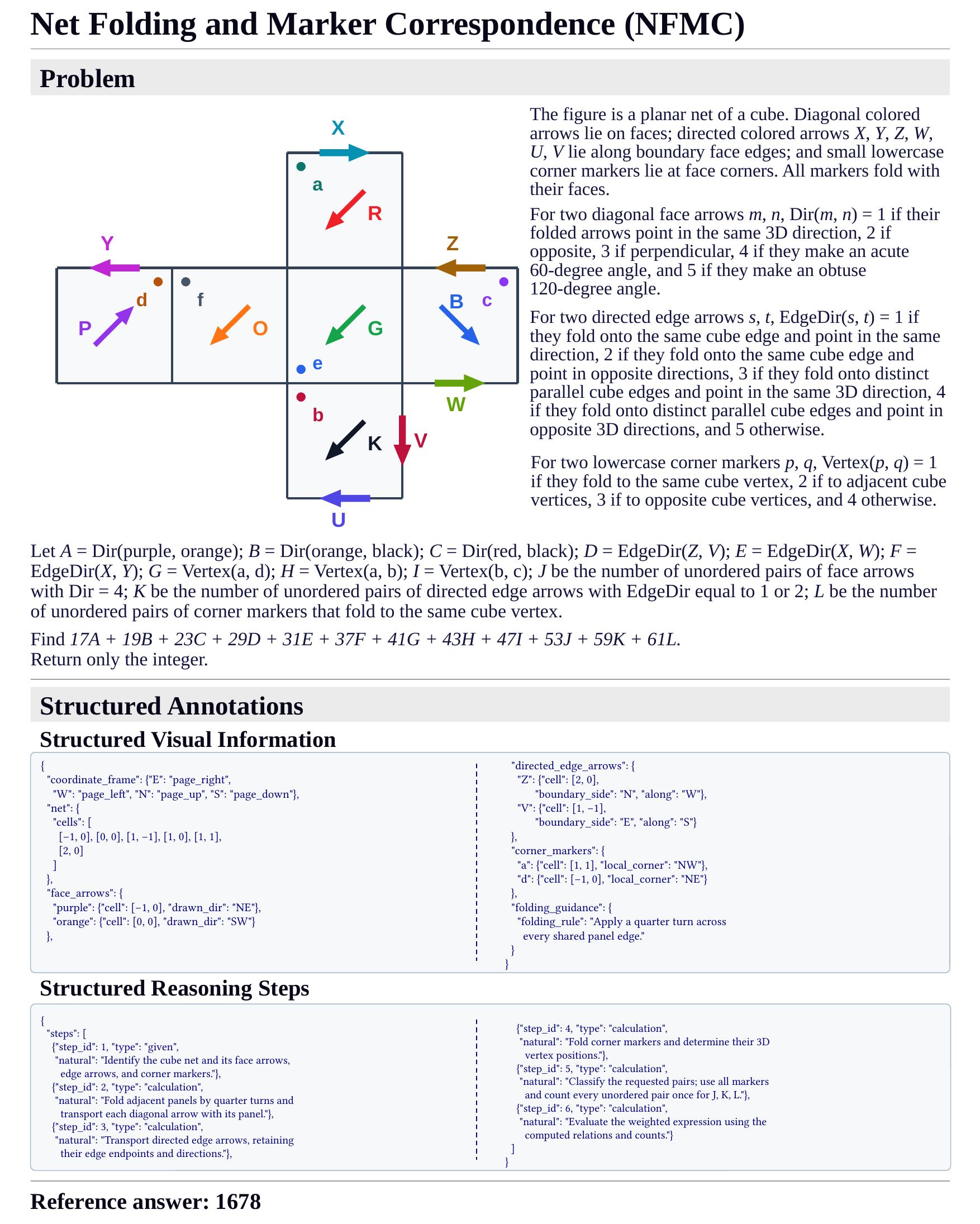}
  {Net Folding and Marker Correspondence}{NFMC}{1}{2}{fig:bench-case-nfmc-1}
\sbenchcase{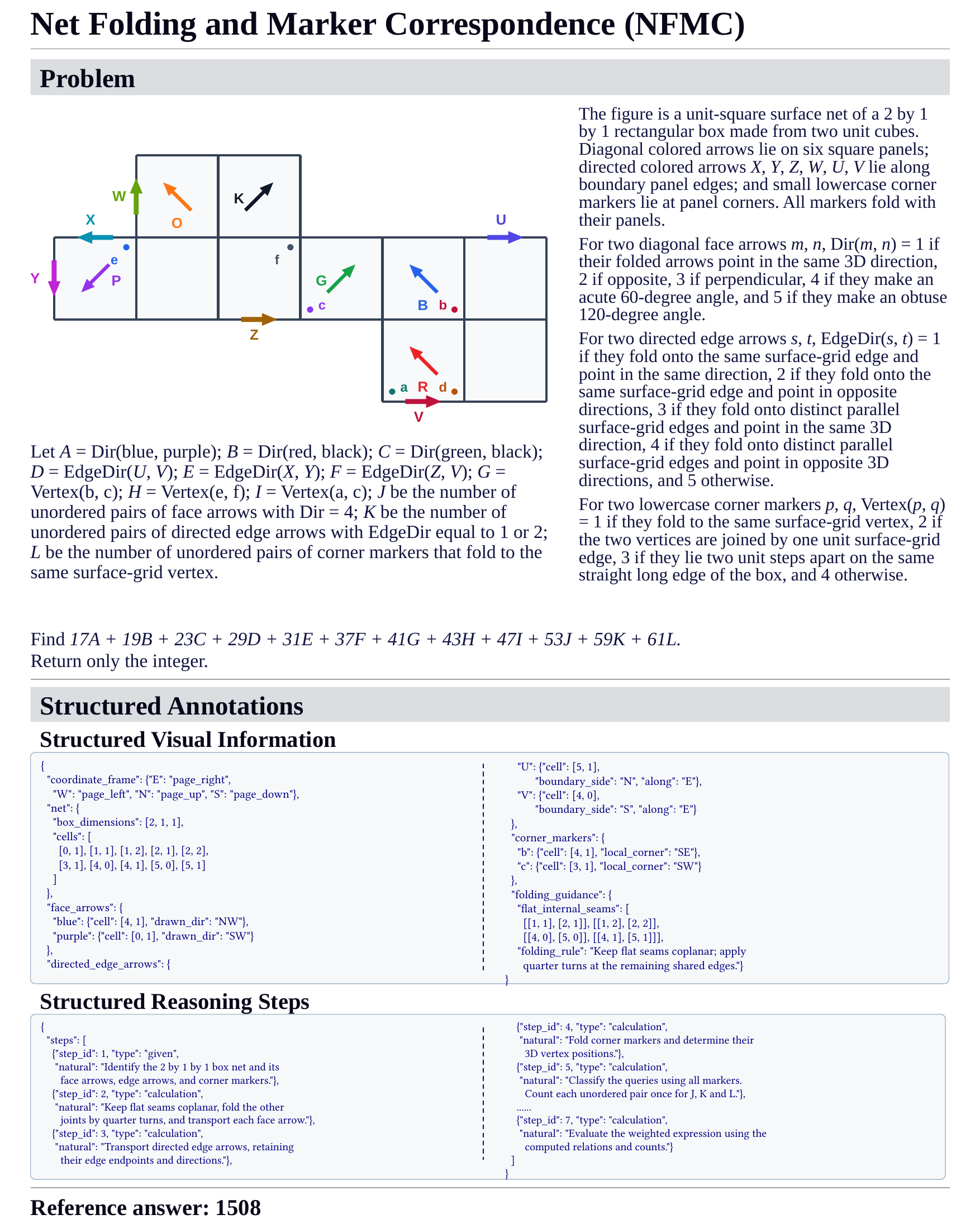}
  {Net Folding and Marker Correspondence}{NFMC}{2}{2}{fig:bench-case-nfmc-2}

\sbenchcase{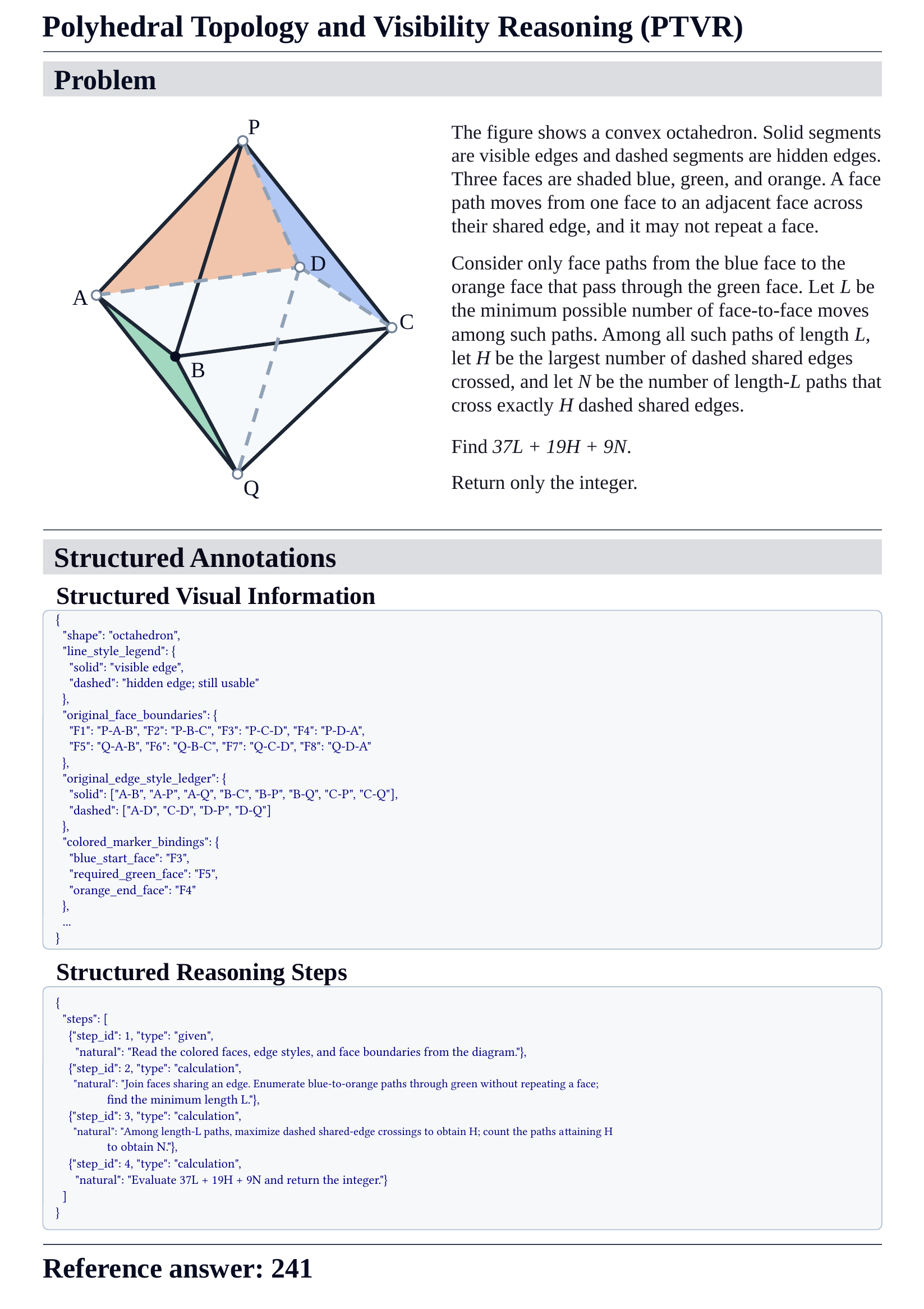}
  {Polyhedral Topology and Visibility Reasoning}{PTVR}{1}{2}{fig:bench-case-ptvr-1}
\sbenchcase{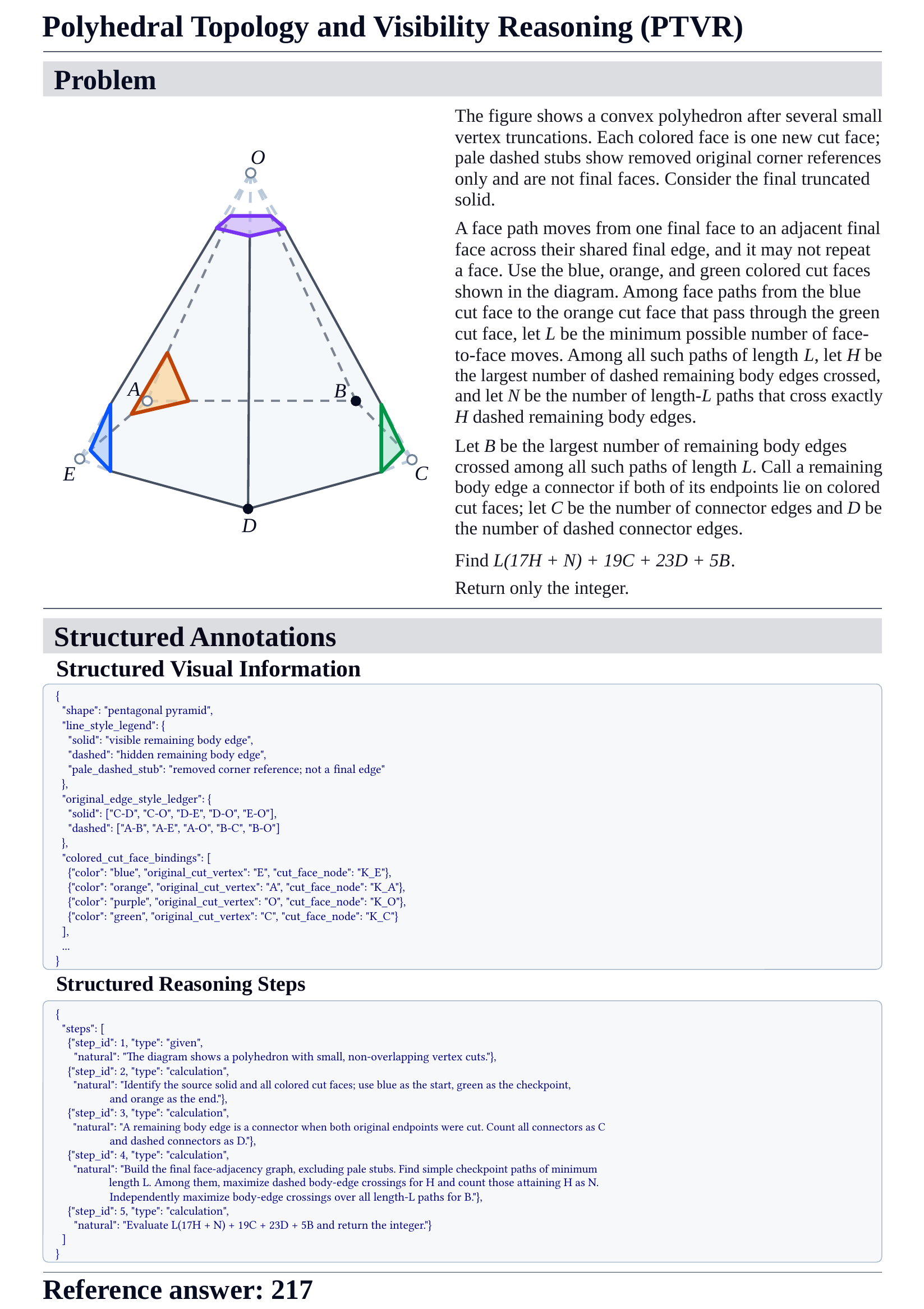}
  {Polyhedral Topology and Visibility Reasoning}{PTVR}{2}{2}{fig:bench-case-ptvr-2}

\sbenchcase{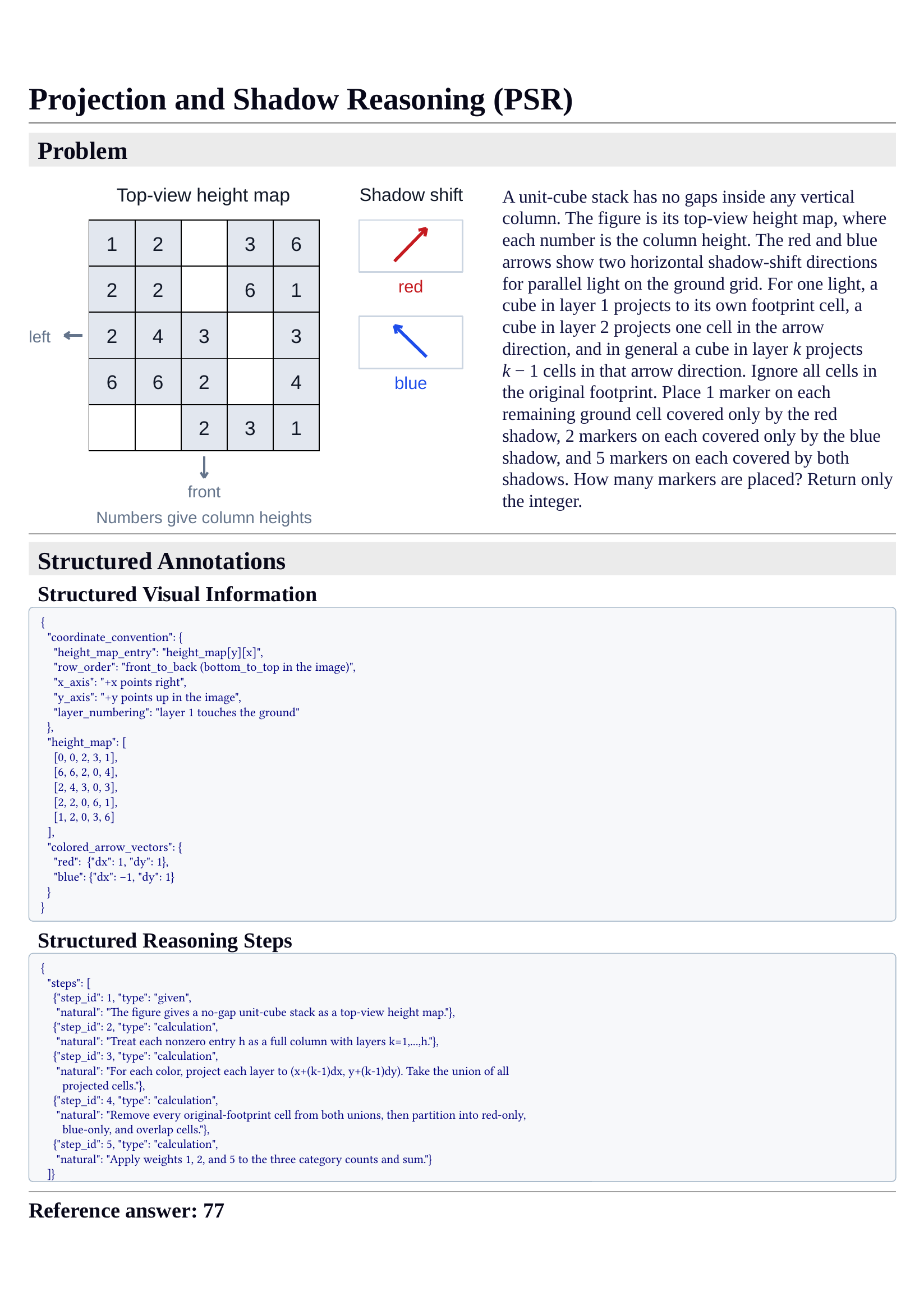}
  {Projection and Shadow Reasoning}{PSR}{1}{3}{fig:bench-case-psr-1}
\sbenchcase{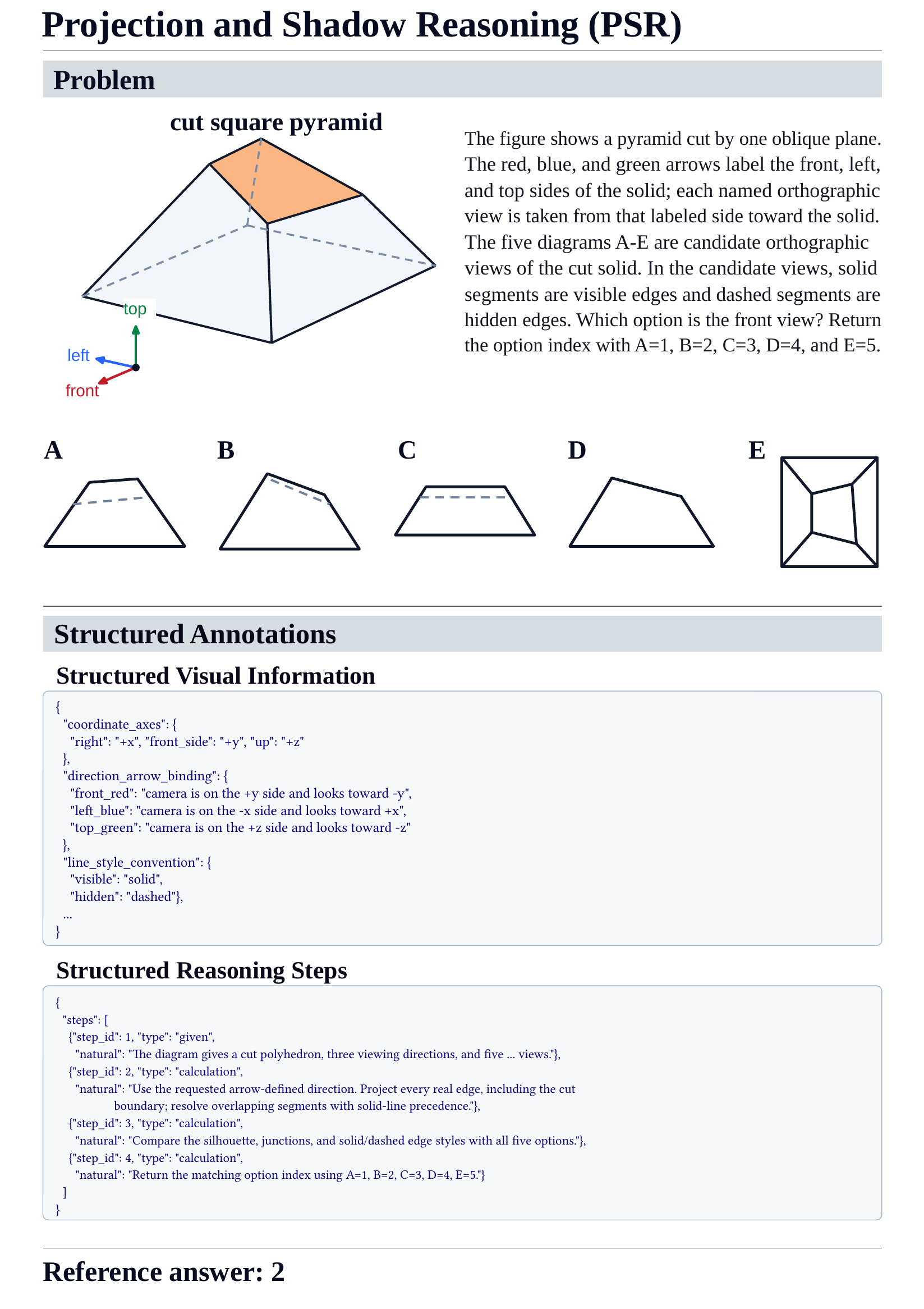}
  {Projection and Shadow Reasoning}{PSR}{2}{3}{fig:bench-case-psr-2}
\sbenchcase{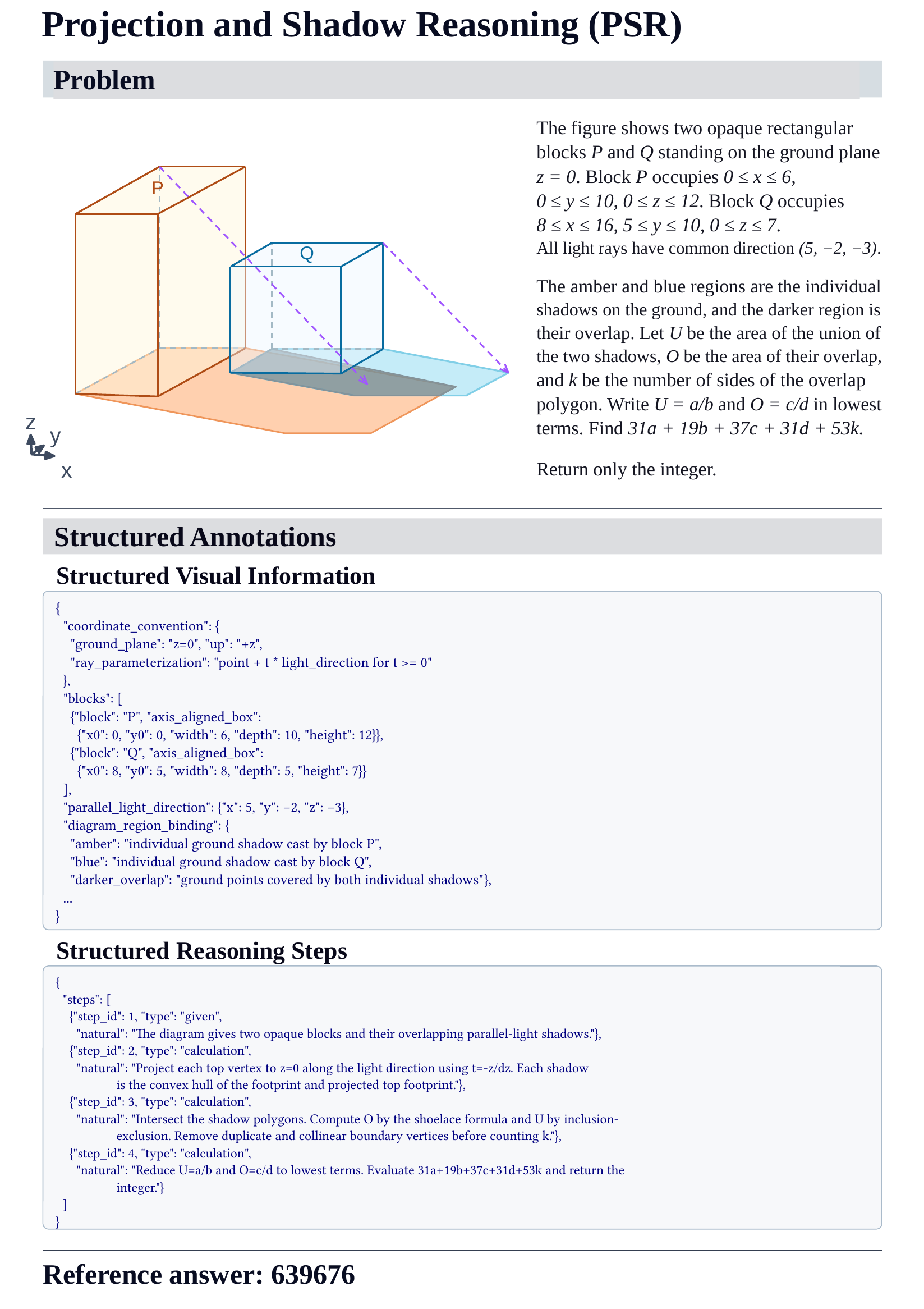}
  {Projection and Shadow Reasoning}{PSR}{3}{3}{fig:bench-case-psr-3}

\sbenchcase{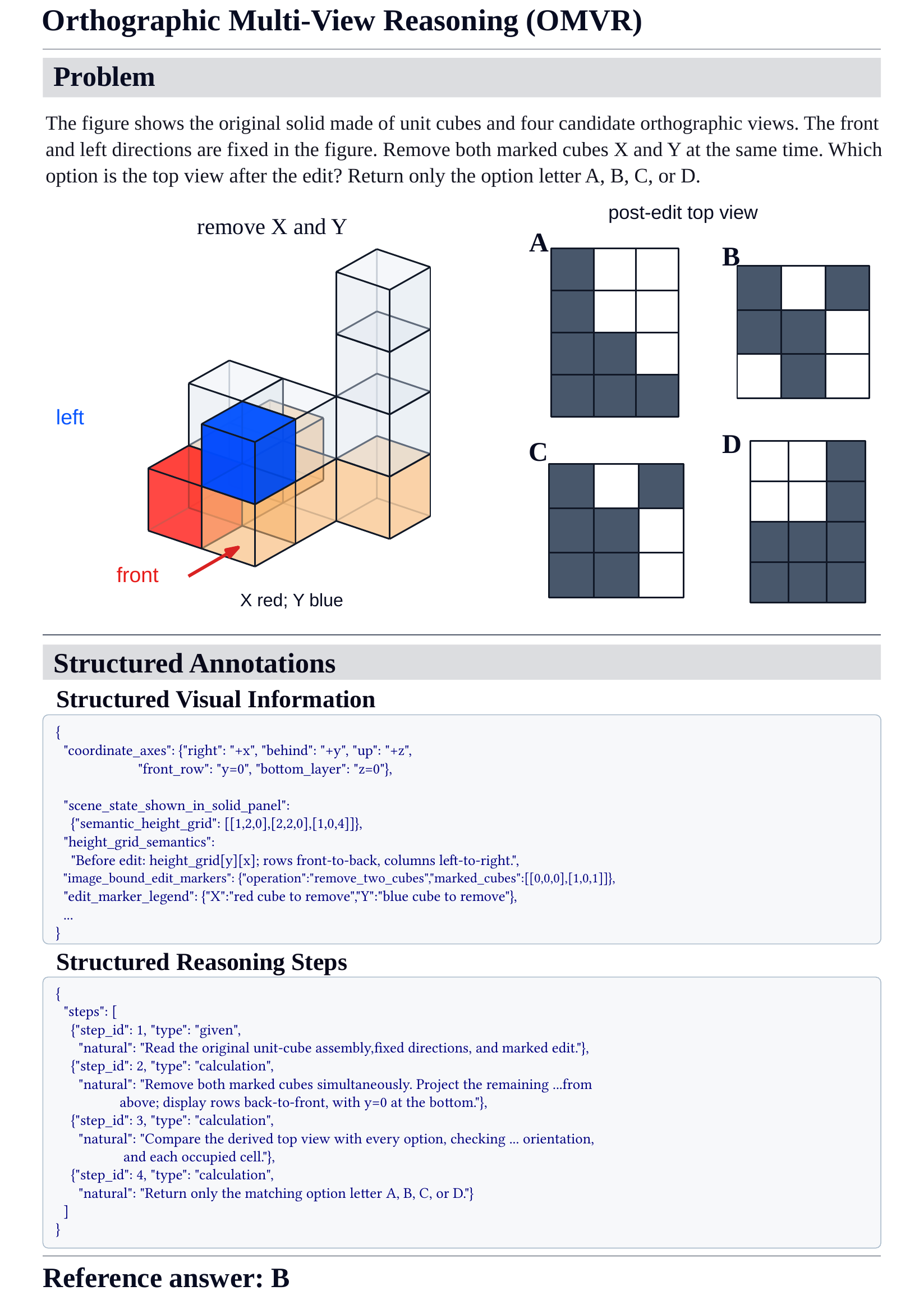}
  {Orthographic Multi-View Reasoning}{OMVR}{1}{2}{fig:bench-case-omvr-1}
\sbenchcase{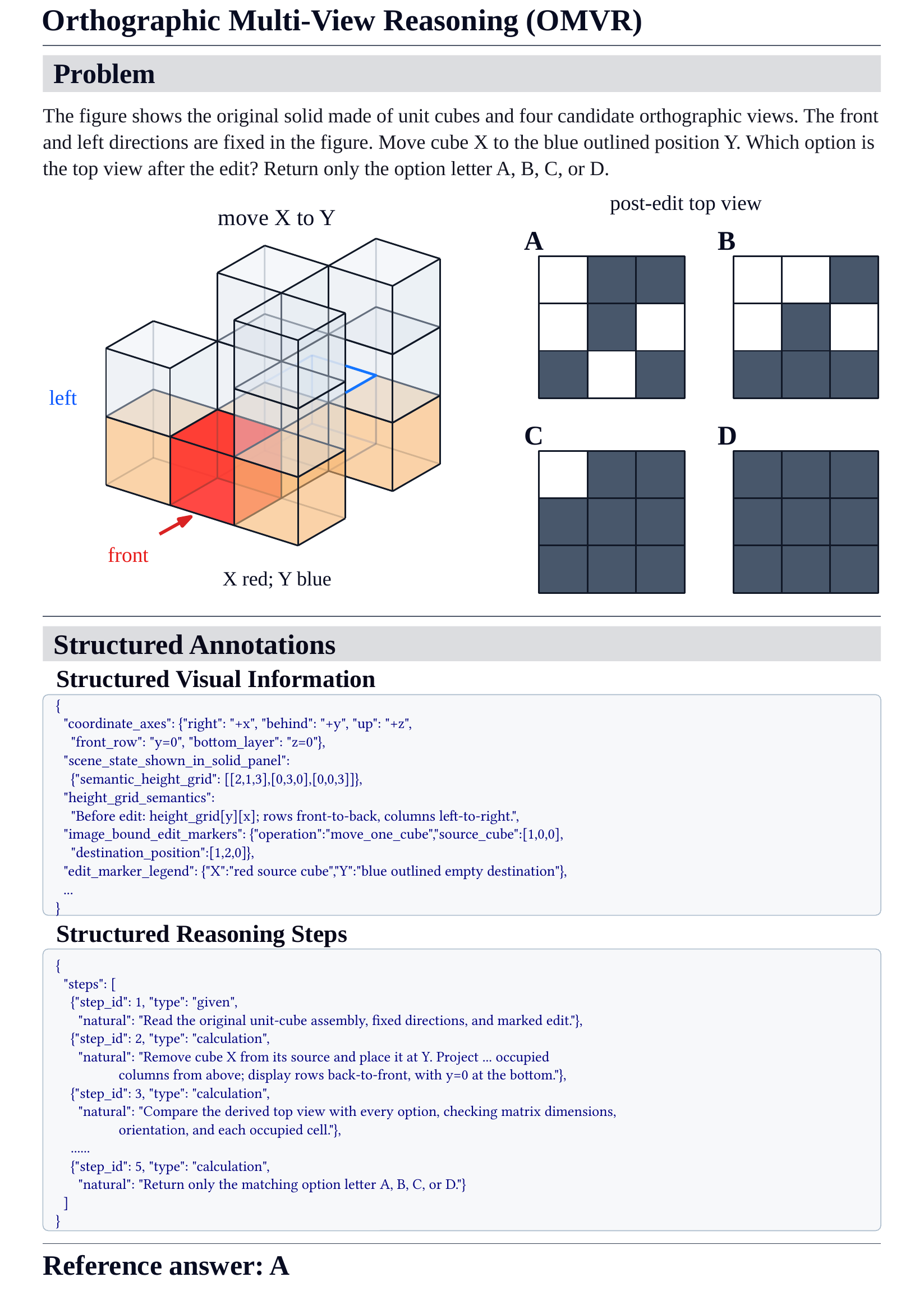}
  {Orthographic Multi-View Reasoning}{OMVR}{2}{2}{fig:bench-case-omvr-2}

\sbenchcase{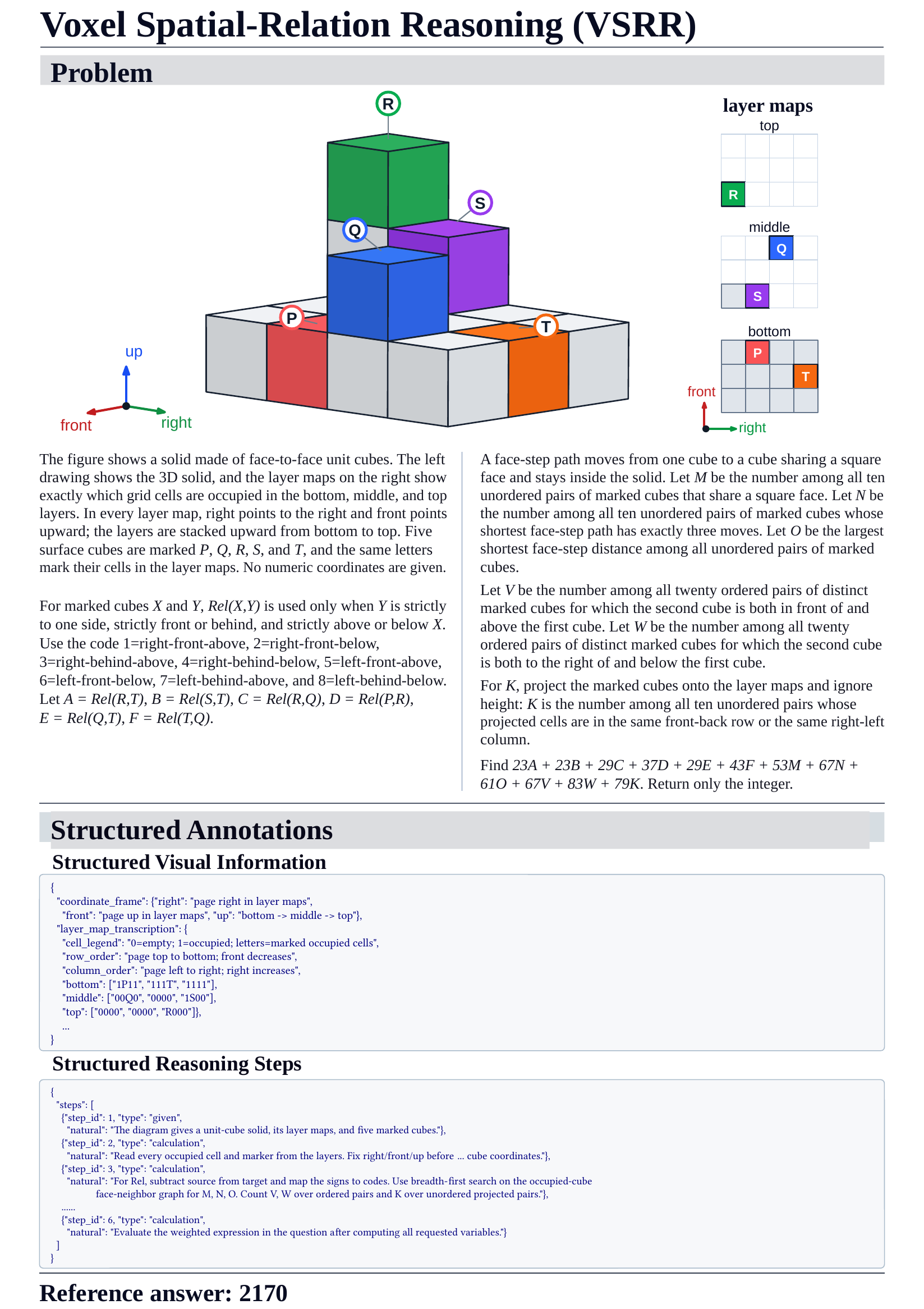}
  {Voxel Spatial-Relation Reasoning}{VSRR}{1}{2}{fig:bench-case-vsrr-1}
\sbenchcase{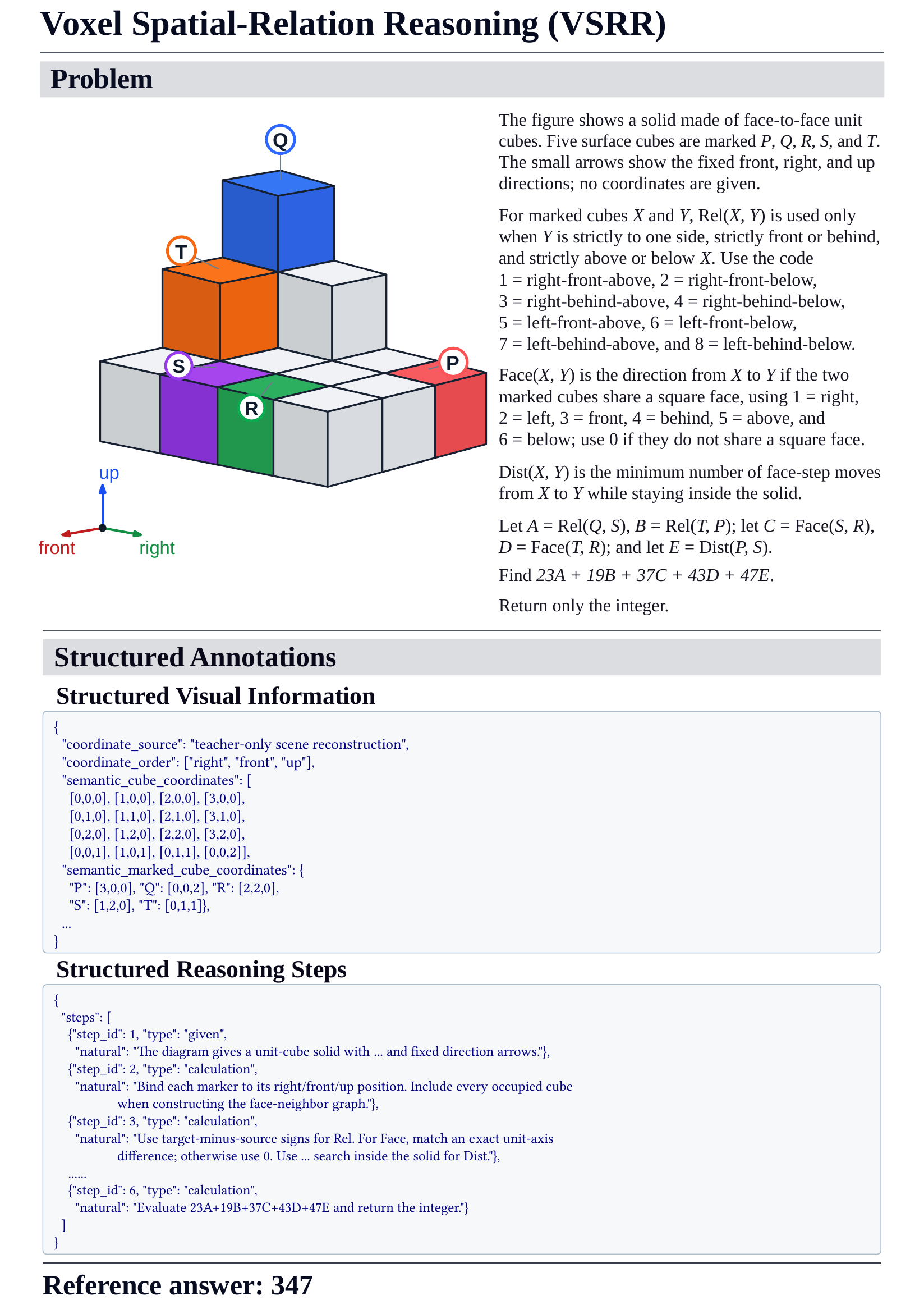}
  {Voxel Spatial-Relation Reasoning}{VSRR}{2}{2}{fig:bench-case-vsrr-2}

\sbenchcase{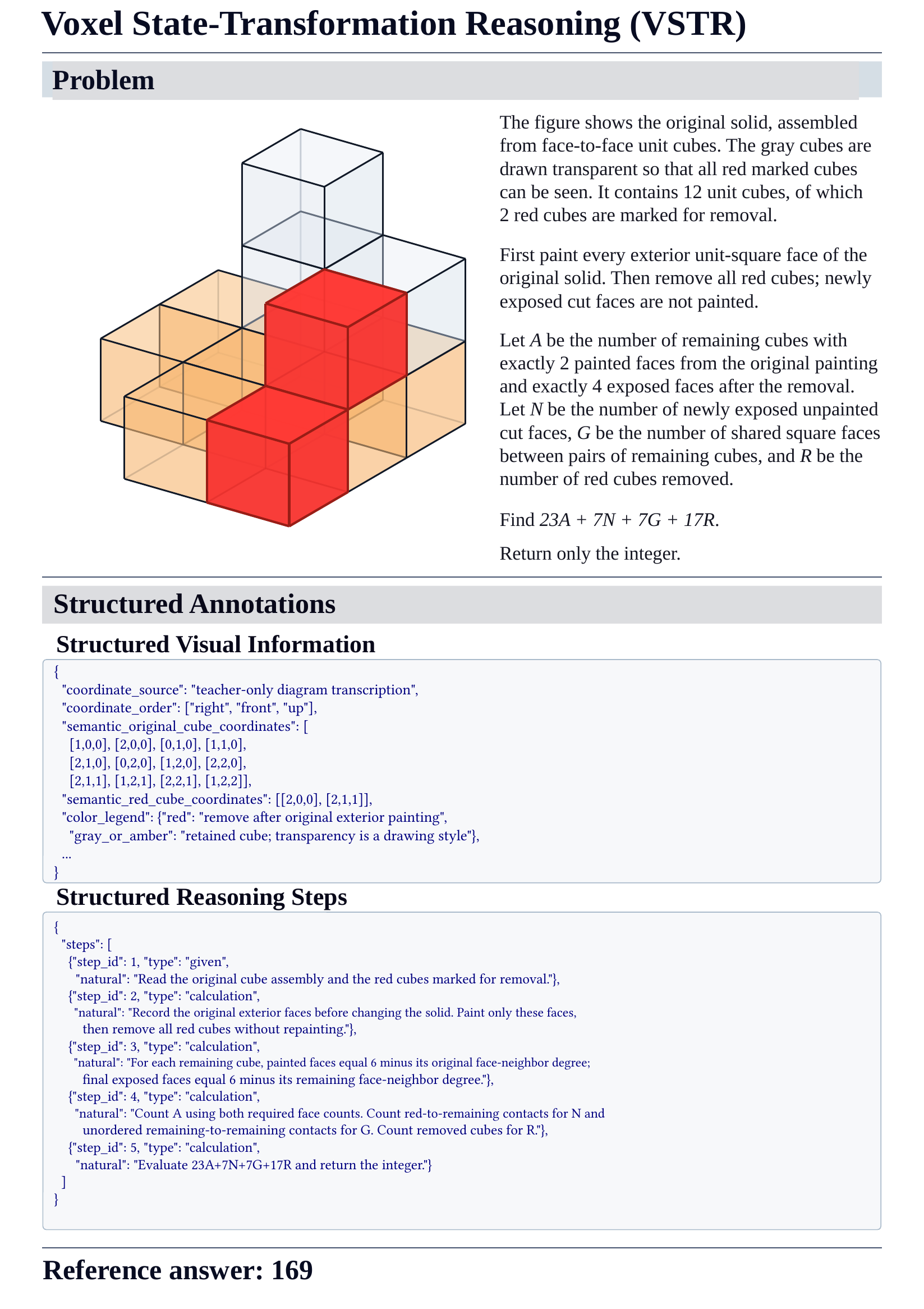}
  {Voxel State-Transformation Reasoning}{VSTR}{1}{2}{fig:bench-case-vstr-1}
\sbenchcase{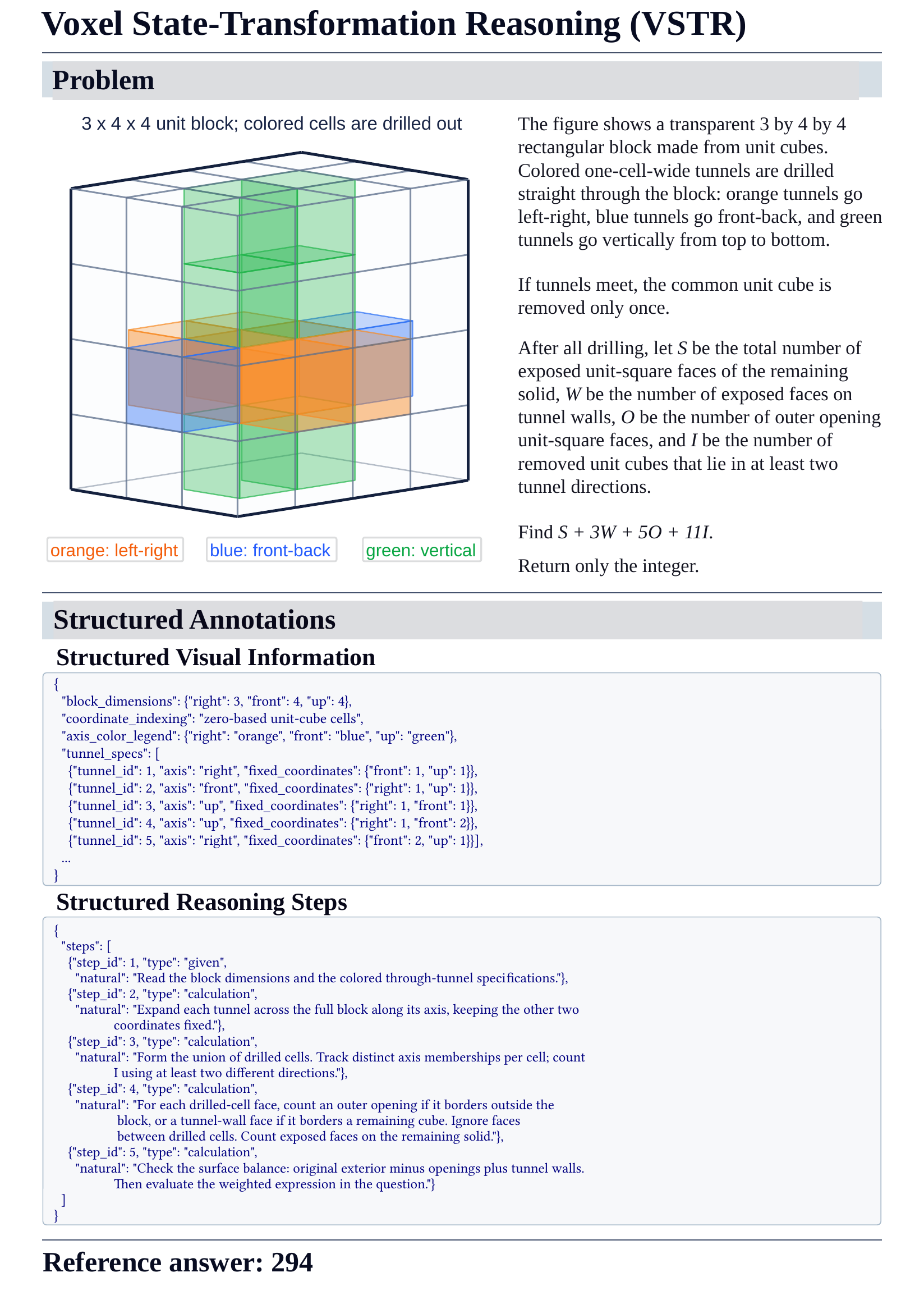}
  {Voxel State-Transformation Reasoning}{VSTR}{2}{2}{fig:bench-case-vstr-2}

\endgroup

%% file: sec/8_appendix_model_response_analysis.tex
\section{Qualitative Analysis of Model Responses}
\label{app:model-response-analysis}

\begin{figure*}[p]
  \centering
  \includegraphics[width=\textwidth,height=0.89\textheight,keepaspectratio]{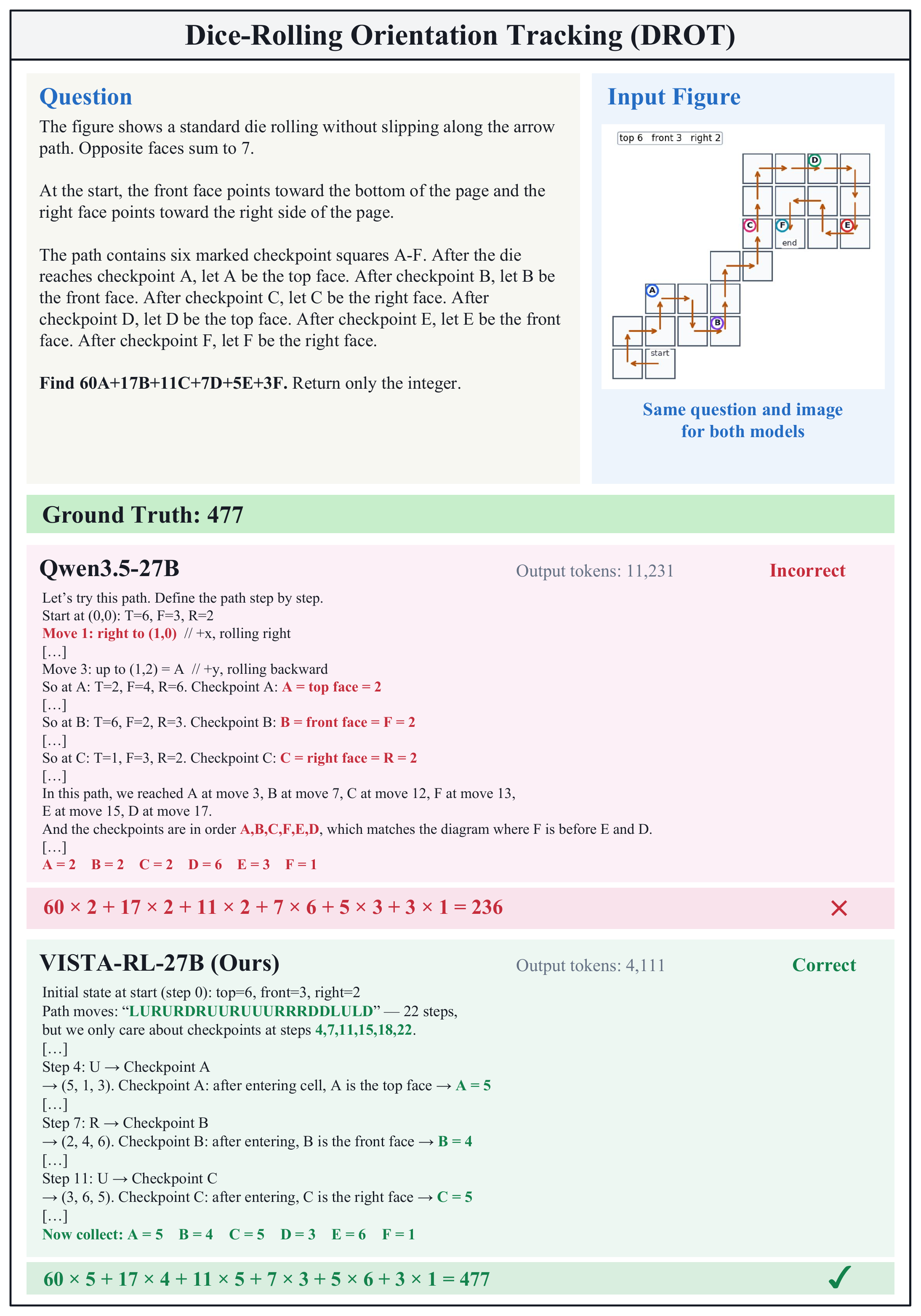}
  \caption{Response comparison on Dice-Rolling Orientation Tracking (DROT).
  Qwen3.5-27B loses track of the die orientation and checkpoint sequence,
  whereas \textsc{VISTA}-RL-27B explicitly updates the orientation after each
  roll and obtains the verified answer.}
  \label{fig:case-drot}
\end{figure*}

\begin{figure*}[p]
  \centering
  \includegraphics[width=\textwidth,height=0.89\textheight,keepaspectratio]{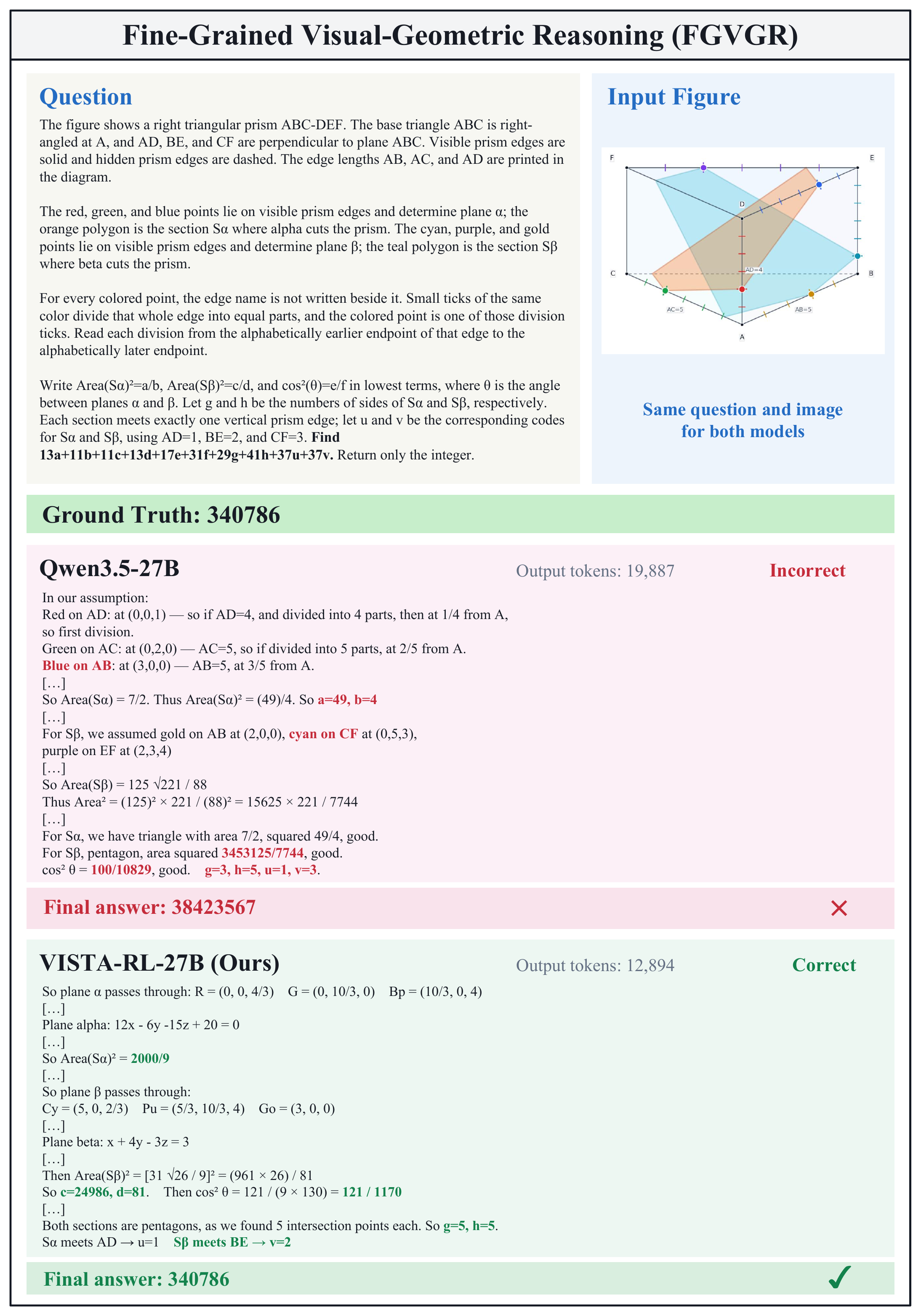}
  \caption{Response comparison on Fine-Grained Visual-Geometric Reasoning
  (FGVGR). Qwen3.5-27B misinterprets the diagram's fine-grained geometric
  configuration, while \textsc{VISTA}-RL-27B reconstructs the relevant
  geometry and completes the calculation correctly.}
  \label{fig:case-fgvgr}
\end{figure*}

\begin{figure*}[p]
  \centering
  \includegraphics[width=\textwidth,height=0.89\textheight,keepaspectratio]{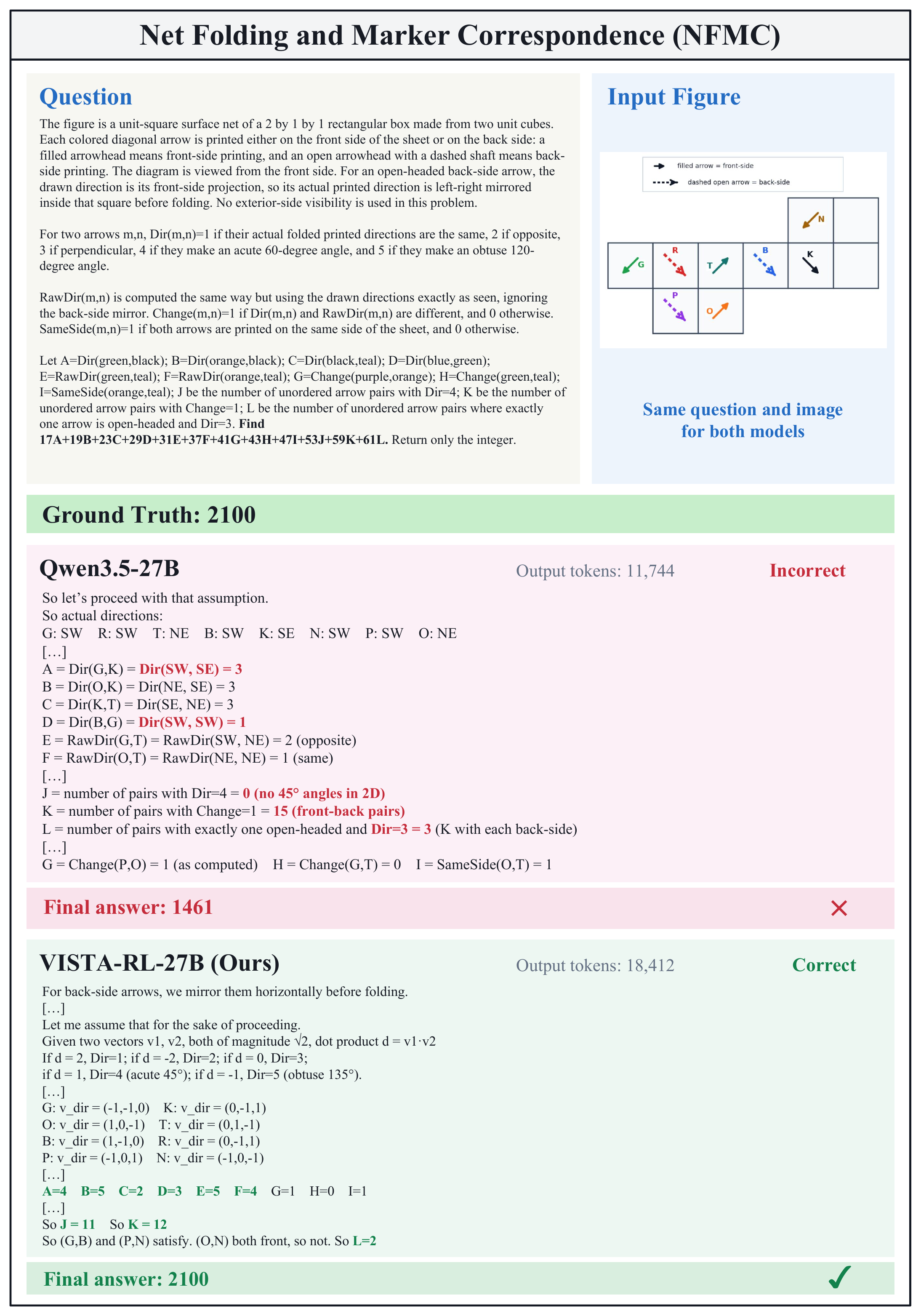}
  \caption{Response comparison on Net Folding and Marker Correspondence
  (NFMC). \textsc{VISTA}-RL-27B obtains the correct final answer (2100)
  but gives the wrong angles for two direction codes: $45^\circ$ instead
  of $60^\circ$ for code~4 and $135^\circ$ instead of $120^\circ$ for code~5.}
  \label{fig:case-nfmc}
\end{figure*}

\begin{figure*}[p]
  \centering
  \includegraphics[width=\textwidth,height=0.89\textheight,keepaspectratio]{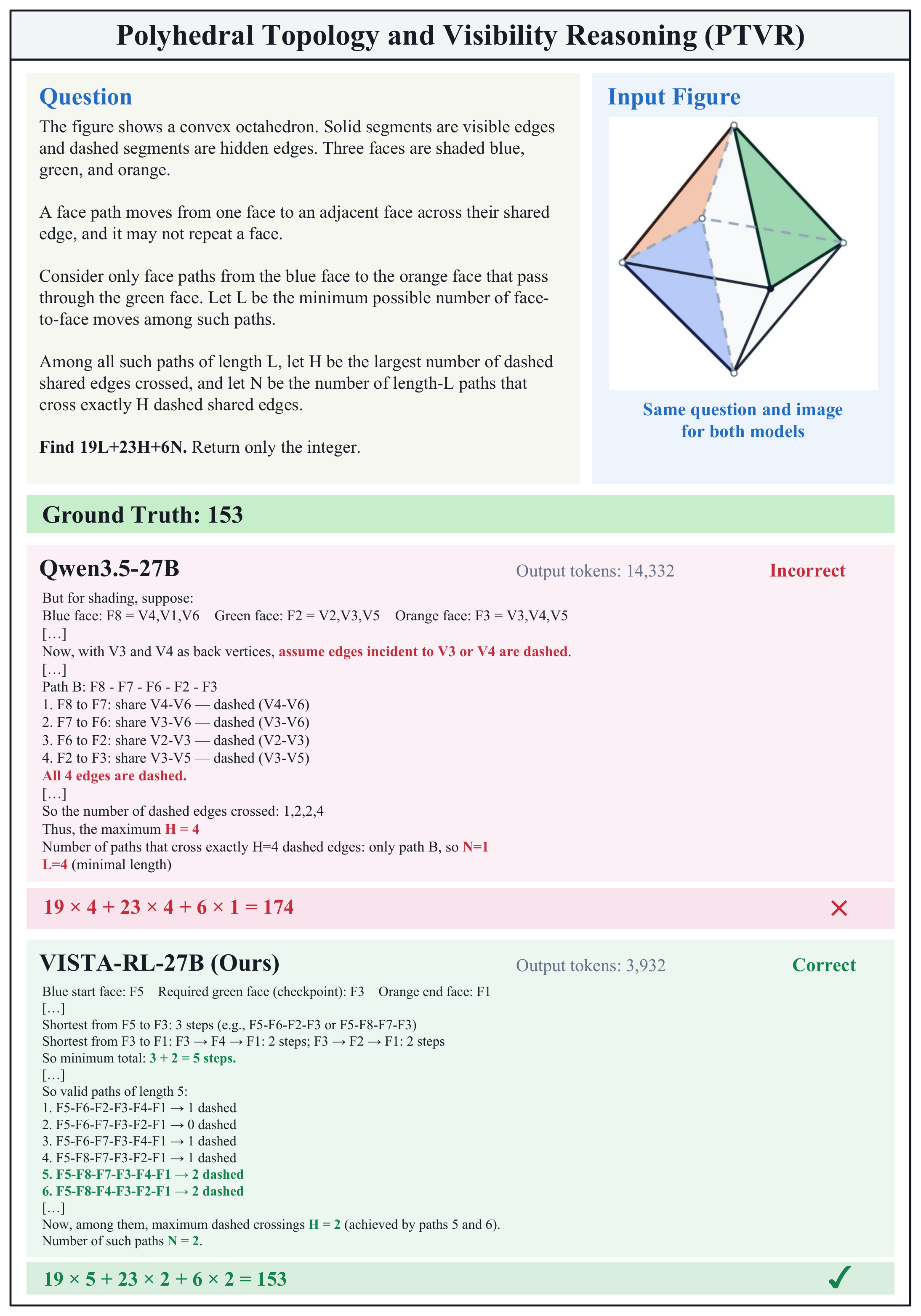}
  \caption{Response comparison on Polyhedral Topology and Visibility
  Reasoning (PTVR). Qwen3.5-27B makes an incorrect topological inference from
  the visible and hidden edges, while \textsc{VISTA}-RL-27B reasons over the
  face connectivity and reaches the correct result.}
  \label{fig:case-ptvr}
\end{figure*}

\begin{figure*}[p]
  \centering
  \includegraphics[width=\textwidth,height=0.89\textheight,keepaspectratio]{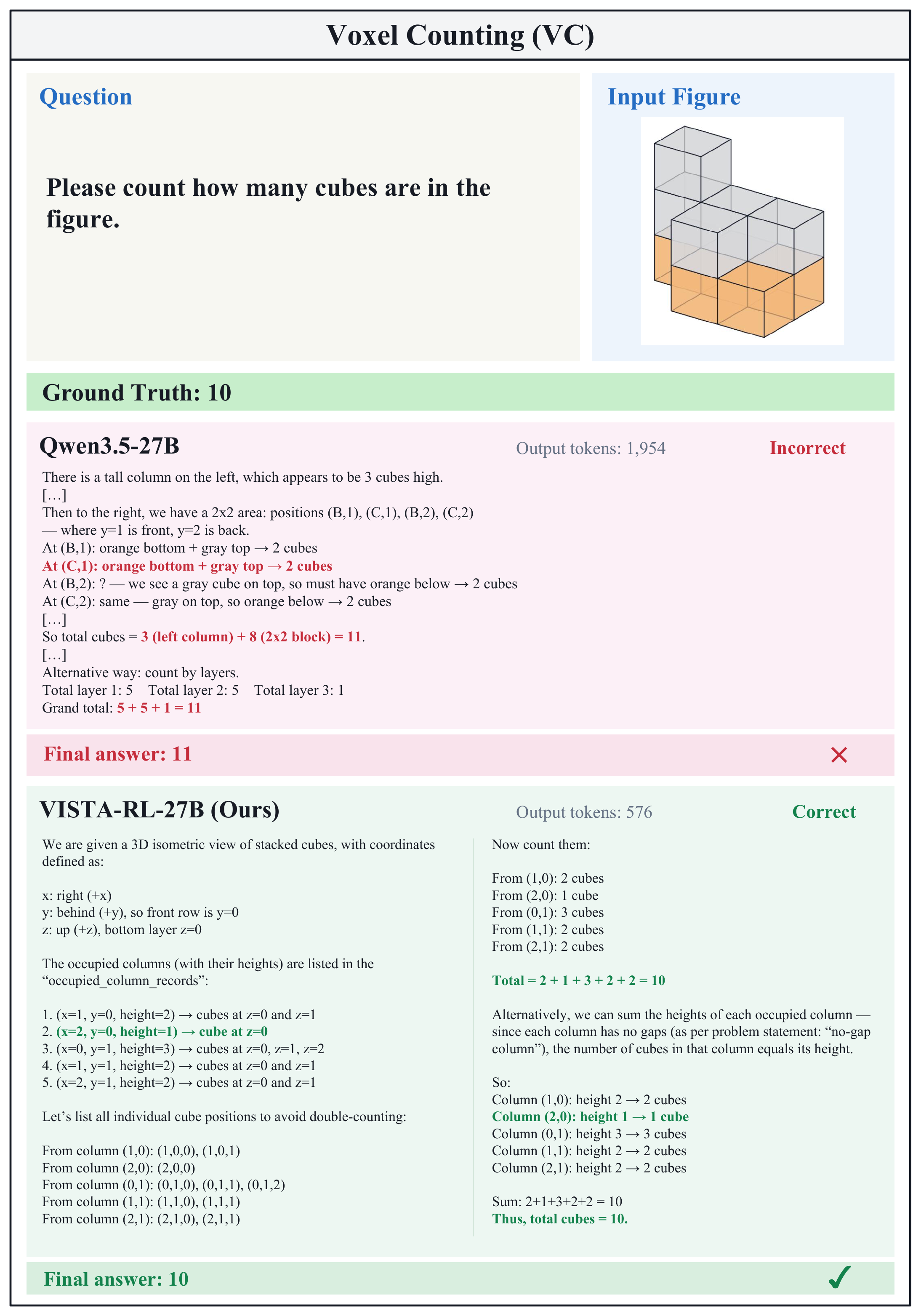}
  \caption{Response comparison on Voxel Counting (VC). Qwen3.5-27B counts
  11 cubes. \textsc{VISTA}-RL-27B correctly counts 10 but attributes a list
  of column heights and a no-gap condition to the question, which provides neither.}
  \label{fig:case-vc}
\end{figure*}

\begin{figure*}[p]
  \centering
  \includegraphics[width=\textwidth,height=0.89\textheight,keepaspectratio]{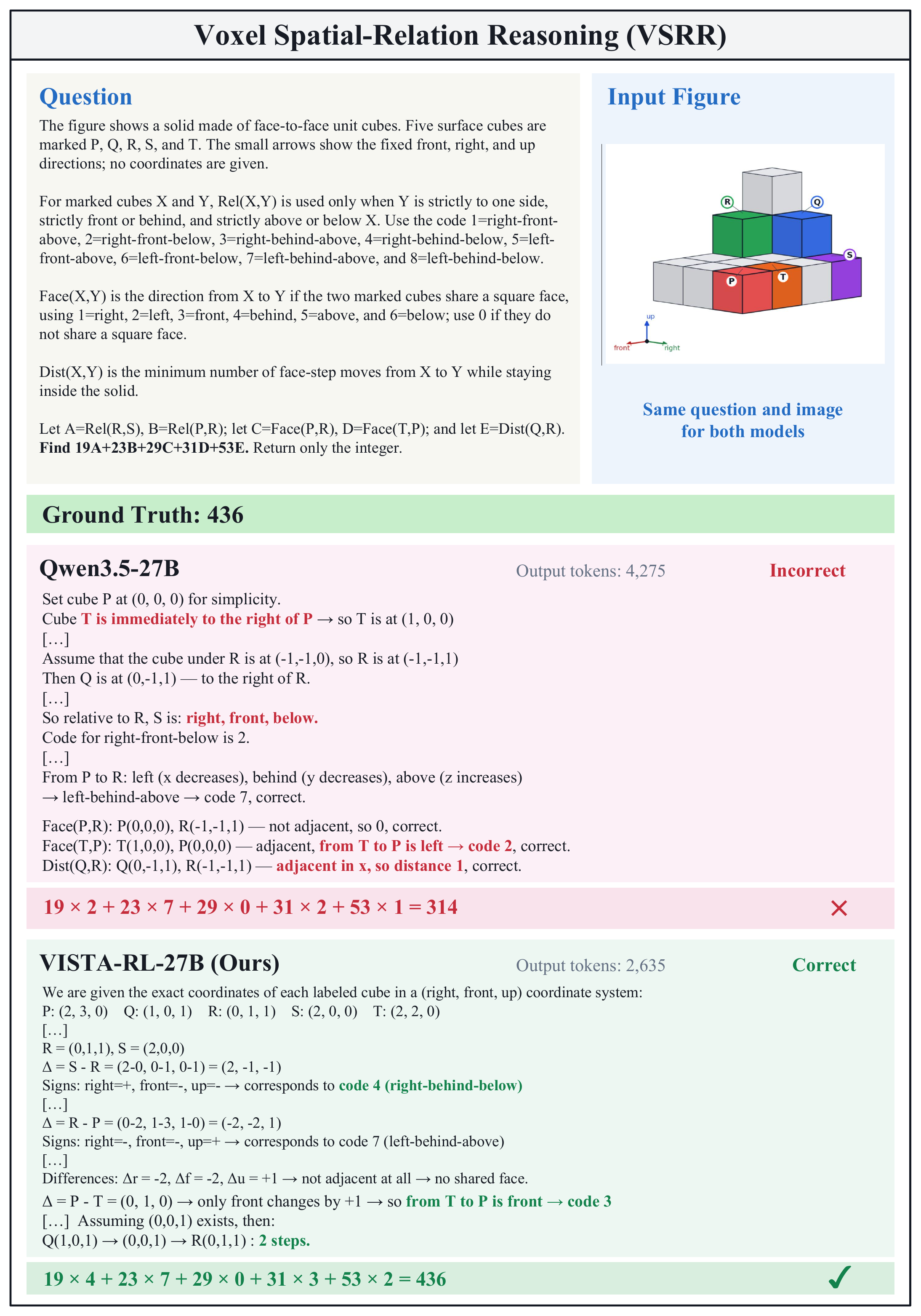}
  \caption{Response comparison on Voxel Spatial-Relation Reasoning (VSRR).
  \textsc{VISTA}-RL-27B obtains the correct answer (436) but incorrectly
  states that the question provides exact coordinates. Its two-step path
  from $Q$ to $R$ assumes that a cube occupies $(0,0,1)$.}
  \label{fig:case-vsrr}
\end{figure*}

\begin{figure*}[p]
  \centering
  \includegraphics[width=\textwidth,height=0.89\textheight,keepaspectratio]{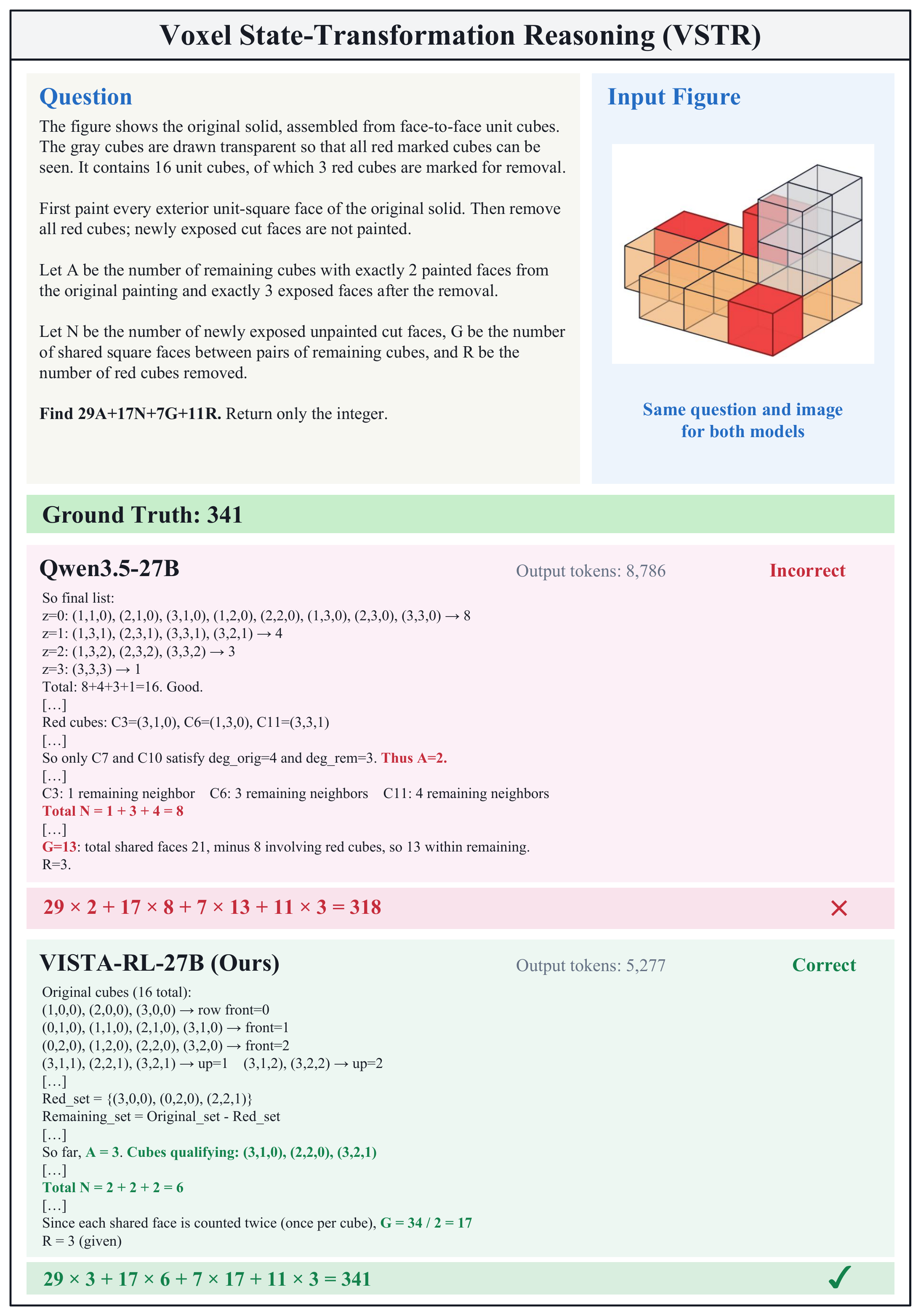}
  \caption{Response comparison on Voxel State-Transformation Reasoning
  (VSTR). The base model fails to propagate the transformation through the
  complete voxel state, whereas \textsc{VISTA}-RL-27B reconstructs the updated
  configuration and obtains the verified answer.}
  \label{fig:case-vstr}
\end{figure*}

Figures~\ref{fig:case-drot}--\ref{fig:case-vstr} compare Qwen3.5-27B and
\textsc{VISTA}-RL-27B on seven \textsc{S$^2$Bench} problems, complementing
the aggregate results in Table~\ref{tab:training_ablation}.
Under the evaluation protocol described in Section~\ref{sec:dataset-construction},
both models receive only the original question and image, without privileged
hints or structured annotations. The column records mentioned in
Figure~\ref{fig:case-vc} and the coordinates listed in Figure~\ref{fig:case-vsrr}
appear in the model responses, not in the questions.
The labels ``Correct'' and ``Incorrect'' assess only the final answer,
not the validity of each reasoning step.

\clearpage

\clearpage

\clearpage

\clearpage

\clearpage

\clearpage

\clearpage